\PassOptionsToPackage{table}{xcolor}
\documentclass[10pt]{article}
\usepackage{microtype}
\usepackage[preprint]{tmlr_report}
\reportheader{SPECTOR: Spectral Tree Operator Realization for Time-Series Priors}

\usepackage{amsmath,amsfonts,bm}

\def\eqref#1{equation~\ref{#1}}

\def\1{\bm{1}}

\DeclareMathAlphabet{\mathsfit}{\encodingdefault}{\sfdefault}{m}{sl}
\SetMathAlphabet{\mathsfit}{bold}{\encodingdefault}{\sfdefault}{bx}{n}

\usepackage{hyperref}
\usepackage{url}
\usepackage{amsmath}
\usepackage{amssymb}
\usepackage{mathtools}
\usepackage{amsthm}
\usepackage{graphicx}
\usepackage{subcaption}
\usepackage{booktabs}
\usepackage{multirow}
\usepackage{placeins}
\usepackage{wrapfig}
\usepackage{xcolor}
\usepackage{colortbl}
\usepackage{array}
\usepackage{longtable}
\usepackage{enumitem}
\usepackage[hyperpageref]{backref}
\usepackage[font=small]{caption}
\usepackage[bottom]{footmisc}
\usepackage{xkcdcolors}
\usepackage{cleveref}

\definecolor{AccentColor}{HTML}{916CB4}
\definecolor{CiteColor}{HTML}{7340A2}
\hypersetup{
    colorlinks=true,
    linkcolor=xkcdOcean,
    urlcolor=xkcdBluish,
    linktoc=all,
    citecolor=CiteColor
}
\newcolumntype{C}[1]{>{\centering\arraybackslash}p{#1}}
\definecolor{olive}{RGB}{85, 107, 47}

\theoremstyle{plain}
\newtheorem{theorem}{Theorem}[section]
\newtheorem{proposition}[theorem]{Proposition}
\newtheorem*{proposition*}{Proposition}
\newtheorem*{theorem*}{Theorem}
\newtheorem*{corollary*}{Corollary}

\newtheorem{corollary}[theorem]{Corollary}
\theoremstyle{definition}

\theoremstyle{remark}
\newtheorem{remark}[theorem]{Remark}

\usepackage{algorithm}
\usepackage{algpseudocode}

\newcommand{\methodname}{\textsc{SPECTOR}}

\title{SPECTOR: Spectral Tree Operator Realization \\ for Time-Series Priors}

\author{\name Trang Nguyen\textnormal{\textsuperscript{1,2}}\thanks{Work done during an internship at Amazon.},
Mayank Jauhari\textnormal{\textsuperscript{1}},
Andres Potapczynski\textnormal{\textsuperscript{1}},
Kari Torkkola\textnormal{\textsuperscript{1}},
Annan Yu\textnormal{\textsuperscript{1}},\\
Michael W. Mahoney\textnormal{\textsuperscript{1}},
Rahul Gopalsamy\textnormal{\textsuperscript{1}},
Dmitry Efimov\textnormal{\textsuperscript{1}},
Boris N. Oreshkin\textnormal{\textsuperscript{1}} \\[10pt]
\addr \textsuperscript{1}Amazon \quad
\textsuperscript{2}University of Massachusetts Amherst, USA}

\begin{document}

\maketitle

\begin{abstract}
Time series foundation models increasingly rely on synthetic data to supplement limited real-world corpora and to improve the scale and diversity of pretraining. Yet existing generators face a trade-off: compositional kernels offer rich diversity but require cubic-time covariance factorization, while fast parametric simulators scale linearly at the cost of narrower structure and weaker transfer. 
We introduce \methodname{} (\textbf{SPEC}tral \textbf{T}ree \textbf{O}perator \textbf{R}ealization), a realization compiler for compositional time-series priors that resolves this trade-off. \methodname{} treats a sum-product kernel expression as a stochastic-process program and recursively compiles its subtrees into efficient realization spaces, enabling structural diversity and linear-time sampling, without materializing covariance matrices. We formalize the semantics of this compiler through a covariance-preserving result for general realization trees, with spectral and feature-space semiring constructions providing stronger law-preserving guarantees for important kernel classes. With a bank of 18 base kernels, \methodname{} spans stationary, periodic, trending, transient, and stochastic-drift behaviors. Empirically, \methodname{} scales to long contexts and is hundreds of times faster than covariance-based kernel generators, enabling on-the-fly pretraining. Across six architectures and three benchmarks comprising 210 univariate zero-shot forecasting tasks, \methodname{} achieves 74--91\% pairwise win rates against competing synthetic priors and narrows the gap to published models pretrained on hybrid real-synthetic corpora.
\end{abstract}

\vspace{-2mm}
\section{Introduction}
\label{sec:introduction}
\vspace{-2mm}

Zero-shot time-series foundation models (TSFMs), i.e., those used with frozen parameters and no target-data adaptation, rely on broad pretraining distributions to transfer across domains, resolutions and seasonalities. Large collections of real-world time series provide one route to constructing broad pretraining distributions. However, such collections remain small relative to public text corpora and are difficult to scale due to licensing, privacy, temporal leakage, and train/test contamination. Recent work has therefore increasingly incorporated synthetic series into TSFM pretraining~\citep{ansari2025chronos2,khwaja2026toto2,wen2026revisiting}, in several cases training models entirely from simulated data~\citep{dooley2023forecastpfn,xie2026cauker,moroshan2025tempopfn,oreshkin2026sarsim0}. 

As synthetic data takes on a larger share of the pretraining distribution, their role extends beyond that of augmenting real-world data. 
When examples are generated on the fly, the training distribution can be specified programmatically and instantiated only as needed during optimization, without first constructing or storing a fixed corpus. We call this approach \emph{in-situ pretraining}, borrowing from high performance computing (HPC), where \emph{in-situ processing} operates on simulation data as they are generated~\citep{bauer2016insitu}. Here, in-situ pretraining refers to on-the-fly synthetic data generation, generating samples on demand during training. Adopting in-situ pretraining can simplify model provenance and deployment review, particularly under synthetic-only pretraining, where data lineage need not be traced across large collections of proprietary or restricted datasets. The (implicitly-defined) pretraining distribution also becomes portable and versionable as code, while retaining a clear record of how training examples are generated. Model improvement can then proceed without necessarily collecting additional real-world data: observed failure modes can be addressed by modifying the (implicitly-defined) prior, generating targeted examples, and iterating programmatically, including through agentic development loops.

For \emph{in-situ pretraining} to be practical, the generative prior must satisfy two requirements simultaneously. First, it must be sufficiently expressive to cover a broad range of temporal structures.
Second, the prior must generate examples as fast as pretraining consumes them. 
Compositional kernel priors provide a particularly attractive route to achieving the first requirement ~\citep{duvenaud2013structure} since a compact base vocabulary can generate a combinatorially large family of processes through combination. KernelSynth~\citep{ansari2024chronos}, a commonly-used synthetic generator for various TSFMs like Chronos and Tirex~\cite{auer2026tirex}, reverses the Automatic Statistician~\citep{lloyd2014automatic}: instead of searching over kernel compositions to explain data, it samples them to generate diverse stochastic processes. However, its exact Gaussian process (GP) sampling incurs cubic time and quadratic memory through dense covariance factorization, making na\"ive compositional prior realization impractical for in-situ pretraining.
In contrast, parametric synthetic generators like ETS~\citep{hyndman2008forecasting} and SarSim0~\citep{oreshkin2026sarsim0} are efficient, satisfying the second requirement, but represent a more restricted family of temporal structures. 
We refer readers to Appendix~\ref{sec:related_work} for further discussion of existing synthetic data generators for TSFMs and their challenges.

In this paper, we build on KernelSynth's use of random sums and products of base kernels. We address the expressivity-efficiency tradeoff by replacing the full computation from a sampled kernel expression to a generated path: composition is carried out directly on sampled paths and their spectral or feature representations, eliminating covariance-matrix construction, composition, and factorization. We make three main contributions. (1) \textbf{A realization compiler for compositional kernel priors.} We introduce a compiler that takes a sampled kernel expression and recursively generates a time-series path directly from its tree. For stationary subtrees, it draws frequencies recursively, and we prove that this samples exactly from the spectral law of any finite stationary tree (Prop.~\ref{prop:spectral_tree_homomorphism}, Thm.~\ref{thm:compilation}), with exact covariance and $O(M^{-1/2})$ convergence to the GP law for the resulting paths (Prop.~\ref{cor:sampler}). Finite-rank subtrees are sampled as basis expansions with Gaussian coefficients (Prop.~\ref{prop:feature_tree_homomorphism}), and the remaining components by modulation (Prop.~\ref{prop:gaussian_modulation}) or direct time-domain recursion. The generated process always has the covariance specified by the expression (Prop.~\ref{prop:realization_tree_covariance}), and the Gaussian law on the identified subclasses. The approach is extensible: new base kernels require only a sampler and compatible composition rules, not new covariance machinery. (2) \textbf{\methodname{}, a scalable instantiation of the compiler.} We instantiate the compiler with a bank of 18 base kernels and process realizations. Direct recursions generate Wiener and integrated-Wiener paths in linear time, avoiding the dense covariance factorization that makes long sequences costly in KernelSynth. Direct sampling also admits processes such as Student-$t$ white noise, whose heavy-tailed marginals cannot be recovered from covariance alone. These realizations compose with spectral and finite-rank subtrees, while generation cost remains linear in sequence length for fixed tree size and feature budgets, enabling on-demand generation of long training sequences. (3) \textbf{Strong synthetic-only generalization across architectures and benchmarks.} Across six forecasting architectures and 210 univariate zero-shot forecasting tasks, \methodname{} consistently outperforms competing synthetic priors, matches or exceeds mixtures of multiple generators, and substantially narrows the gap to models pretrained on hybrid real-synthetic corpora. Interestingly, KernelSynth's kernel bank and the
10-million-example training budget fixed, replacing only its Cholesky based covariance
sampler with ours improves aggregate forecasting skill on all three
benchmarks (Table~\ref{tab:ablations_combined}).

\vspace{-2mm}
\section{\methodname{}}
\label{sec:spector}
\vspace{-2mm}

\begin{figure}[t]
    \centering
\includegraphics[width=\linewidth]{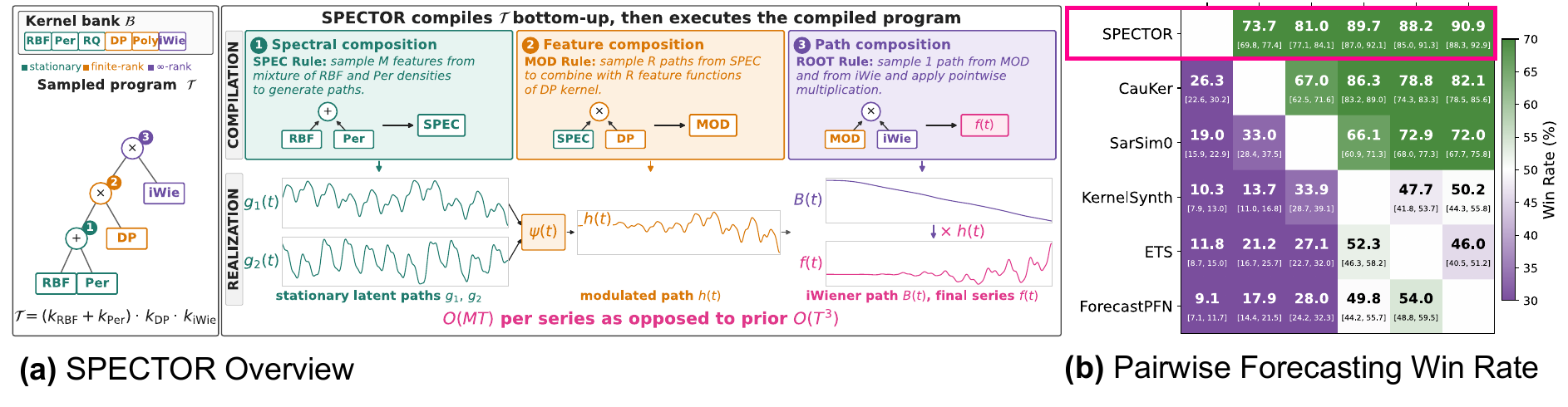} \vspace{-0.5cm}
    \caption{\textbf{(a)}
    \methodname{} compiles compositional generator programs into efficient linear-in-length time-series samplers using \textit{spectral composition}, (Thm.~\ref{thm:compilation}), \textit{feature composition} (Prop.~\ref{prop:gaussian_modulation}), and \textit{path composition} (Prop.~\ref{prop:realization_tree_covariance}). SPECTOR's algorithmic implementation is provided in Appendix~\ref{ssec:spector_algorithm_detailed} and complete sampling pipeline walk through via toy examples appears in Appendix~\ref{ssec:worked_examples}. \textbf{(b)} Pretraining on \methodname{} yields 74--91\% pairwise win rates against other generators across 6 models and 210 univariate zero-shot forecasting tasks.}
    \label{fig:fig1}
\vspace{-0.25cm}
\end{figure}

In this paper, we focus on univariate forecasting. Given an observed context $\mathbf{x}^{(i)}$, a forecasting model $f_\theta$ predicts quantiles $\hat{Q}^{(i)}_{t,q}$ for supervised targets $y_t^{(i)}$, where $q\in\mathcal{Q}$ indexes fixed quantile levels and $(i,t)\in\mathcal{I}$ indexes supervised prediction positions. This notation covers both standard horizon forecasting and masked-position objectives. Following the zero-shot protocol, $\theta$ is frozen at inference, and $f_\theta$ is applied independently to \emph{one series at a time}, without target-data adaptation~\citep{olivares2025realistic}.

\textbf{Terminology.}
We borrow a small amount of programming vocabulary that best reflects the implementation and theory behind our method. Each term in this vocabulary has a direct statistical correspondence (see Appendix~\ref{sec:glossary} and Table~\ref{tab:glossary} for details). For example, the \emph{kernel bank} is a dictionary of base covariance functions (periodic, trend, noise, etc.), as in compositional kernel search \citep{duvenaud2013structure}. A random \emph{expression tree} combines bank elements by sums and products, so it is a random structured covariance model, much like a model formula with additive and interaction terms. We call the tree a \emph{program} because it specifies how to generate a series, and we separate its \emph{syntax} (the formula) from its \emph{semantics} (the covariance it defines): distinct formulas, such as $(k_1+k_2)k_3$ and $k_1k_3+k_2k_3$, can define the same covariance. \emph{Compiling} a tree means choosing, for each component, a representation from which sample paths are cheap to draw: the spectral (Fourier) representation for stationary components, a basis-function expansion with Gaussian coefficients for finite-rank components, or a state-space recursion for Wiener-type components.

We now formalize SPECTOR as a compiler for compositional stochastic-process programs, showing how efficient kernel realizations can be composed recursively while preserving the semantics of an arbitrary sum-product kernel expression. We view a kernel expression as an \emph{algebraic program}: base kernels form the leaves, while sums and products define its operators. We first establish a general covariance-consistency result independent of any particular representation. We then derive spectral and feature-space semiring structures that enable stronger law-preserving compilation. These results underlie \methodname{}, which recursively dispatches each subtree to its most efficient available realization: spectral, feature-space, or direct time-domain, without dense covariance construction or factorization. We then describe the full \methodname{} generation pipeline, including the expanded kernel bank, sampling procedure, and augmentations.
To streamline the presentation, we compactly present theoretical results and leave references and proofs to Appendix~\ref{sec:related_work} and ~\ref{sec:proofs}.

\textbf{Realization Theory for Compositional Kernel Programs.}
Let \(\mathcal{B}\) be a bank of positive-semidefinite base kernels, and let \(\mathcal{T}\) denote any finite expression formed from elements of \(\mathcal{B}\) using kernel addition and pointwise multiplication, as illustrated in Figure~\ref{fig:fig1}. Since positive-semidefinite kernels are closed under these operations, their evaluations lie in a commutative semiring \citep{berlinet2012reproducing}.
We write \(k_{\mathcal T}=\operatorname{Eval}_{K}(\mathcal{T})\) for the resulting kernel. The syntax \(\mathcal{T}\) specifies how base kernels are composed; its kernel semantics is \(\operatorname{Eval}_{K}(\mathcal{T})\).
On a finite grid, pointwise kernel multiplication corresponds to the Hadamard product of the associated Gram matrices \citep{grenander2013toeplitz}.
Examples and remarks on singular and degenerate kernels are provided in Appendix~\ref{sec:kernel_program_examples}.

We now distinguish this kernel semantics from its stochastic realization: \(\mathcal{B}\) contains covariance kernels, whereas \(\mathcal{R}\) contains random processes whose covariances realize those kernels. Let $\mathcal{R}$ denote the set of zero-mean second-order stochastic processes on the index set: random functions $f$ with $\mathbb{E}[f(t)]=0$ and $\mathbb{E}[f(t)^2]<\infty$ for every $t$. Each base-kernel occurrence at a leaf of the expression tree, $k_\ell\in\mathcal{B}$, is associated with an independent $f_\ell\in\mathcal{R}$ satisfying $\operatorname{Cov}\bigl(f_\ell(t),f_\ell(t')\bigr)=k_\ell(t,t').$ We then define realization composition by pointwise path addition and multiplication:
$$
(f_a\oplus f_b)(t)=f_a(t)+f_b(t),
\qquad
(f_a\odot f_b)(t)=f_a(t)f_b(t).
$$
For \emph{independent} $f_a,f_b\in\mathcal{R}$ with covariance kernels $k_a$ and $k_b$, these operations reproduce kernel addition and multiplication at the covariance level: $\operatorname{Cov}[f_a\oplus f_b] = k_a+k_b$, $\operatorname{Cov}[f_a\odot f_b] =
k_ak_b.$ Based on this, we have the following result, which is proven in Appendix~\ref{sec:realization_tree_homomorphism_proof}.
\begin{proposition}[Covariance consistency of realization trees]
\label{prop:realization_tree_covariance}
Let $\mathcal{T}$ be any finite sum-product expression whose leaf occurrences are assigned independent zero-mean realizations with the corresponding covariance kernels. If $\operatorname{Eval}_{R}(\mathcal{T})$ evaluates the same expression using $\oplus$ and $\odot$ in realization space, then $\operatorname{Eval}_{R}(\mathcal{T})\in\mathcal{R}$ and $\operatorname{Cov}\!\left[\operatorname{Eval}_{R} (\mathcal{T})\right] = \operatorname{Eval}_{K}(\mathcal{T}).$
\end{proposition}

The significance of Proposition~2.1 is algorithmic: it lifts local realizations of base kernels to arbitrary finite sum-product expression trees. Appendix~\ref{sec:free_semiring_interpretation} formalizes why this realization semantics is distinct from a semiring homomorphism. Consequently, a composite prior can be executed recursively in realization space without first materializing the composite kernel or its covariance matrix. Appendix~\ref{sec:realization_tree_example} gives a concrete example. This construction preserves covariance but need not preserve the full stochastic-process law: products of Gaussian processes are generally non-Gaussian.

\textbf{Law-preserving compilation.} In the following result, which is proven in Appendix~\ref{sec:spectral_tree_homomorphism_proof}, we show that stronger law-preserving realizations are possible for stationary  kernels.

\begin{proposition}[Spectral isomorphism for compositional kernel trees]
\label{prop:spectral_tree_homomorphism}
Let $\mathcal{K}_{\mathrm{stat}}$ be the semiring of continuous stationary positive-semidefinite kernels on $\mathbb{R}$ under addition and multiplication, and let $\mathcal{M}_{+}$ be the semiring of finite nonnegative symmetric measures under addition and convolution. By Bochner's theorem, the spectral map $\mathcal{S}: (\mathcal{K}_{\mathrm{stat}},+,\cdot) \to (\mathcal{M}_{+},+,\ast)$
is a semiring isomorphism. Hence, for any finite sum-product tree $\mathcal{T}$ with stationary leaves, $\mathcal{S}\!\left(\operatorname{Eval}_{K}(\mathcal{T})\right)=\operatorname{Eval}_{\mathcal S}(\mathcal{T}).$
\end{proposition}
For \methodname{}, the key consequence is that the Fourier-domain identities implied by Bochner’s theorem \citep{bochner1933monotone,rudin2017fourier} induce compositional compiler rules over arbitrary expression trees: kernel sums remain sums, while products become spectral convolutions. For zero-mean GPs, this equivalence also preserves the process law.
Appendix~\ref{sec:spectral_commuting_diagram} displays a commuting diagram.

This representation becomes computationally useful only if the composite spectral measure can be sampled without constructing it. The following theorem, proven in Appendix~\ref{sec:thm:compilation_proof}, provides this step. \methodname{} turns the syntax of a stationary sum-product subtree into a recursive frequency-sampling program: sum nodes route draws to one child according to spectral mass, while product nodes add independent child frequency draws. The composite spectral density is never formed explicitly.
\begin{theorem}[Spectral tree compilation]
\label{thm:compilation}
Let $\mathcal{T}$ be a finite sum-product tree of stationary kernels with spectral measure $\mu_{\mathcal T}=\operatorname{Eval}_{\mathcal S}(\mathcal T)$ and $k_{\mathcal T}(0)>0$. Its normalized spectral law $p_{\mathcal T}=d\mu_{\mathcal T}/k_{\mathcal T}(0)$ can be sampled exactly by recursively drawing a frequency $\omega_{\ell}\sim d\mu_\ell/k_\ell(0)$ at each leaf $\ell$, selecting a child of a sum node $(a,b)$ with probability proportional to $k_a(0)$ and $k_b(0)$, and returning $\omega_a+\omega_b$ from independent child draws at a product node $(a,b)$. Thus, the resulting program $\mathcal P_{\mathcal T}$ samples exactly from the normalized spectral measure represented by $\operatorname{Eval}_{\mathcal S}(\mathcal T)$.
\end{theorem}

\citet{kim2016scalable} show how to sample spectral frequencies for the sum or product of two stationary kernels using a variance-weighted mixture or the sum of independent draws, respectively. They use these rules to construct a stochastic random Fourier feature bound on the negative log-determinant term of the GP log marginal likelihood (which, in their experiments, was looser than
a Nystr\"om alternative). Theorem~\ref{thm:compilation} lifts these pairwise rules to a recursive sampler and proves that it draws exactly from the normalized spectral measure of any finite stationary sum-product tree. Proposition~\ref{cor:sampler} (stated in Appendix~\ref{sec:cor:sampler_proof}) turns this into a covariance-free time-domain realization via $M$ frequency draws,
\begin{equation}
\label{eq:rff_synthesis}
f_M(t) = \sqrt{\frac{2\,k(0)}{M}}
\sum_{m=1}^{M}
\cos(\omega_m t+b_m),
\end{equation}
and it establishes that $f_M$ has unbiased target covariance, $\mathbb{E}\!\left[f_M(t)f_M(t')\right] = k(t-t') \text{ for all } t,t'$; and that its finite-dimensional distributions converge to the target GP law at the rate $O(M^{-1/2})$. The compiler needs only a frequency sampler and the zero-lag mass at
each leaf. For example, the squared-exponential kernel
$k_{\mathrm{SE}}(\tau)=\sigma^2\exp(-\tau^2/(2\ell^2))$ requires
a single Gaussian draw $\omega\sim\mathcal{N}(0,\ell^{-2})$ per
sampled frequency. Theorem~\ref{thm:compilation} extends this simplicity compositionally, compiling sum and product structure into a recursive program of child selection and frequency addition. For a tree with $n$ leaves,
Algorithm~\ref{alg:spectral_tree_sampler} in
Appendix~\ref{ssec:spectral_tree_sampler_algo} draws $M$ frequencies
in $O(nM)$ time and evaluates the path at $T$ time points in $O(MT)$
time. This allows \methodname{} to draw a fresh kernel expression for
each training example and generate its path without constructing the
composite spectrum or a $T\times T$ covariance matrix.

We next turn to nonstationary kernels, for which Bochner-based spectral compilation is generally unavailable. For the important class of \emph{finite-rank kernels}, $k_{\mathrm{FR}}(t,t')=\psi(t)^\top\psi(t')$ with $\psi(t)\in\mathbb{R}^r$, drawing $z\sim\mathcal{N}(0,I_r)$ and setting $f(t)=\psi(t)^\top z$ gives an exact GP realization in $O(rT)$ time. This class includes several useful nonstationary trend and growth kernels; representative examples and their feature maps are given in Appendix~\ref{sec:finite_rank_examples}. 

Feature-map composition for finite-rank kernels provides a second representation algebra: sums map to concatenation and products to tensor products, allowing the compiler abstraction to operate on nonstationary finite-rank subtrees. Proposition~\ref{prop:feature_tree_homomorphism}, proven in Appendix~\ref{sec:feature_tree_homomorphism_proof}, formalizes this.
\begin{proposition}[Finite-rank feature homomorphism]
\label{prop:feature_tree_homomorphism}
Let $\mathcal{K}_{\mathrm{FR}}$ be the semiring of finite-rank positive-semidefinite kernels under addition and multiplication. Let $\mathcal{F}_{\mathrm{FR}}$ be the semiring of finite-dimensional feature maps under concatenation and tensor product. The map $\kappa:(\mathcal{F}_{\mathrm{FR}},\oplus,\otimes)\to(\mathcal{K}_{\mathrm{FR}},+,\cdot)$, defined by $\kappa([\psi])(t,t')=\psi(t)^\top\psi(t')$, is a surjective semiring homomorphism. Hence, for any finite sum-product tree $\mathcal{T}$ with finite-rank leaves, $\kappa\!\left(\operatorname{Eval}_{\mathcal F}(\mathcal{T})\right)=\operatorname{Eval}_{K}(\mathcal{T}).$
\end{proposition}
Hence, the $O(rT)$ realization extends from individual kernels to entire finite-rank subtrees, with sums compiled by feature concatenation and products by tensor products. Thus, finite-rank subtrees inherit a representation-space algebra analogous to the spectral algebra above, allowing entire subtrees to be compiled in $\mathcal{F}_{\mathrm{FR}}$ without materializing its kernel. Under this view, spectral and finite-rank feature compilation are two instances of the same pattern. The compositional program is evaluated in a representation semiring, while semiring homomorphism: $\mathcal{S}$ from kernels to spectral measures,
$\kappa$ from feature representations to kernels, ties that evaluation to the kernel semantics. This perspective makes the framework extensible: incorporating a new base kernel requires specifying its realization in an appropriate target space, after which the corresponding semiring operations determine its compositions. A formal free-semiring
interpretation of this insight is given in Appendix~\ref{sec:free_semiring_interpretation}.

Feature-space compilation is exact, but products multiply feature dimension: if $k_1$ and $k_2$ have ranks $r_1$ and $r_2$, then $k_1k_2$ has rank at most $r_1r_2$ (see Corollary~\ref{cor:feature_dimension} in Appendix~\ref{sec:feature_tree_homomorphism_proof}). Naive feature-product compilation can cause multiplicative rank growth. SPECTOR therefore uses \emph{Gaussian modulation} for mixed finite-rank $\times$ Gaussian subtrees, replacing explicit tensor products with independent GP realizations. The following proposition, proven in Appendix~\ref{sec:prop:gaussian_modulation_proof}, formalizes this.
\begin{proposition}[Gaussian modulation]
\label{prop:gaussian_modulation}
Let $k_{\mathrm{FR}}(t,t')=\sum_{j=1}^r\psi_j(t)\psi_j(t')$ and let $g_j\overset{\mathrm{ind}}{\sim}\mathcal{GP}(0,k_g)$. Then
$f(t)=\sum_{j=1}^r\psi_j(t)g_j(t)$ satisfies $f\sim\mathcal{GP}\!\left(0,k_{\mathrm{FR}}k_g\right).$
\end{proposition}
Gaussian modulation avoids tensor-product expansion by replacing the scalar Gaussian coefficients of a finite-rank representation with independent realizations of the second process, preserving both product covariance and the full GP law.  If each $g_j$ is generated using the spectral sampler with $M$ frequencies, then the cost is $O(rMT)$. When both factors are finite rank, the construction reduces to the tensor-product feature representation of Proposition~\ref{prop:feature_tree_homomorphism}.

\textbf{Direct time-domain realization.} An important class of \emph{recursive kernels}, useful for modeling stochastic trends and drift, lacks finite-rank representations, but admits finite-dimensional linear Gaussian state-space forms and efficient recursive sampling. The Wiener kernel $k_{\mathrm W}(t,t')=\sigma^2\min(t,t')$ is sampled by Gaussian increments $f(t_i)=f(t_{i-1})+\epsilon_i$, with $\epsilon_i\sim\mathcal N(0,\sigma^2(t_i-t_{i-1}))$. An order-$n$ integrated Wiener kernel follows from $n$ successive cumulative sums, each costing $O(T)$. More generally, finite-dimensional linear Gaussian state-space kernels admit recursive covariance-free sampling. Appendix~\ref{sec:infinite_rank_examples} provides further examples. 

Composition in this space follows Proposition~\ref{prop:realization_tree_covariance}: sums are law-preserving, while products preserve only covariance. For example, if $B$ is Wiener and $g$ an independent stationary realization with $M$ spectral features, then $f(t)=B(t)g(t)$ has covariance $\sigma^2\min(t,t')\,k_{\mathrm{stat}}(t-t')$ at cost $O(MT)$. Direct time-domain realization also supports non-Gaussian leaves; for example, Student-$t$ noise shares white noise's covariance but has heavy-tailed marginals. Since Proposition~\ref{prop:realization_tree_covariance} requires only zero-mean second-order realizations, such leaves compose while preserving covariance. The resulting law is generally non-Gaussian and not determined by the composite kernel alone: distinct trees can share the same kernel yet differ in higher-order moments (Appendix~\ref{sec:free_semiring_interpretation}).

The resulting compiler uses a hierarchy of increasingly general execution rules: exact spectral compilation for stationary subtrees; feature-space compilation for finite-rank subtrees; Gaussian modulation for compatible mixed products; and covariance-preserving realization composition as fallback.

\textbf{\methodname{} Generation Pipeline.} The preceding results enable covariance-free compilation and sampling of compositional priors. We now describe the full \methodname{} pipeline, combining an expanded base kernel bank with augmentations that add structure beyond kernel composition.

\textit{Expanded Kernel Bank} demonstrates the compiler’s extensibility: new base kernels require only a realization, while the existing compilation rules apply unchanged. We expand KernelSynth's five base kernels to 18, spanning stationary correlation, periodicity, noise, trend and growth, and regime/transient behavior (Table~\ref{tab:expended_kernel_bank}). The bank uses heterogeneous realizations: stationary kernels compile spectrally, finite-rank nonstationary kernels in feature space, and recursive kernels such as Wiener and integrated Wiener directly in time. This broadens the compositional vocabulary while remaining covariance-free and supporting non-Gaussian processes, such as Student-$t$ noise with white-noise covariance and heavy-tailed marginals. Each bank entry specifies a covariance kernel together with a sampling rule; different process laws may share the same covariance kernel. \methodname{} samples $K\sim\mathrm{Uniform}\{1,\ldots,5\}$ base kernels from the weighted bank and folds them left-associatively into a sum-product program. Full definitions, hyperparameters, sampling probabilities, and realization details appear in Appendix~\ref{sec:kernel_bank_details}.

\textit{Augmentations.} We complement the compositional prior with augmentations from recent synthetic-pretraining pipelines: SCM propagation through nonlinear DAGs for cross-series dependence~\citep{xie2026cauker}, value-space transforms such as quantization~\citep{moroshan2025tempopfn}, and TiRex-style spike injection and piecewise-linear amplitude modulation~\citep{auer2026tirex}. These add nonlinear coupling, discrete observations, impulsive events, and time-varying scale beyond the base stochastic-process prior. Implementation details and parameter distributions are given in Appendix~\ref{sec:augmentation_details}.

\textit{Path Generation.} Given a sampled sum-product tree, \methodname{} recursively dispatches each subtree to its strongest realization: spectral for stationary subtrees, feature-space for finite-rank subtrees, and direct time-domain sampling for structured nonstationary base kernels. Mixed products use Gaussian modulation when applicable and otherwise the covariance-preserving composition of Proposition~\ref{prop:realization_tree_covariance}. Paths are evaluated directly on the requested grid and passed to the augmentation layer without materializing dense covariance. Full sampling algorithms appear in Appendix~\ref{ssec:spector_algorithm_detailed}.

\vspace{-2mm}
\section{Empirical Results}
\label{sec:experiments}
\vspace{-2mm}

This section on our empirical results is structured as follows. First, we discuss the details of the benchmarks, baseline and the evaluation protocol. Then, we summarize key empirical results of \methodname{} in comparison to baseline synthetic priors and hybrid synthetic-real priors. Finally, we ablate the different design choices present in \methodname{}.

\begin{figure*}[t]
\centering
\includegraphics[width=\textwidth]{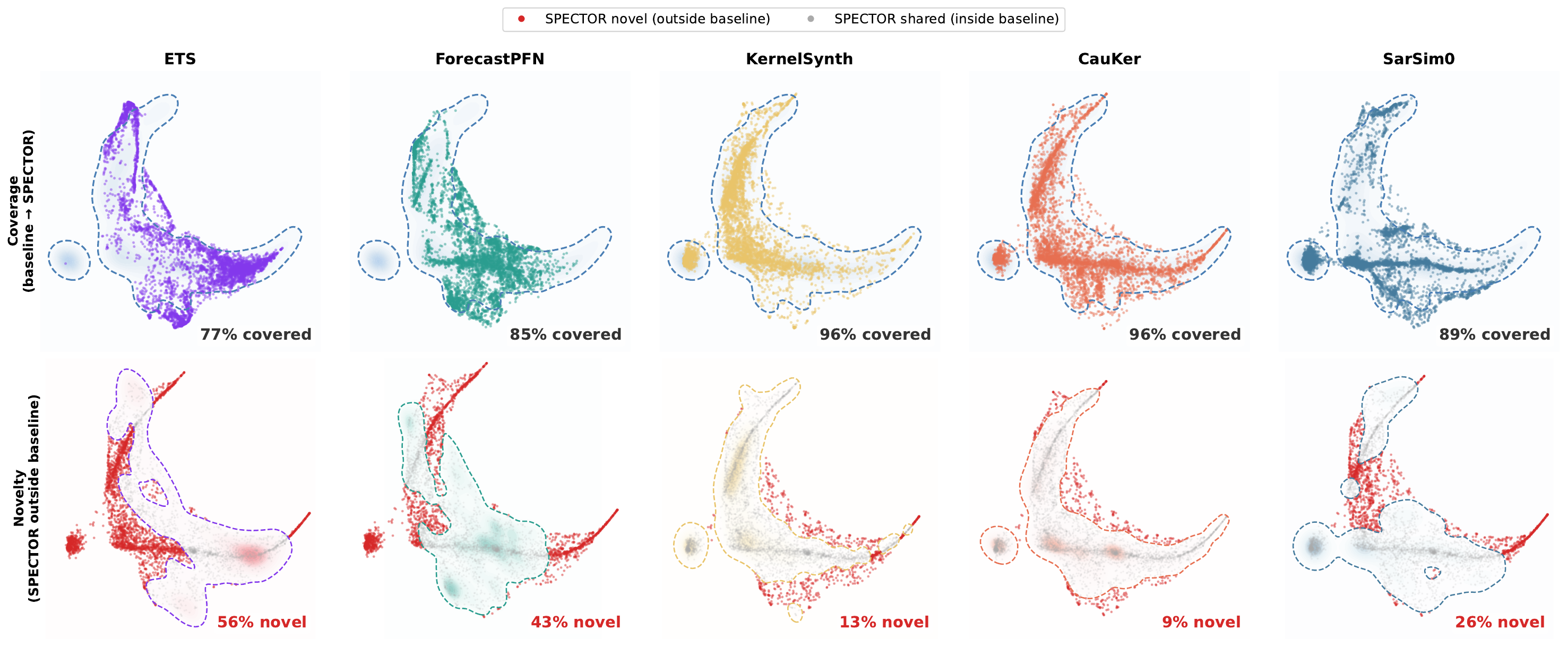}
\caption{
\textbf{\methodname{} covers 77-96\% of prior generators while introducing additional coverage.}
UMAP density contours of \methodname{} vs.\ competing synthetic priors. \textbf{Top row}: baseline points overlaid on \methodname{}'s 95\%-KDE contour (coverage). \textbf{Bottom row}: \methodname{} points outside the baseline's contour highlighted in red (novelty).}
\vspace{-8pt}
\label{fig:umap_supersedes}
\vspace{-3mm}
\end{figure*}

\vspace{-2mm}
\subsection{Benchmarks, baselines, models and training methodology}
\textbf{Benchmarks.}
We evaluate on three standard and comprehensive zero-shot forecasting benchmarks spanning diverse domains, frequencies, and horizon lengths. (1) \textbf{M-Series} \citep{makridakis1982m1,makridakis2000m3,makridakis2020m4, athanasopoulos2011tourism} totaling over 100{,}000 series at yearly, quarterly, monthly, and weekly frequencies. (2) \textbf{GiftEval}~\citep{aksu2024gifteval} provides 97 univariate and multivariate tasks across seven domains, ten frequencies and evaluated over short, medium, and long horizons.
(3) \textbf{FEV-Bench}~\citep{shchur2025fev} covers frequencies from subhourly to yearly across univariate, multivariate, and covariate tracks. For a common inference setting across the six architectures, the main experiments treat all tasks as univariate forecasting problems: multivariate targets are forecast separately and covariates are unused. A separate Chronos2 evaluation with multivariate and covariate-aware inference is reported in Table~\ref{tab:chronos2_multivariate_adaptation}. We report Skill Score ($\uparrow$) and Pairwise Win Rate \citep{shchur2025fev}. The underlying metric is scaled CRPS (sCRPS) for M-Series and GiftEval, and scaled quantile loss (SQL) for FEV-Bench. More details are in Appendix~\ref{sec:benchmark_details}; point-forecasting results using MASE are reported in Appendix~\ref{sec:additional_results}.

\textbf{Baselines.}
We compare \methodname{} against five synthetic data generators spanning kernel-based and parametric simulation paradigms. \textbf{KernelSynth}~\citep{ansari2024chronos} samples Gaussian processes from random sums and products of five base kernels: RBF, ExpSineSquared, RationalQuadratic, linear, and white noise. \textbf{ForecastPFN}~\citep{dooley2023forecastpfn} generates trend-seasonality-noise trajectories from a multiplicative structural model with Weibull-distributed noise. \textbf{ETS}~\citep{hyndman2008forecasting} simulates the error-trend-seasonality state-space family, including damped trends and multiplicative errors. \textbf{SarSim0}~\citep{oreshkin2026sarsim0} combines seasonal ARIMA trajectories with bi-seasonal superposition and heavy-tailed noise, while \textbf{CauKer}~\citep{xie2026cauker} augments KernelSynth with randomized structural causal model to induce non-linear transformations and dependencies across generated series.
Both \methodname{} and SarSim0 generates data on the fly during training. For other baseline generators, following the setup in SarSim0 \citep{oreshkin2026sarsim0}, we generate a fixed corpus of 10 million series offline and load it from disk during training due to substantial generation cost.

\textbf{Models and training methodology.}
To evaluate the model-agnostic effectiveness of all synthetic generators including \methodname{}, we consider six variants spanning a wide architectural spectrum: the MLP-based N-BEATS~\citep{oreshkin2020nbeats}, the CNN-based MQCNN~\citep{wen2017multi}, Transformer-based PatchTST-FM~\citep{wen2026revisiting} and Chronos2~\citep{ansari2025chronos2}, the state-space-based S4D~\citep{gu2022parameterization,yu2025tuning}, and the xLSTM-based TiRex~\citep{auer2026tirex}. PatchTST-FM, Chronos2 and TiRex use patching; the remaining models process the sequence directly. 
All models are trained for probabilistic forecasting using the multi-quantile pinball loss~\citep{koenker1978quantile}.
We use a shared training protocol across pretraining generators. Training uses a maximum sequence length $L=1024$ 
and forecast horizon $H=128$. Model-specific architectural and optimization details are provided in Appendix~\ref{sec:training_details}.

\vspace{-2mm}
\begin{table}[htbp]
\centering
\small
\setlength{\tabcolsep}{3pt}
\renewcommand{\arraystretch}{0.95}
\caption{
\textbf{Pretraining with \methodname{} positively transfers across benchmarks and model architectures.}
Zero-shot Probabilistic Forecasting Performance at context length of $1024$ (Skill Score \% $\uparrow$). Skill Scores are computed
w.r.t sCRPS for M-Series and GiftEval,
and w.r.t SQL for FEV-Bench. \methodname{} consistently outperforms all baseline generators across all models and benchmarks. \textbf{Bold} indicates best, and \underline{underlined} indicates second best.}
\label{tab:main_result_1}
\begin{tabular}{lcccccc}
\toprule
\textbf{Generator} & N-BEATS & MQCNN & Chronos-2 & PatchTST-FM & S4D & TiRex \\
\midrule
\multicolumn{7}{l}{\emph{M-Series}} \\
ETS & 13.20 & 7.65 & 8.83 & 12.76 & 12.97 & 9.46 \\
ForecastPFN & 5.47 & 1.80 & 6.20 & 9.51 & 7.57 & 9.91 \\
KernelSynth & 1.45 & 1.55 & $-$0.44 & 1.94 & 6.07 & $-$1.51 \\
CauKer & 9.21 & \underline{11.49} & 7.10 & 13.23 & 15.41 & 12.35 \\
SarSim0 & \underline{13.30} & 1.37 & \underline{15.51} & \underline{14.88} & \underline{17.38} & \underline{13.65} \\
\textbf{\methodname{} (Ours)} & \textbf{17.72} & \textbf{16.84} & \textbf{16.20} & \textbf{20.96} & \textbf{21.21} & \textbf{18.02} \\
\midrule
\multicolumn{7}{l}{\emph{GiftEval}} \\
ETS & 15.36 & 10.02 & 22.40 & 19.75 & 22.34 & 15.55 \\
ForecastPFN & 20.56 & 9.44 & 23.03 & 17.21 & 19.33 & 12.74 \\
KernelSynth & 29.21 & 26.65 & 30.73 & 30.00 & 32.14 & 23.41 \\
CauKer & \underline{36.64} & \underline{33.99} & \underline{41.23} & \underline{39.76} & \underline{40.90} & \underline{38.95} \\
SarSim0 & 30.25 & 23.13 & 31.00 & 32.29 & 32.11 & 21.55 \\
\textbf{\methodname{} (Ours)} & \textbf{40.33} & \textbf{35.28} & \textbf{45.56} & \textbf{43.72} & \textbf{43.03} & \textbf{41.30} \\
\midrule
\multicolumn{7}{l}{\emph{FEV-Bench}} \\
ETS & 24.37 & 20.33 & 23.79 & 25.16 & 26.02 & 22.52 \\
ForecastPFN & 26.28 & 19.29 & 26.75 & 28.78 & 27.91 & 25.19 \\
KernelSynth & 25.85 & 23.21 & 24.93 & 28.50 & 30.53 & 22.52 \\
CauKer & \underline{34.28} & \underline{31.80} & \underline{33.78} & \underline{36.59} & \underline{37.99} & \underline{34.98} \\
SarSim0 & 29.62 & 22.94 & 31.75 & 31.34 & 32.19 & 29.26 \\
\textbf{\methodname{} (Ours)} & \textbf{36.58} & \textbf{34.08} & \textbf{37.63} & \textbf{39.99} & \textbf{39.96} & \textbf{37.43} \\
\bottomrule
\end{tabular}
\vspace{-18pt}
\end{table}
\subsection{Main Experimental Results}
\vspace{-2mm}

We evaluate \methodname{} along five axes.
(i) \textbf{Coverage:} Does \methodname{} cover a broader set of temporal patterns, when compared to existing synthetic generators?
(ii) \textbf{Architectural Robustness:} Are the benefits of \methodname{} architecture agnostic?
(iii) \textbf{Necessity:} Can \methodname{} be recovered by a mixture of prior generators?
(iv) \textbf{Scalability:} Is \methodname{} efficient enough for on-the-fly generation at the context lengths used by modern TSFMs?
(v) \textbf{Competitiveness:} Can \methodname{} pretrain TSFMs that are competitive with analogs trained on real and synthetic corpora?
\label{sec:results}

\textbf{Coverage.} To study the coverage of \methodname{}, we generate 5{,}000 length-1024 series from each generator, and we embed all max-normalized series jointly into a two-dimensional UMAP space. For each source, we fit a kernel density estimate (KDE) and define its 95\%-density contour. We measure \emph{coverage} of a baseline by \methodname{} as the fraction of baseline samples falling inside the \methodname{} contour, and \emph{novelty} as the fraction of \methodname{} samples falling outside the corresponding baseline contour. Figure~\ref{fig:umap_supersedes} reveals two consistent patterns.
(i) %
Baseline samples largely lie within the region occupied by \methodname{}, with 77--96\% of each baseline covered by its contour, showing
that \methodname{} captures most temporal patterns.
(ii) %
Conversely, 9--56\% of \methodname{} samples fall outside the corresponding baseline contours, indicating that its expanded kernel bank and composition rules generate substantial structure not represented by any single competing prior. Together, these results suggest that \methodname{} provides a broader empirical pretraining distribution: it captures much of the variation produced by existing generators, while extending into additional regions of the time-series representation space.

\textbf{Architectural Robustness.}
Table~\ref{tab:main_result_1} shows how
\methodname{} achieves the best average Skill Score in every one of the 18 architecture-benchmark combinations, outperforming ETS, ForecastPFN, KernelSynth, CauKer, and SarSim0 across all three benchmarks. The gains persist across substantially different benchmarks, indicating that the compositional prior provides a broadly transferable training signal.
To validate that the performance gain of \methodname{} is robust to benchmark composition, we also report \methodname{}'s pairwise win rate with 95\% confidence interval in Figure~\ref{fig:fig1}(b), demonstrating that \methodname{} outperforms baseline generators 74--91\% across all tasks in the three benchmarks.
The advantage of \methodname{} holds across MLP, CNN, Transformer, state-space, and xLSTM architectures, suggesting that the gains arise primarily from the \methodname{} prior diversity rather than from model family compatibility. Additional metrics and frequency / horizon breakdowns are reported in Appendix~\ref{sec:additional_results}.

\textbf{Necessity.} We now examine how the performance of \methodname{} changes when mixed with other synthetic generators, as
recent work suggests that mixtures outperform single source training
~\citep{nagpal2026mix,moroshan2025tempopfn}.
To this end, we train PatchTST-FM on a uniform mixture of all six generators and also on a uniform mixture that includes all but one source. As seen in Figure~\ref{fig:mixture_ablation} in Appendix~\ref{sec:mixture_ablation}, the full mixture improves over some single sources like SarSim0 and CauKer, but not over \methodname{} on M-Series and FEV-Bench, while marginally (+0.2) on GiftEval.
Moreover, removing \methodname{} causes the largest degradation among mixture ablations, reducing Skill Score by 2.5 points on GiftEval and 3.0 points on FEV-Bench. These results suggest that the evaluated generator mixture does not recover \methodname{}'s transfer benefit.

\begin{figure}[!t]
\centering
\newlength{\hfpanelheight}
\settoheight{\hfpanelheight}{\includegraphics[width=0.47\textwidth]{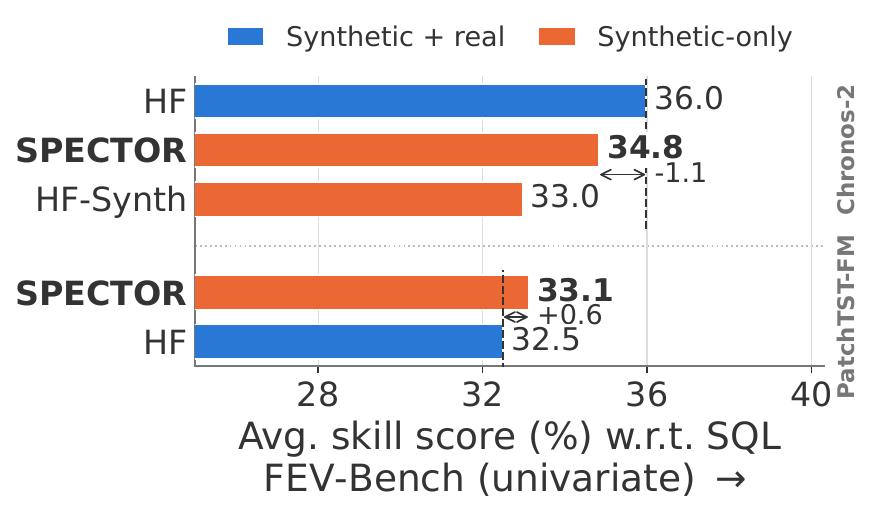}}
\makebox[\textwidth][c]{%
\includegraphics[height=\hfpanelheight]{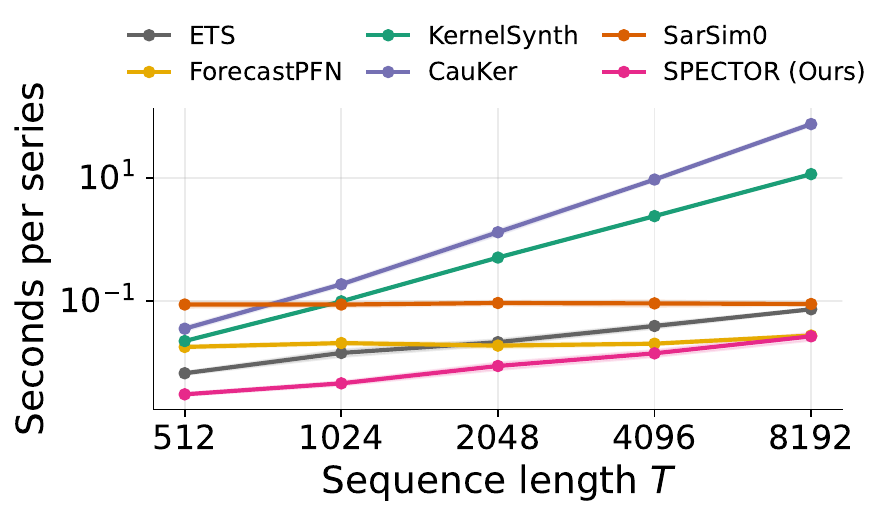}%
\includegraphics[height=\hfpanelheight]{figures/hf_comparison_fev_univariate_sql.pdf}%
}
\caption{\textbf{\methodname{} scales better that other generators, while being competitive with checkpoints trained on real and synthetic data.} \textbf{Left:} Generation time per series (single CPU core, mean over 10 runs) vs. sequence length $T$. %
\textbf{Right:} \methodname{}-pretrained models against pretrained checkpoints approach or exceed real-synthetic pretrained checkpoints in Fev-Bench univariate.}
\vspace{-20pt}
\label{fig:speed_gap_comparison_combined}
\end{figure}

\textbf{Scalability.} 
We benchmark all synthetic generators on a single CPU core using batches of 64 series with $T$ up to $8192$, reporting the mean over 10 runs; \methodname{} uses $M=64$ spectral features. Figure~\ref{fig:speed_gap_comparison_combined} (left) shows two distinct scaling regimes. While KernelSynth and CauKer scale cubically with sequence length due to dense covariance factorization, \textit{\methodname{} scales linearly with $T$}, closely tracking fast parametric simulators such as ETS while retaining compositional kernel diversity. At $T=8192$, \methodname{} remains subseconds per series, making on-the-fly generation during training practical even at long contexts.

\textbf{Competitiveness.} A key question for synthetic-only pretraining is how closely it can approach models pretrained on large real-world corpora. We compare \methodname{}-pretrained Chronos-2~\citep{ansari2025chronos2} and PatchTST-FM~\citep{wen2026revisiting} against their published HuggingFace checkpoints pretrained on real and synthetic data.
Both \methodname{}-pretrained variants are trained with maximum context length of $8192$, matching the HF variants.
Because Chronos-2 pretraining data overlaps with GiftEval and our variants are pretrained on univariate forecasting only, all variants are evaluated using univariate inference mode on the Fev-Bench univariate subset.
For Chronos-2, we also include the published synthetic-only checkpoint (HF-synth), pretrained on Chronos-2's own mixture of synthetic generators. Figure~\ref{fig:speed_gap_comparison_combined} (right) shows two findings. (i) \textit{Near-parity with hybrid pretraining:} PatchTST-FM pretrained solely on \methodname{} exceeds its real+synthetic HF checkpoint (33.1 vs.\ 32.5 Skill Score), while Chronos-2 trails its corresponding HF checkpoint by only 1.2 points. (ii) \textit{Stronger synthetic-only pretraining:} for Chronos-2, \methodname{} also outperforms the published synthetic-only checkpoint by 1.9 points (34.8 vs.\ 33.0), despite using a single synthetic prior rather than a mixture of generators.
These results highlight the breath of patterns captured by \methodname{} which do not necessitate real-world corpora to achieve the best results.

\vspace{-2mm}
\subsection{Ablation Studies}
\vspace{-2mm}

\begin{figure}
    \centering
\includegraphics[width=0.9\linewidth]{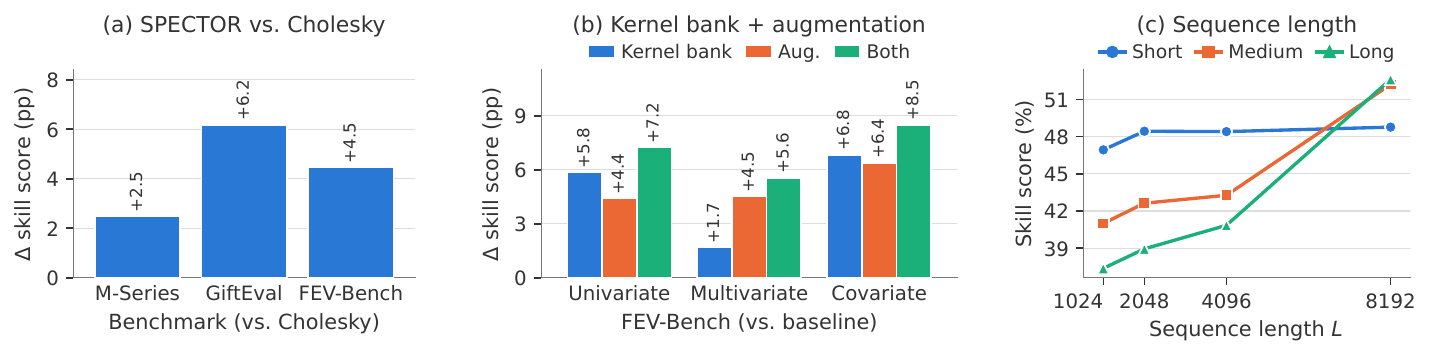}
    \caption{
    \textbf{Ablation results} using PatchTST-FM on the effect of (a) SPECTOR sampling, (b) kernel-bank expansion and augmentation, and (c) sequence length. Full results are reported in Table~\ref{tab:ablations_combined}.
    }
\label{fig:ablation_combined}
\vspace{-16pt}
\end{figure}

We conduct a series of ablations using PatchTST-FM to isolate the impact of the \methodname{} sampling procedure, augmentation, kernel-bank diversity, and sequence length (Figure~\ref{fig:ablation_combined} and Table~\ref{tab:ablations_combined}).

\textbf{Finite-feature realization turns approximation into a pretraining advantage.} Holding the kernel bank fixed to KernelSynth's legacy five-kernel prior, with no augmentation and the same pretraining sample budget for PatchTST-FM, Figure~\ref{fig:ablation_combined} shows that SPECTOR's finite-feature realization improves downstream performance by +2.5--6.3 pp across three benchmarks. Although the compiled spectral law is exact, finite-\(M\) path synthesis is \emph{not} an exact GP draw; we hypothesize that this induces \emph{implicit regularization}, constraining the effective spectral complexity of composite kernels through a finite set of sampled frequencies. This effect becomes increasingly pronounced for deeper compositions, where we observe up to $1.5\times$ lower mid- and high-frequency energy while retaining the low-frequency structure of the exact prior (Figure~\ref{fig:spectral_analysis_k_level}). This spectral attenuation provides a possible connection to the role of high-frequency suppression in \textit{diffusability}~\citep{skorokhodov2025improving}, and it might explain why the finite-feature approximation can improve rather than degrade pretraining performance. We provide further observational analysis of the differences between the two sampling procedures in Appendix~\ref{sec:sampling_analysis}, leaving a causal analysis of this phenomenon to future~work.

\textbf{Expanded kernel bank and augmentation provide complementary benefits.} We next study the role of expanded kernel bank and augmentation within \methodname{}. Figure~\ref{fig:ablation_combined} shows that expanding the kernel bank yields significant gains on univariate and covariate subsets (univariate with unused covariates) of FEV-Bench, suggesting that increased kernel diversity primarily benefits the diversity of univariate temporal dynamics. Adding augmentations improves the performance across all subsets, but it shows better advantage than kernel bank expansion in the multivariate subset. Combining kernel bank expansion and augmentation produces the strongest overall performance, indicating that the two components capture complementary sources of diversity and structure. 

\textbf{Longer sequences improve forecasting, motivating scalable sampling.}
Increasing the pretraining sequence length from $1024$ to $8192$ substantially improves performance, especially at longer horizons, up to +15.23 pp on GiftEval long horizons. These gains motivate a sampler that scales linearly with sequence length for computationally feasible long-context synthetic pretraining.

\textbf{\methodname{} remains the best synthetic prior even under shared augmentation.}
To further isolate the contribution of the generator, we apply the same \methodname{} augmentation to baseline generators.
\methodname{} outperforms all augmented baselines across all three benchmarks by +1.89/+1.75/+1.91 pp on M-Series, GiftEval, and FEV-Bench (Table~\ref{tab:ablation_generator_augmentation} in Appendix~\ref{sec:comparison_generator_with_aug}).
To validate that the improvements are robust to benchmark compositions, we follow \citet{shchur2025fev} and report task-level pairwise win rates of \methodname{} against the two strongest augmented baselines, with 95\% confidence intervals obtained by a paired bootstrap over the 210 tasks (Table~\ref{tab:pairwise_winrate_aug_baselines}).
\methodname{} wins on 70.0\% and 71.9\% of tasks against KernelSynth and CauKer, respectively, with both 95\% bootstrap CIs well above 50\%.

\vspace{-2mm}
\section{Conclusion}
\label{sec:conclusion}
\vspace{-2mm}

We have introduced \methodname{}, a realization compiler that makes compositional time-series priors directly executable. By preserving the structure of the kernel sum-product programs and compiling them into efficient realization spaces, \methodname{} avoids dense covariance sampling while retaining broad stochastic-process diversity. This yields linear-in-length generators suitable for long-context, on-the-fly (in-situ) pretraining. Across six forecasting architectures and three benchmark suites, \methodname{} consistently outperforms competing synthetic generators, showing that computational efficiency need not come at the expense of prior diversity or downstream transfer. More broadly, \methodname{} makes the pretraining distribution itself programmable, enabling: \emph{in-situ pretraining}, with effectively unbounded synthetic data generated on demand; \emph{data-induced capability design}, through controlled interventions on the generative prior; and, prospectively, \emph{agentic prior optimization}, where the generator is iteratively modified and evaluated in an automated loop.

\textbf{Limitations and future work.}
\methodname{} leaves a few important directions open. First, generation is empirically fast, but linear-in-\(T\) complexity assumes bounded composition size. Deep finite-rank products can multiply feature dimension, and modulation costs scale with rank. Second, realization classes induce different laws beyond covariance. Finite-\(M\) spectral synthesis departs from the GP limit, yet improves pretraining, suggesting a potentially useful finite-feature implicit regularization effect that remains theoretically unexplained; more broadly, covariance-consistent path composition admits non-Gaussian laws whose potential remains unexplored. Third, the compiler currently uses spectral, feature-space, and direct realizations; other compatible representation algebras, such as wavelets, may unlock additional efficient prior classes. Fourth, the pretraining prior remains manually specified through its base kernels, grammar, hyperparameters, and augmentations; learning or adapting this programmable prior automatically remains open. Lastly, we focus on univariate forecasting to enable a comprehensive evaluation of \methodname{}'s robustness across model architectures and synthetic generators. While preliminary results (Appendix~\ref{sec:multivariate}) show that SPECTOR can be extended to multivariate and covariate-aware forecasting, we leave a systematic investigation of these extensions to future work. 

\clearpage
\subsection*{AI Use Statement}

In this work, we used generative AI tools to assist in the writing of proofs, to implement methods, to interpret results, to provide critical ingredients for proving mathematical claims, to formulate mathematical claims, and to provide feedback on our research methodology and experimental design.
We have not used generative AI tools to generate synthetic data sets, to develop theoretical models or conceptual frameworks, to propose or refine hypotheses, or to clean or reformat datasets; assistance with translation and support for qualitative and thematic data analysis are not applicable to this work.
Additionally, we used generative AI tools to create and modify scientific figures, to draft parts of this manuscript, to summarize and analyze existing literature, and to source and search for information.
We have reviewed all AI-assisted work.
All AI-assisted code was read, verified, and tested for correctness by the authors, and every experimental result reported in this paper was produced by code the authors have inspected.
We take responsibility for the final content of this work, including text, claims or artifacts produced with the aid of generative AI.

\bibliography{main}
\bibliographystyle{tmlr}

\clearpage
\appendix

\section{Glossary of Terminology}
\label{sec:glossary}

Our framework combines building blocks from statistics, algebra and programming languages into a single efficient, end-to-end sampling algorithm. This section defines key terms used in the main text whose meaning may differ across these fields.

\footnotesize
\setlength{\tabcolsep}{4pt}
\renewcommand{\arraystretch}{1.15}
\newcolumntype{P}[1]{>{\raggedright\arraybackslash}p{#1}}
\begin{longtable}{P{0.28\linewidth} P{0.66\linewidth}}
\caption{Glossary of terms used in this paper.}
\label{tab:glossary} \\
\toprule
\textbf{Term} & \textbf{Description} \\
\midrule
\endfirsthead
\multicolumn{2}{l}{\textit{Table~\ref{tab:glossary} (continued)}} \\
\toprule
\textbf{Term} & \textbf{Meaning in this paper} \\
\midrule
\endhead
\bottomrule
\endlastfoot
\multicolumn{2}{l}{\textit{Building blocks of \methodname{}}} \\
Bank; bank entry (App.~\ref{sec:kernel_bank_details}) &
The set of leaf types (base kernels and base processes) from which kernel expressions are built. \\
Expression tree; compositional program $\mathcal{T}$ &
Both expression and program refer to a binary tree with bank entries at the leaves and sum or product at internal nodes. \\
Syntax vs.\ semantics &
The tree $\mathcal{T}$ vs.\ the kernel $\operatorname{Eval}_K(\mathcal{T})$ it evaluates to. \\
Compositional prior &
The distribution over kernel expressions (leaves, hyperparameters, operators) from which \methodname{} draws one per series (Alg.~\ref{alg:sample_expression_tree}). \\
\midrule
\multicolumn{2}{l}{\textit{Statistics / Sampling}} \\
Realization space &
The representation in which a subtree is sampled: spectral, feature space, or direct time domain. \\
Spectral composition (Thm.~\ref{thm:compilation}) &
Recursive frequency sampling for stationary subtrees: a sum node picks a child with probability $\propto k(0)$ (its \emph{spectral mass}); a product node adds the children's frequencies. \\
Feature composition (Prop.~\ref{prop:feature_tree_homomorphism}) &
For finite-rank $k(t,t')=\psi(t)^\top\psi(t')$: sums concatenate features, products take tensor products; the path is $\psi(t)^\top z$, $z\sim\mathcal{N}(0,I)$. \\
Direct time-domain realization (App.~\ref{sec:infinite_rank_examples}) &
Sampling by recursion over time, e.g., Wiener paths or i.i.d.\ Student-$t$ noise. \\
Path composition (Prop.~\ref{prop:realization_tree_covariance}) &
Pointwise sum or product of independent child paths; the \emph{fallback} when no other rule applies. \\
\midrule
\multicolumn{2}{l}{\textit{Programming and algebraic vocabulary}} \\
Compiler; compilation; dispatch &
The recursive procedure (Alg.~\ref{alg:spector_realize}) that assigns each subtree a sampling rule (spectral, feature, Gaussian modulation, then path composition). \emph{Dispatch} refers to corresponding sampling rule. \\
Semiring; homomorphism &
An algebra with sum and product, where product distributes over sum; a homomorphism preserves both. Used to state that the composition rules hold at every node. \\
In-situ pretraining (Sec.~\ref{sec:introduction}) &
Generating synthetic series on the fly during training rather than loading a fixed corpus from disk. \\
\end{longtable}

\section{Complete \methodname{} Generation Procedure.}
\label{ssec:spector_algorithm_detailed}

We decompose the implementation into three stages. Algorithm~\ref{alg:sample_expression_tree} samples a compositional prior from the weighted base kernel bank. Algorithm~\ref{alg:spector_pipeline} shows full \methodname{} generation pipeline. Algorithm~\ref{alg:spector_realize} compiles and realizes the sampled expression using the strongest applicable realization operator. Stationary subtrees invoke the spectral-tree sampler of Algorithm~\ref{alg:spectral_tree_sampler}.

\begin{algorithm}[th]
\caption{Sampling a compositional prior}
\label{alg:sample_expression_tree}
\begin{algorithmic}[1]
\Require Weighted base kernel bank $\mathcal{B}$
\Ensure Expression tree $\mathcal{T}$

\State Draw $K\sim\operatorname{Uniform}{1,2,3,4,5}$
\For{$j=1,\ldots,K$}
\State Sample base kernel $k_j$ from $\mathcal{B}$ according to its weight
\State Sample the hyperparameters of $k_j$
\EndFor

\State $\mathcal{T}\gets k_1$
\For{$j=2,\ldots,K$}
\State Draw $u\sim\operatorname{Bernoulli}(0.5)$
\If{$u=1$}
\State $\mathcal{T}\gets\operatorname{Sum}(\mathcal{T},k_j)$
\Else
\State $\mathcal{T}\gets\operatorname{Prod}(\mathcal{T},k_j)$
\EndIf
\EndFor

\State \Return $\mathcal{T}$
\end{algorithmic}
\end{algorithm}

\begin{algorithm}[th]
\caption{Full \methodname{} generation pipeline}
\label{alg:spector_pipeline}
\begin{algorithmic}[1]
\Require Time points $t_1,\ldots,t_T$, base kernel bank $\mathcal{B}$, spectral feature count $M$
\Require $N_{\mathrm{nodes}}=8$, $N_{\mathrm{channels}}=4$
\Ensure Augmented synthetic paths

\Function{GenerateBasePath}{$t_{1:T},M,\mathcal{B}$}
\State $\mathcal{T}\gets\Call{SampleExpressionTree}{\mathcal{B}}$
\State \Return \Call{Realize}{$\mathcal{T},t_{1:T},M$}
\EndFunction

\State Sample a DAG $G$ with $N_{\mathrm{nodes}}=8$
and maximum in-degree $6$

\For{each root node $i$ of $G$}
\State $z_i\gets\Call{GenerateBasePath}{t_{1:T},M,\mathcal{B}}$
\EndFor

\For{each non-root node $i$ in topological order}
\State Sample
$\sigma_i\in
{\mathrm{linear},\mathrm{ReLU},\mathrm{sigmoid},
\sin,\mathrm{mod},\mathrm{leakyReLU}}$
\State Sample $w_{ij}\sim\mathcal{N}(0,1)$ for
$j\in\operatorname{pa}(i)$
\State
$z_i\gets
\sigma_i\left(
\displaystyle\sum_{j\in\operatorname{pa}(i)}
w_{ij}z_j+b_i
\right)$
\EndFor

\State Select $N_{\mathrm{channels}}=4$ output paths $Y$ from $G$

\For{each path $y$ in $Y$}
\State Draw $u\sim\operatorname{Bernoulli}(0.5)$
\If{$u=1$}
\State Select uniformly
$A\in{\mathrm{Quantization},
\mathrm{SpikeInjection},
\mathrm{AmplitudeModulation}}$
\State Sample the parameters of $A$
\State $y\gets A(y)$
\EndIf
\EndFor

\State \Return $Y$
\end{algorithmic}
\end{algorithm}

\begin{algorithm}[th]
\caption{\methodname{} realization compiler}
\label{alg:spector_realize}
\begin{algorithmic}[1]
\Require Expression node $v$, time points $t_1,\ldots,t_T$, spectral feature count $M$
\Ensure Realized path $f(t_{1:T})$

\Function{Realize}{$v,t_{1:T},M$}

\If{$v$ is a stationary subtree}
    \State \Return \Call{SpectralTreeSample}{$v,t_{1:T},M$}
    \Comment{Algorithm~\ref{alg:spectral_tree_sampler}}
\EndIf

\If{$v$ is a finite-rank subtree}
    \State $\psi_v\gets\Call{CompileFeatureMap}{v}$
    \Comment{$+\mapsto\oplus,\;\times\mapsto\otimes$}
    \State Draw $z\sim\mathcal{N}(0,I_{\dim(\psi_v)})$
    \State \Return
    $\bigl(\psi_v(t_1)^\top z,\ldots,\psi_v(t_T)^\top z\bigr)$
\EndIf

\If{$v$ is a directly realizable leaf}
    \State \Return \Call{DirectSample}{$v,t_{1:T}$}
\EndIf

\If{$v=\operatorname{Sum}(a,b)$}
    \State $f_a\gets\Call{Realize}{a,t_{1:T},M}$
    \State $f_b\gets\Call{Realize}{b,t_{1:T},M}$ independently
    \State \Return $f_a+f_b$
\EndIf

\If{$v=\operatorname{Prod}(a,b)$}

    \If{$a$ is finite rank and $b$ is Gaussian-realizable}
        \State $\psi_a=(\psi_{a,1},\ldots,\psi_{a,r})
               \gets\Call{CompileFeatureMap}{a}$
        \For{$j=1,\ldots,r$}
            \State $g_j\gets\Call{Realize}{b,t_{1:T},M}$
            \Comment{independent across $j$}
        \EndFor
        \State \Return
        $\displaystyle\sum_{j=1}^{r}\psi_{a,j}(t_{1:T})\odot g_j$
    \EndIf

    \If{$b$ is finite rank and $a$ is Gaussian-realizable}
        \State $\psi_b=(\psi_{b,1},\ldots,\psi_{b,r})
               \gets\Call{CompileFeatureMap}{b}$
        \For{$j=1,\ldots,r$}
            \State $g_j\gets\Call{Realize}{a,t_{1:T},M}$
            \Comment{independent across $j$}
        \EndFor
        \State \Return
        $\displaystyle\sum_{j=1}^{r}\psi_{b,j}(t_{1:T})\odot g_j$
    \EndIf

    \State $f_a\gets\Call{Realize}{a,t_{1:T},M}$
    \State $f_b\gets\Call{Realize}{b,t_{1:T},M}$ independently
    \State \Return $f_a\odot f_b$
    \Comment{covariance-preserving fallback}
\EndIf

\EndFunction
\end{algorithmic}
\end{algorithm}

\clearpage
\subsection{Spectral-tree sampler.} \label{ssec:spectral_tree_sampler_algo}

Algorithm~\ref{alg:spectral_tree_sampler} gives a direct implementation of
Theorem~\ref{thm:compilation} and the subsequent finite-feature realization in Proposition~\ref{cor:sampler}.
Each leaf kernel $k_\ell$ is assumed to provide (i) its zero-lag mass
$k_\ell(0)$ and (ii) a sampler from its normalized spectral law
$p_\ell(d\omega)=d\mu_\ell(\omega)/k_\ell(0)$.
The zero-lag mass of every internal node is computed once by a bottom-up pass:
sum nodes add child masses, while product nodes multiply them.
Frequency draws can then be generated recursively without constructing the
composite kernel, spectral density, or covariance matrix.

\begin{algorithm}[th]
\caption{Spectral-tree sampling for a stationary compositional prior}
\label{alg:spectral_tree_sampler}
\begin{algorithmic}[1]
\Require Expression tree $\mathcal{T}$ with stationary kernel leaves
\Require Leaf spectral samplers ${p_\ell}$ and masses ${k_\ell(0)}$
\Require Time points $t_1,\ldots,t_T$ and number of spectral features $M$
\Ensure Sample path $(f_M(t_1),\ldots,f_M(t_T))$

\Function{Mass}{$v$}
\If{$v$ is a leaf $k_\ell$}
\State \Return $k_\ell(0)$
\ElsIf{$v=\operatorname{Sum}(a,b)$}
\State \Return \Call{Mass}{$a$} $+$ \Call{Mass}{$b$}
\Else \Comment{$v=\operatorname{Prod}(a,b)$}
\State \Return \Call{Mass}{$a$} $\times$ \Call{Mass}{$b$}
\EndIf
\EndFunction

\Statex

\Function{DrawFrequency}{$v$}
\If{$v$ is a leaf $k_\ell$}
\State \Return $\omega\sim p_\ell$
\ElsIf{$v=\operatorname{Sum}(a,b)$}
\State $\pi_a \gets
\dfrac{\Call{Mass}{a}}
{\Call{Mass}{a}+\Call{Mass}{b}}$
\State Draw $z\sim\operatorname{Bernoulli}(\pi_a)$
\If{$z=1$}
\State \Return \Call{DrawFrequency}{$a$}
\Else
\State \Return \Call{DrawFrequency}{$b$}
\EndIf
\Else \Comment{$v=\operatorname{Prod}(a,b)$}
\State $\omega_a\gets\Call{DrawFrequency}{a}$
\State $\omega_b\gets\Call{DrawFrequency}{b}$ independently
\State \Return $\omega_a+\omega_b$
\EndIf
\EndFunction

\Statex

\State Compute and cache $\Call{Mass}{v}$ for every node $v$ in a bottom-up pass
\For{$m=1,\ldots,M$}
\State $\omega_m\gets\Call{DrawFrequency}{\mathcal{T}}$
\State $b_m\sim\operatorname{Unif}[0,2\pi]$
\EndFor
\State $A\gets\sqrt{2\,\Call{Mass}{\mathcal{T}}/M}$
\For{$i=1,\ldots,T$}
\State $f_M(t_i)\gets
A\displaystyle\sum_{m=1}^{M}\cos(\omega_m t_i+b_m)$
\EndFor
\State \Return $(f_M(t_1),\ldots,f_M(t_T))$

\end{algorithmic}
\end{algorithm}

The recursive calls in \textsc{DrawFrequency} implement the normalized
spectral law exactly: a sum node becomes a mixture weighted by the child
spectral masses, while a product node becomes convolution through addition of
independent frequency draws. The only finite-feature approximation enters
after these exact draws are obtained, when $M$ sampled frequencies are used to
construct the time-domain realization. With cached node masses, drawing $M$
frequencies costs $O(LM)$ in the worst case for a tree with $L$ leaves, and
evaluating the resulting expansion over $T$ time points costs $O(MT)$.

\subsection{SPECTOR Sampling Toy Examples}
\label{ssec:worked_examples}

\relax To illustrate how Algorithms~\ref{alg:sample_expression_tree}--\ref{alg:spectral_tree_sampler} generate a series, we work through four toy examples, from a single base kernel to one pass
through the pipeline, each with its formulation, generation steps, a realised equation and a figure; we then show how
series are generated during training (Figure~\ref{fig:online_generation}).
\paragraph{Notation.}
\relax Time steps are $t=0,\dots,T-1$ with $T=336$, and hyperparameters are bank values (Table~\ref{tab:expended_kernel_bank}); the RBF and periodic
entries have unit variance. Every stationary example is generated by Algorithm~\ref{alg:spectral_tree_sampler} as
\begin{equation}
f(t)=A\sum_{m=1}^{M}\cos(\omega_m t+b_m),\qquad \omega_m\sim p,\quad b_m\sim\mathrm{Unif}[0,2\pi],\quad
A=\sqrt{2\,\mathrm{MASS}/M},
\label{eq:toy_gen}
\end{equation}
\relax with the symbols below.
\begin{center}\small
\begin{tabular}{@{}l>{\raggedright\arraybackslash}p{0.74\linewidth}@{}}
\toprule
Symbol & Meaning \\
\midrule
$f(t)$ & the generated series at time step $t$ \\
$\tau=s-t$ & the lag between two time steps $s$ and $t$ \\
$k(\tau)$ & the covariance (kernel) of the expression: $k(\tau)=\mathrm{Cov}\big(f(t+\tau),f(t)\big)$ \\
$\mathrm{MASS}=k(0)$ & the variance of $f(t)$ (as in Algorithm~\ref{alg:spectral_tree_sampler}); sums add it, products multiply it \\
$p$ & the spectral law of $k$: $k(\tau)=\mathrm{MASS}\cdot\mathbb{E}_{\omega\sim p}[\cos(\omega\tau)]$ (Bochner's theorem) \\
$M$ & the number of cosine features, here $64$ \\
$\omega_m$ & the frequency of feature $m$ (radians per time step), drawn from $p$ \\
$b_m$ & the phase of feature $m$, drawn uniformly on $[0,2\pi]$ \\
$A$ & the amplitude $\sqrt{2\,\mathrm{MASS}/M}$, which makes the variance of $f(t)$ equal to $\mathrm{MASS}$ \\
$I_{|n|}$ & the modified Bessel function of the first kind (weights of the periodic kernel's harmonics) \\
SCM, DAG & structural causal model: a random directed acyclic graph that combines base series \\
\bottomrule
\end{tabular}
\end{center}

\begin{figure}[t]
\centering
{\small\textbf{Toy example 1: one base kernel}}\\[1pt]
\includegraphics[width=\textwidth]{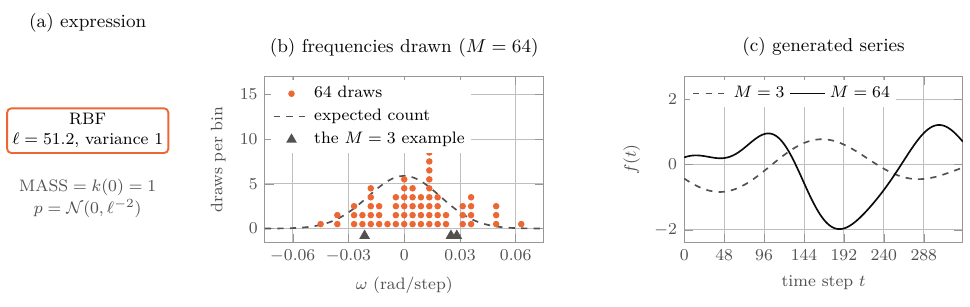}\\[4pt]
{\small\textbf{Toy example 2: addition node}}\\[1pt]
\includegraphics[width=\textwidth]{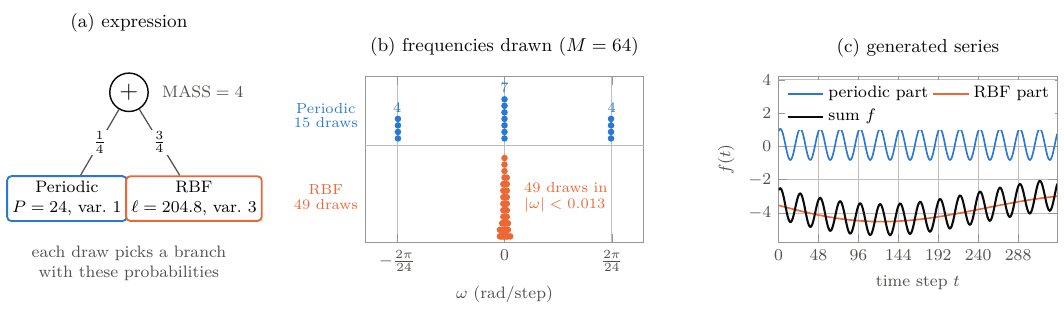}\\[4pt]
{\small\textbf{Toy example 3: multiplication node}}\\[1pt]
\includegraphics[width=\textwidth]{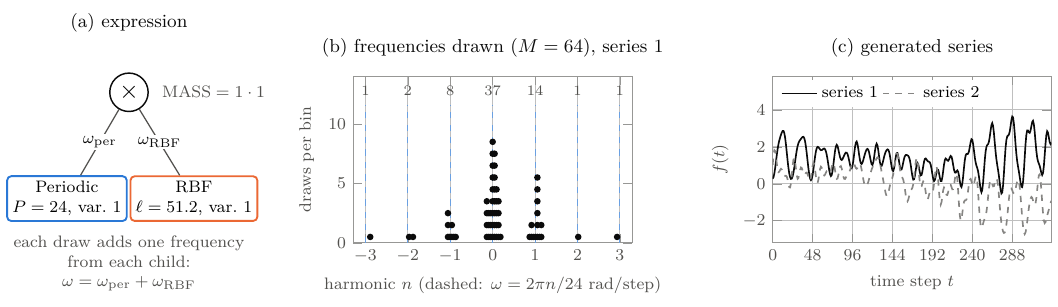}\\[4pt]
{\small\textbf{Toy example 4: non-stationary and non-Gaussian entries, and one pass through the pipeline}}\\[1pt]
\includegraphics[width=\textwidth]{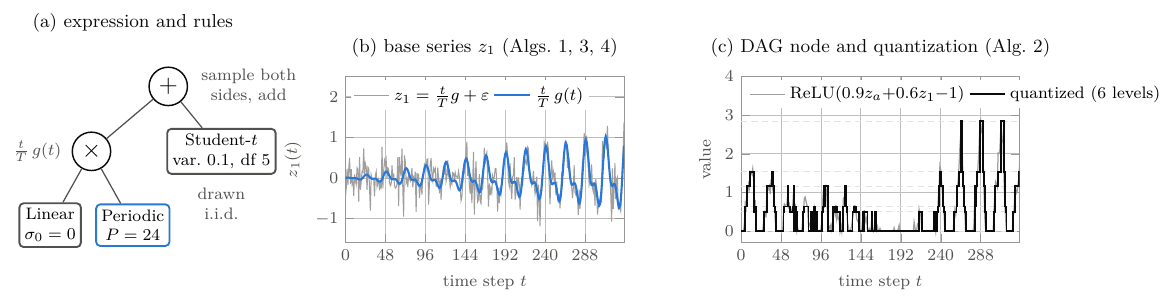}
\caption{\relax Toy examples of Appendix~\ref{ssec:worked_examples}, one row each: (a) the expression tree with its masses, branch probabilities or realization rules; (b) the frequencies actually drawn ($M=64$; blue: periodic, orange: RBF; row 4 shows the base series instead); (c) the generated series.}
\label{fig:toy_examples}
\end{figure}

\begin{figure}[t]
\centering
\includegraphics[width=\textwidth]{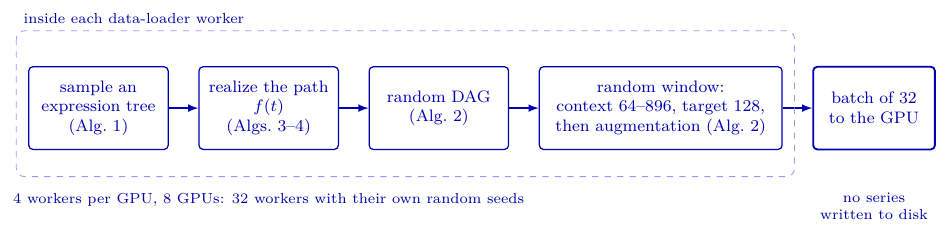}
\caption{\relax Online generation during training (PatchTST-FM). Each data-loader worker samples and realizes the base series,
mixes them through random DAGs, cuts a random context--target window, applies an augmentation, and passes the batch
directly to the trainer.}
\label{fig:online_generation}
\end{figure}

\paragraph{Toy example 1: one base kernel (Figure~\ref{fig:toy_examples}, row 1).}
\relax \emph{Formulation.}
\[
k(\tau)=\exp\!\Big(-\frac{\tau^2}{2\ell^2}\Big),\quad \ell=51.2
\qquad\Longrightarrow\qquad \mathrm{MASS}=1,\qquad p=\mathcal{N}(0,\ell^{-2}).
\]
\relax \emph{Generation} (Algorithm~\ref{alg:spectral_tree_sampler}). Draw $M$ frequencies from $\mathcal{N}(0,\ell^{-2})$ and $M$ phases, then apply \eqref{eq:toy_gen}
with $A=\sqrt{2/M}$. \emph{Realised} (a separate example with $M=3$):
\[
f(t)\approx0.82\,\big[\cos(0.025\,t+4.80)+\cos(0.028\,t+1.60)+\cos(-0.021\,t+4.09)\big].
\]
\relax \emph{What it looks like.} Panel (a) is the one-leaf tree. In (b), the 64 draws follow $\mathcal{N}(0,\ell^{-2})$ (dashed:
expected count per bin), and the triangles mark the three frequencies of the $M=3$ example. In (c), $M=3$ gives three slow
cosines (periods of about 220--300 time steps), and $M=64$ gives a smooth random curve that varies on a scale of about
$\ell\approx51$ time steps. No covariance matrix is formed.

\paragraph{Toy example 2: addition node (Figure~\ref{fig:toy_examples}, row 2).}
\relax \emph{Formulation.} The factor 3 is not a bank value; we use it so that the two variances differ and the rule is visible.
\[
k(\tau)=\underbrace{\exp\!\big(-2\sin^2(\pi\tau/24)\big)}_{k_{\mathrm{per}},\ \mathrm{MASS}=1}
+\underbrace{3\exp\!\Big(-\frac{\tau^2}{2\cdot204.8^2}\Big)}_{k_{\mathrm{RBF}},\ \mathrm{MASS}=3}
\ \Longrightarrow\ \mathrm{MASS}=4,\quad p=\tfrac14\,p_{\mathrm{per}}+\tfrac34\,p_{\mathrm{RBF}}.
\]
\relax Here $p_{\mathrm{per}}$ puts probability $e^{-1}I_{|n|}(1)$ on each harmonic $\omega=2\pi n/24$: about 0.47 for $n=0$,
0.21 for each of $n=\pm1$ and 0.05 for each of $n=\pm2$. The RBF law is $p_{\mathrm{RBF}}=\mathcal{N}(0,204.8^{-2})$.
\emph{Generation} (Algorithm~\ref{alg:spectral_tree_sampler}, lines 13--20). For each $m$, with probability $1/4$ draw $\omega_m$ from the periodic child,
otherwise from the RBF child. Then apply \eqref{eq:toy_gen} with $A=\sqrt{2\cdot4/64}\approx0.35$. \emph{Realised}
($S_{\mathrm{per}}$, $S_{\mathrm{RBF}}$: the features drawn from each child, $|S_{\mathrm{per}}|=15$,
$|S_{\mathrm{RBF}}|=49$):
\begin{align*}
f(t)&=A\sum_{m\in S_{\mathrm{per}}}\cos\!\Big(\frac{2\pi n_m}{24}\,t+b_m\Big)+A\sum_{m\in S_{\mathrm{RBF}}}\cos(\omega_m t+b_m)\\
&\approx0.35\,\big[\cos(0.262\,t+5.50)+\cos(3.51)+\cdots\big]\\
&\quad+0.35\,\big[\cos(0.0043\,t+1.82)+\cos(-0.0116\,t+4.42)+\cdots\big].
\end{align*}
\relax \emph{What it looks like.} Panel (a) is the addition node with its branch probabilities. In (b), the 15 blue draws
are the harmonics $0$ and $\pm2\pi/24$ (7, 4 and 4), and the 49 orange draws lie close to 0. In (c), the blue cosines form the cycle of period 24, the orange ones form
the slow level, and $f$ is their sum.

\paragraph{Toy example 3: multiplication node (Figure~\ref{fig:toy_examples}, row 3).}
\relax \emph{Formulation.}
\[
k(\tau)=\exp\!\big(-2\sin^2(\pi\tau/24)\big)\cdot\exp\!\Big(-\frac{\tau^2}{2\cdot51.2^2}\Big)
\ \Longrightarrow\ \mathrm{MASS}=1\cdot1=1,\quad \omega=\omega_{\mathrm{per}}+\omega_{\mathrm{RBF}},
\]
\relax with $\omega_{\mathrm{per}}\sim p_{\mathrm{per}}$ and $\omega_{\mathrm{RBF}}\sim\mathcal{N}(0,51.2^{-2})$ independent,
i.e.\ $p=p_{\mathrm{per}}*p_{\mathrm{RBF}}$. \emph{Generation} (Algorithm~\ref{alg:spectral_tree_sampler}, lines 21--24). For each $m$, draw one frequency
from each child and add them. Then apply \eqref{eq:toy_gen} with $A=\sqrt{2/64}\approx0.18$. \emph{Realised} (series 1; $n_m$: the
harmonic drawn by the periodic child; $\varepsilon_m$: the RBF draw):
\begin{align*}
f(t)&=A\sum_{m=1}^{64}\cos\!\Big(\big(\tfrac{2\pi n_m}{24}+\varepsilon_m\big)t+b_m\Big)\\
&\approx0.18\,\Big[\cos\!\big((-\tfrac{2\pi}{24}-0.018)\,t+3.79\big)+\cos\!\big((0-0.005)\,t+0.41\big)+\cdots\Big].
\end{align*}
\relax \emph{What it looks like.} Panel (a) is the multiplication node. In (b), each draw of series 1 lies near a harmonic
line $2\pi n/24$ (counts above the lines), shifted by its small RBF draw (up to about $\pm0.05$). In (c), the series shows
approximately daily oscillations (period about 24 steps) around a slowly varying level, and their shape drifts over about
50 steps (the RBF length scale); two independent series are shown.

\paragraph{Toy example 4: non-stationary and non-Gaussian entries, and one pass through the pipeline (Figure~\ref{fig:toy_examples}, row 4).}
\relax Toy example 4 fixes one illustrative expression and one augmentation outcome. \emph{Formulation.}
\[
z_1(t)=\underbrace{\frac{t}{T}\,g(t)}_{\mathrm{Linear}\times\mathrm{Periodic}}+\;\varepsilon_t,\quad
\mathrm{Cov}\big(g(s),g(t)\big)=k_{\mathrm{per}}(s-t),\quad
\varepsilon_t\overset{\mathrm{iid}}{\sim}\sqrt{0.06}\,t_5\ \ (\text{variance }0.1),
\]
\relax so $\mathrm{Cov}(z_1(s),z_1(t))=\tfrac{st}{T^2}\,k_{\mathrm{per}}(s-t)+0.1\cdot\mathbf{1}[s=t]$, and $z_1$ is neither
stationary nor Gaussian. The linear term is the dot-product kernel $\sigma_0^2+\tfrac{s}{T}\tfrac{t}{T}$ with $\sigma_0=0$;
its feature map is $\psi(t)=(\sigma_0,t/T)$.
\emph{Generation.}
\begin{enumerate}\setlength{\itemsep}{1pt}
\item \relax We take one expression that Algorithm~\ref{alg:sample_expression_tree} can draw: $K=3$ bank entries (Linear with $\sigma_0=0$, Periodic(24),
Student-$t$) combined with $\times$ and $+$.
\item \relax Algorithm~\ref{alg:spector_realize} samples the two sides of the sum independently (lines 13--16). The product is a finite-rank kernel times a
Gaussian-realizable one, so Algorithm~\ref{alg:spector_realize} (lines 19--24) realizes it as $\sigma_0 g_1(t)+\tfrac{t}{T}g_2(t)$, with $g_1,g_2$
drawn independently by Algorithm~\ref{alg:spectral_tree_sampler}; since $\sigma_0=0$, $g=g_2$. The Student-$t$ entry is drawn directly (lines 10--12).
\item \relax Algorithm~\ref{alg:spector_pipeline} feeds base series into a random DAG. Here we fix one node, $z_3=\mathrm{ReLU}(0.9z_a+0.6z_1-1)$, with parents
$z_a$ (series 1 of toy example 3) and $z_1$. With probability 0.5 one of three augmentations follows; here we take quantization
$Q_6$ to six levels.
\end{enumerate}
\relax \emph{Realised} ($u_t$ i.i.d.\ Student-$t$ with 5 degrees of freedom):
\begin{align*}
y(t)&=Q_6\Big(\mathrm{ReLU}\big(0.9\,z_a(t)+0.6\,z_1(t)-1\big)\Big),\\
z_1(t)&\approx\frac{t}{336}\cdot0.18\,\big[\cos(-0.524\,t+1.60)+\cos(-0.262\,t+1.31)+\cdots\big]+0.245\,u_t.
\end{align*}
\relax \emph{What it looks like.} Panel (a) shows the tree and the rule applied at each node. In (b), the blue seasonal part
grows linearly with $t$; the grey series adds the noise $\varepsilon_t$, whose Student-$t_5$ distribution has kurtosis 9
(3 for Gaussian noise of the same variance). In (c), the ReLU node sets the troughs to zero, and quantization snaps the
result to the six levels (dashed lines).

\paragraph{Generation during training (Figure~\ref{fig:online_generation}).}
During training, the data loader generates each batch online. It samples expressions
(Algorithm~\ref{alg:sample_expression_tree}), realizes and augments the paths
(Algorithms~\ref{alg:spector_pipeline}--\ref{alg:spectral_tree_sampler}), and splits each path into a context and a target.
In our PatchTST-FM runs, each of the 8 GPUs has 4 data-loader workers. For every training step a worker generates a batch
of 32 new series of length 1024, cuts a random window with a 64--896-step context and a 128-step target, and hands the
batch to the trainer. No series is written to disk. One optimizer step uses $32\times4$ (gradient accumulation)
$\times\,8=1{,}024$ series.

\paragraph{Generation throughput}
Table~\ref{tab:generation_throughput} measures the runtime that is required by 8 CPU data workers to output a batch of size 64 and for PatchTST to process the same data on a A100 during training. We report the average of 100 measurements after 5 warm-up steps. SPECTOR generates data faster than the models consume it across both sequence lengths ($T=1024$ and $T=4096$). Consequently, SPECTOR does not introduce a data-loading bottleneck, and its effective training time almost matches that of fixed corpora. In contrast, Cholesky sampling is substantially slower than GPU computation, increasing the training time of PatchTST by 11.1× and 78.6× at $T=1024$ and $T=4096$, respectively.

\begin{table}[h]
\centering
\small
\setlength{\tabcolsep}{6pt}
\caption{Data generation, model computation, and effective training runtime
per batch (batch size = 64). Parentheses indicate the slowdown relative to
training with fixed corpora (1.0$\times$). Runtime is averaged over
100 measurements after 5 warm-up steps.}
\label{tab:generation_throughput}
\begin{tabular}{@{}lcc@{}}
\toprule
\textbf{Data loader / Model}
& \textbf{$T=1024$}
& \textbf{$T=4096$} \\
\midrule
\multicolumn{3}{@{}l}{\textbf{Data generation / loading (8 CPU workers)}} \\
\quad Cholesky (KernelSynth)
    & 914.29 ms & 19,510.52 ms \\
\quad \methodname{} ($M=64$)
    & 17.23 ms & 74.52 ms \\
\quad Fixed corpora
    & 3.89 ms & 4.10 ms \\
\midrule
\multicolumn{3}{@{}l}{\textbf{Effective train step, PatchTST (1 A100)}} \\
\quad Cholesky (KernelSynth)
    & 921.21 ms (11.2$\times$)
    & 19,684.97 ms (79.2$\times$) \\
\quad \methodname{} ($M=64$)
    & 83.69 ms (1.02$\times$)
    & 257.22 ms (1.03$\times$) \\
\quad Fixed corpora
    & 82.05 ms (1.0$\times$)
    & 248.65 ms (1.0$\times$) \\
\bottomrule
\end{tabular}
\end{table}

\section{Related Work}
\label{sec:related_work}
\textbf{Kernel-based generators} define rich synthetic priors by composing base covariance functions through sums and products. KernelSynth~\citep{ansari2024chronos} has become a major synthetic source for TSFM pretraining, including Chronos and TiRex~\citep{auer2026tirex}, while CauKer~\citep{xie2026cauker} extends KernelSynth with structural causal mechanisms for improved generalization. Recent evidence further supports this compositional family: across 11 synthetic generators and two TSFM architectures, KernelSynth delivers the strongest single-generator CRPS~\citep{nagpal2026mix}. The ``catch'' is that conventional realization collapses this rich prior back into a dense covariance matrix, with \(O(T^2)\) memory and \(O(T^3)\) factorization. Structured, low-rank, randomized, and GPU-accelerated methods can reduce this cost~\citep{wilson2015kissgp,gardner2018gpytorch,xie2026cauker,murray2023randomized}, but they still route sampling through covariance computation, leaving long-context in-situ generation elusive. Our approach makes kernel compositions \(O(T)\) by construction and supports both Gaussian and non-Gaussian realizations, including Student-\(t\) processes.

\textbf{State-space and direct functional generators} offer efficient sampling by committing to specific parametric constructions. ETS~\citep{hyndman2008forecasting} evolves error, trend, and seasonal states recursively, while SarSim0~\citep{oreshkin2026sarsim0} combines stable seasonal ARIMA dynamics with bi-seasonal superposition and heavy-tailed noise. ForecastPFN~\citep{dooley2023forecastpfn} instead multiplicatively combines linear and exponential trends, Fourier seasonal components, and independent Weibull noise. These approaches enable on-the-fly generation, but they are limited by constrained simulator templates. In contrast, \methodname{} retains the open-ended compositional structure of kernel priors and achieves linear-time sampling by changing how those priors are realized, rather than by restricting the family of processes they can express.

\textbf{Theoretical foundations for kernel realization.}
The main theoretical building blocks for our spectral semiring proposition come from various sources.
For general positive-definite kernels, including nonstationary kernels, we rely on the Reproducing Kernel Hilbert Spaces (RKHS) and Mercer representation framework from \citet{berlinet2012reproducing}, together with its connection to covariance kernels of stochastic processes.
This framework also provides concrete examples of kernels beyond stationary ones that we use in our construction.
In particular, for stationary kernels we use Bochner theorem introduced in \citet{bochner1933monotone}
and also treated in a general manner in \citet{rudin2017fourier}.
Most of the kernels that we selected (particularly the stationary ones) are heavily inspired by the use of Gaussian Processes in ML as treated in \citet{rasmussen2006gaussian}.
Finally, for stationary kernels sampled on a regular grid, the resulting covariance kernel matrices have Toeplitz structure, connecting the corresponding continuous kernel convolution operators with their finite-dimensional discretizations; this relationship is treated in \citet{grenander2013toeplitz}.

\section{Compositional Kernel Programs: Examples and Technical Details}
\label{sec:kernel_program_examples}

This section expands the algebraic viewpoint introduced in Section~\ref{sec:spector}. We distinguish between the \emph{syntax} of a compositional kernel program and its \emph{semantics}. The syntax is an expression tree built from base kernels using sum and product operators; the semantics is the positive-semidefinite kernel denoted by evaluating that tree in the kernel semiring.

\paragraph{Syntax and kernel-space evaluation.}
Let $\mathfrak{T}(\mathcal{B})$ denote the smallest set of expressions satisfying the following recursive definition:
$$
k\in\mathcal{B}
\quad\Longrightarrow\quad
k\in\mathfrak{T}(\mathcal{B}),
$$
and whenever $\mathcal{T}_1,\mathcal{T}_2\in\mathfrak{T}(\mathcal{B})$,
$$
\operatorname{Sum}(\mathcal{T}_1,\mathcal{T}_2)
\in
\mathfrak{T}(\mathcal{B}),
\qquad
\operatorname{Prod}(\mathcal{T}_1,\mathcal{T}_2)
\in
\mathfrak{T}(\mathcal{B}).
$$
Thus, a compositional kernel program is either a base kernel from $\mathcal{B}$ or a finite expression obtained by recursively combining such kernels through sums and products. Importantly, an expression tree is a syntactic program, whereas $\operatorname{Eval}_{K}(\mathcal{T})$ is the kernel represented by that program. Distinct trees may therefore represent the same kernel. For example,
$$
(k_1+k_2)k_3
\qquad\text{and}\qquad
k_1k_3+k_2k_3
$$
are different expression trees but have identical kernel-space evaluations.

\begin{proposition}[Positive-semidefinite kernel semiring]
\label{prop:kernel_semiring}
Let $\mathcal{K}_{+}$ denote the set of positive-semidefinite kernels on
$\mathcal{X}$. Under kernel addition
$$
(k_1+k_2)(x,x')
=
k_1(x,x')+k_2(x,x')
$$
and pointwise multiplication
$$
(k_1k_2)(x,x')
=
k_1(x,x')k_2(x,x'),
$$
$\mathcal{K}_{+}$ forms a commutative semiring.
\end{proposition}

\begin{proof}
Closure under addition follows directly from positive semidefiniteness. For any
finite set $x_1,\ldots,x_n$ and coefficients $c_1,\ldots,c_n$,
\begin{align}
\sum_{i,j} c_i c_j (k_1+k_2)(x_i,x_j)
&=
\sum_{i,j} c_i c_j k_1(x_i,x_j)
+
\sum_{i,j} c_i c_j k_2(x_i,x_j)
\geq 0.
\end{align}
For multiplication, let $K_1$ and $K_2$ denote the Gram matrices of $k_1$
and $k_2$ on an arbitrary finite input set. The Gram matrix associated with
$k_1k_2$ is
$$
K_1\odot K_2,
$$
where $\odot$ denotes the Hadamard product. By the Schur product theorem,
$K_1\odot K_2$ is positive semidefinite, establishing closure under
pointwise multiplication.

Associativity and commutativity follow from the corresponding pointwise
properties of real addition and multiplication. Distributivity also holds
pointwise:
$$
k_1(k_2+k_3)
=
k_1k_2+k_1k_3.
$$
The zero kernel is the additive identity and the constant-one kernel is the
multiplicative identity. Hence $\mathcal{K}_{+}$ is a commutative semiring.
\end{proof}

\paragraph{A concrete compositional program.}
Consider
$$
\mathcal{T}
=
\operatorname{Prod}
\!\left(
    \operatorname{Sum}(k_1,k_2),
    k_3
\right).
$$
In the corresponding expression tree, the base kernels $k_1,k_2,k_3$ form the \emph{leaves}, while sum and product operations form the internal nodes. Kernel-space evaluation gives
$$
\operatorname{Eval}_{K}(\mathcal{T})(x,x')
=
\bigl(k_1(x,x')+k_2(x,x')\bigr)k_3(x,x').
$$

For example, $k_1$ might represent smooth variation, $k_2$ periodic
variation, and $k_3$ a nonstationary trend component. Their composition
therefore defines a process whose first two structures are modulated by the
third.

If, as before, $K_j$ denotes the Gram matrix of
$k_j$ on a finite input grid $x_1,\ldots,x_n$, then:
$$
K_{\mathcal{T}}
=
(K_1+K_2)\odot K_3.
$$
Distributivity gives
$$
(K_1+K_2)\odot K_3
=
(K_1\odot K_3)+(K_2\odot K_3),
$$
providing a finite-dimensional view of the same semiring structure. Thus,
kernel addition corresponds to covariance-matrix addition, while kernel
multiplication corresponds to Hadamard multiplication.

\paragraph{The semiring generated by the base kernel bank.}
The image
$$
\operatorname{Eval}_{K}\bigl(\mathfrak{T}(\mathcal{B})\bigr)
\subseteq
\mathcal{K}_{+}
$$
is the subsemiring generated by the base kernel bank $\mathcal{B}$. The syntax
contains more information than the resulting kernel because multiple
expression trees may evaluate to the same semiring element. Equivalently,
one may identify expression trees that have the same kernel-space evaluation;
the corresponding equivalence classes recover the generated kernel
subsemiring. This distinction underlies the compiler viewpoint used in the main text: $\mathcal{T}$ specifies the compositional program, while different evaluation maps execute the same program in different representation spaces.

\paragraph{Singular positive-semidefinite kernels.}
Positive semidefiniteness does not require invertibility. In particular,
Gram matrices associated with kernels in $\mathcal{K}_{+}$ may contain zero
eigenvalues. This does not affect the semiring construction: both matrix
addition and Hadamard multiplication remain closed over positive-semidefinite
matrices, including singular ones. No quotienting or regularization is
therefore needed merely because a covariance matrix is singular. Nonsingularity is required only by later results that explicitly invoke an
inverse or inverse square root of a covariance matrix. For example, the
finite-dimensional Berry--Esseen argument in
Corollary~\ref{cor:sampler} assumes a nonsingular covariance matrix in order
to whiten the random vector.

\paragraph{Zero and constant kernels.}
The zero kernel
$$
k_0(x,x')=0
$$
and constant-one kernel
$$
k_{\mathbf{1}}(x,x')=1
$$
are valid positive-semidefinite kernels and provide the additive and
multiplicative identities of the ambient semiring. They need not appear as
sampled base kernels in $\mathcal{B}$.

The zero kernel requires minor care in normalized spectral representations:
because $k_0(0)=0$, its spectral measure cannot be normalized into a
probability law by division by $k_0(0)$. This is a degeneracy of the
normalization, not of the kernel algebra; the zero kernel can simply be
handled as the deterministic zero process. All nonzero stationary leaves used
by the spectral sampler satisfy $k(0)>0$.

\paragraph{Scaled base kernels.}
Nonnegative scaling preserves positive semidefiniteness:
$$
k\in\mathcal{K}_{+},\quad a\geq0
\quad\Longrightarrow\quad
ak\in\mathcal{K}_{+}.
$$
In \methodname{}, amplitudes and other scale parameters are treated as part
of the parameterized base kernel. Thus the sampled expression grammar
needs only the sum and product operators above; explicit scalar multiplication
does not require an additional composition rule.

\subsection{Example of Direct Realization-Space Evaluation}
\label{sec:realization_tree_example}

Consider the compositional program
$$
\mathcal{T}
=
\operatorname{Prod}
\!\left(
    \operatorname{Sum}(k_1,k_2),
    k_3
\right),
$$
whose kernel-space semantics is
$$
\operatorname{Eval}_{K}(\mathcal{T})
=
(k_1+k_2)k_3.
$$
A conventional covariance-based sampler would first evaluate this composite kernel on the time grid,
$$
K_{\mathcal{T}}
=
(K_1+K_2)\odot K_3,
$$
and then sample from a distribution with covariance $K_{\mathcal{T}}$, typically requiring a matrix factorization.

The realization-tree construction instead assigns independent zero-mean realizations
$$
f_1,\;f_2,\;f_3,
\qquad
\operatorname{Cov}(f_j)=k_j,
$$
to the three leaves and evaluates the same syntax directly in realization space:
$$
\operatorname{Eval}_{R}(\mathcal{T})
=
(f_1+f_2)f_3.
$$

Its covariance is
\begin{align}
\operatorname{Cov}\left(
(f_1(t)+f_2(t))f_3(t),
(f_1(t')+f_2(t'))f_3(t')
\right)
&=
\bigl(k_1(t,t')+k_2(t,t')\bigr)k_3(t,t') \\
&=
\operatorname{Eval}_{K}(\mathcal{T})(t,t').
\end{align}
Thus the composite covariance is obtained implicitly through path composition: the algorithm samples the leaf processes and combines their realizations according to the expression tree, without ever constructing
$$
(K_1+K_2)\odot K_3
$$
or factorizing the resulting composite covariance matrix.

\subsection{Spectral Compilation as a Commuting Diagram}
\label{sec:spectral_commuting_diagram}

Proposition~\ref{prop:spectral_tree_homomorphism} can be summarized by the commuting diagram

$$
\begin{array}{ccc}
\mathcal{T}
& \xrightarrow{\operatorname{Eval}_{K}} &
k_{\mathcal T}\in\mathcal{K}_{\mathrm{stat}}
\\[8pt]
\Big\Vert
&&
\Big\downarrow {\mathcal{S}}
\\[8pt]
\mathcal{T}
& \xrightarrow{\operatorname{Eval}_{\mathcal S}} &
\mu_{\mathcal T}\in\mathcal{M}_{+}.
\end{array}
$$

Equivalently,

$$
\mathcal{S}\!\left(
\operatorname{Eval}_{K}(\mathcal{T})
\right)
=
\operatorname{Eval}_{\mathcal S}(\mathcal{T}).
$$

The upper path first evaluates the compositional program in kernel space and then transforms the resulting kernel spectrally. The lower path transforms the base kernels first and evaluates the same expression tree directly in spectral-measure space, where kernel sums become measure addition and kernel products become convolution. The two paths are exactly equivalent.

Here $\mathcal{K}_{\mathrm{stat}}$, $\mathcal{M}_{+}$, and $\mathcal{S}$ are as in Proposition~\ref{prop:spectral_tree_homomorphism}. The compiler uses only the homomorphism property of $\mathcal{S}$, that is, $+\mapsto+$ and $\cdot\mapsto\ast$; injectivity is not needed computationally, but guarantees that the spectral representation retains all information about the composite kernel.

This diagram captures the algebraic part of the compiler: the expression-tree syntax is unchanged, but its operators acquire different semantics in spectral space. Note that the computational gain arises only after coupling this representation with the recursive frequency sampler of Theorem~\ref{thm:compilation} and the $O(MT)$ synthesis procedure of Corollary~\ref{cor:sampler}.

\subsection{Free-Semiring Interpretation}
\label{sec:free_semiring_interpretation}

The compositional syntax introduced in Section~\ref{sec:spector} admits a more abstract algebraic interpretation. Let $\mathcal{B}$ denote the bank of base kernels. The expression trees $\mathfrak{T}(\mathcal{B})$ defined above form the \emph{term algebra} over $\mathcal{B}$, in which no two distinct trees are identified. Quotienting by the commutative-semiring axioms and adjoining the additive and multiplicative identities yields the free commutative semiring $\mathbb{N}[\mathcal{B}]$~\citep{golan1999semirings}. Here, \emph{free} is meant in the algebraic sense: the generators in $\mathcal{B}$ satisfy no relations beyond those required by the axioms of a commutative semiring. Equivalently, elements of $\mathbb{N}[\mathcal{B}]$ may be viewed as formal polynomials in the base kernel symbols with coefficients in $\mathbb{N}$. At this level, these expressions are syntax rather than kernels themselves. In particular, $(k_1+k_2)k_3$ and $k_1k_3+k_2k_3$ are distinct trees in $\mathfrak{T}(\mathcal{B})$ but the \emph{same} polynomial in $\mathbb{N}[\mathcal{B}]$.

The defining universal property is that, for any commutative semiring $R$, every assignment of the generators
$$
\phi:\mathcal{B}\rightarrow R
$$
extends uniquely to a semiring homomorphism
$$
\widehat{\phi}:
\mathbb{N}[\mathcal{B}]
\rightarrow R.
$$
Thus, once each base kernel is assigned an interpretation in a target semiring, the meaning of every finite sum-product program is determined by the addition and multiplication operations of that target semiring. Kernel-space evaluation is one such interpretation:
$$
\operatorname{Eval}_{K}:
\mathbb{N}[\mathcal{B}]
\rightarrow
\mathcal{K}_{+},
$$
where $\mathcal{K}_{+}$ denotes the semiring of positive-semidefinite kernels under kernel addition and pointwise multiplication. $\operatorname{Eval}_{K}$ is not injective, because the base kernels satisfy relations in $\mathcal{K}_{+}$ beyond the semiring axioms. For example, a product of two squared-exponential kernels is again a squared-exponential kernel,
$$
k_{\mathrm{SE}}(\sigma_1,\ell_1)\,k_{\mathrm{SE}}(\sigma_2,\ell_2)
=
k_{\mathrm{SE}}(\sigma_1\sigma_2,\ell_3),
\qquad
\ell_3^{-2}=\ell_1^{-2}+\ell_2^{-2},
$$
so the product tree and the corresponding single leaf are different elements of $\mathbb{N}[\mathcal{B}]$ with the same kernel semantics.

The spectral and finite-rank constructions developed in the main text provide alternative homomorphic interpretations of the same compositional syntax. For stationary kernels, spectral compilation maps kernel sums to measure addition and kernel products to convolution. For finite-rank kernels, feature compilation maps kernel sums to feature concatenation and kernel products to tensor products. In each case, the target semiring determines how larger compositions are evaluated once the base representations are specified. This viewpoint provides the algebraic basis for the extensibility of \methodname{}: incorporating a new base kernel requires defining its representation in an appropriate target space, after which the corresponding semiring operations determine its behavior inside larger compositional programs.

\paragraph{Realization semantics is tree-level.}
The universal property above applies to interpretations whose target is a commutative semiring, which covers $\operatorname{Eval}_{K}$, $\operatorname{Eval}_{\mathcal S}$, and $\operatorname{Eval}_{\mathcal F}$. It does not apply to the realization semantics $\operatorname{Eval}_{R}$ of Proposition~\ref{prop:realization_tree_covariance}: the law of the realized path depends on the tree, not only on its class in $\mathbb{N}[\mathcal{B}]$. For instance, $(f_1+f_2)f_3$ and $f_1f_3'+f_2f_3''$, where $f_3'$ and $f_3''$ are independent copies of $f_3$, both have covariance $(k_1+k_2)k_3$ but differ in their fourth-order moments. Accordingly, $\operatorname{Eval}_{R}$ is defined on the term algebra $\mathfrak{T}(\mathcal{B})$, and it is only its covariance, $\operatorname{Cov}\circ\operatorname{Eval}_{R}=\operatorname{Eval}_{K}$, that descends to $\mathbb{N}[\mathcal{B}]$.

\section{Complete Theorem Statements and Proofs}
\label{sec:proofs}

\subsection{Proposition~\ref{prop:realization_tree_covariance}}
\label{sec:realization_tree_homomorphism_proof}

\begin{proposition*}[Proposition~\ref{prop:realization_tree_covariance} (Covariance consistency of realization trees)]
Let $\mathcal{T}$ be any finite sum-product expression whose leaf occurrences are assigned independent zero-mean realizations with the corresponding covariance kernels. If $\operatorname{Eval}_{R}(\mathcal{T})$ evaluates the same expression using $\oplus$ and $\odot$ in realization space, then $\operatorname{Eval}_{R}(\mathcal{T})\in\mathcal{R}$ and $\operatorname{Cov}\!\left[\operatorname{Eval}_{R} (\mathcal{T})\right] = \operatorname{Eval}_{K}(\mathcal{T}).$
\end{proposition*}
\begin{remark}
Proposition~\ref{prop:realization_tree_covariance} relates the two evaluation maps on expression trees (the term algebra $\mathfrak{T}(\mathcal{B})$ of Appendix~\ref{sec:kernel_program_examples}); it is not a semiring homomorphism, and $(\mathcal{R},\oplus,\odot)$
is not a semiring. Indeed $\mathcal{R}$ is not closed under $\odot$, since $f\odot f$ has mean $\operatorname{Var}f\neq0$; it has no multiplicative identity, since the constant process $\mathbf{1}$ is not zero-mean; and $\operatorname{Cov}$ is multiplicative only on independent
pairs, so it is not multiplicative on $\mathcal{R}$. The content of the proposition is instead
the commuting identity
$\operatorname{Cov}\circ\operatorname{Eval}_{R}=\operatorname{Eval}_{K}$ on
$\mathfrak{T}(\mathcal{B})$, which holds precisely because distinct leaf occurrences receive
independent realizations. Appendix~\ref{sec:free_semiring_interpretation} discusses why this identity descends to $\mathbb{N}[\mathcal{B}]$ while $\operatorname{Eval}_{R}$ itself does not.
\end{remark}

\begin{proof}
We proceed by structural induction on $\mathcal{T}$, simultaneously showing that every realized subtree lies in $\mathcal{R}$ and has covariance equal to its kernel-space evaluation. For a leaf $k_\ell$, the claim holds by assumption: its assigned realization $f_\ell\in\mathcal{R}$ is zero-mean and satisfies
$$
\operatorname{Cov}[f_\ell]=k_\ell.
$$
Now suppose the claim holds for two child expressions $\mathcal{T}_a$ and $\mathcal{T}_b$. Let
$$
f_a=\operatorname{Eval}_{R}(\mathcal{T}_a),
\qquad
f_b=\operatorname{Eval}_{R}(\mathcal{T}_b),
$$
with corresponding kernels
$$
k_a=\operatorname{Eval}_{K}(\mathcal{T}_a),
\qquad
k_b=\operatorname{Eval}_{K}(\mathcal{T}_b).
$$

Because the two subtrees depend on disjoint sets of independent leaf occurrences, $f_a$ and $f_b$ are independent. By the induction hypothesis, $f_a,f_b\in\mathcal{R}$.

If the parent is a sum node, then $f=f_a\oplus f_b=f_a+f_b$. Hence $\mathbb{E}[f(t)]=0$, and
$$
\mathbb{E}[f(t)^2]
\leq
2\mathbb{E}[f_a(t)^2]
+
2\mathbb{E}[f_b(t)^2]
<\infty,
$$
so $f\in\mathcal{R}$. Independence and zero means give
$$
\operatorname{Cov}\bigl(f(t),f(t')\bigr)
=
k_a(t,t')+k_b(t,t'),
$$
which is exactly the kernel-space evaluation of the corresponding sum node.

If the parent is a product node, then $f=f_a\odot f_b=f_af_b$. Independence and zero means imply $\mathbb{E}[f(t)]=0$, while
$$
\mathbb{E}[f(t)^2]
=
\mathbb{E}[f_a(t)^2]\,
\mathbb{E}[f_b(t)^2]
<\infty,
$$
so again $f\in\mathcal{R}$. Moreover, the products below are integrable by Cauchy--Schwarz, and independence yields:
\begin{align}
\operatorname{Cov}\bigl(f(t),f(t')\bigr)
&=
\mathbb{E}\left[
f_a(t)f_a(t')f_b(t)f_b(t')
\right] \\
&=
\mathbb{E}\left[f_a(t)f_a(t')\right]
\mathbb{E}\left[f_b(t)f_b(t')\right] \\
&=
k_a(t,t')\,k_b(t,t').
\end{align}
Thus the covariance equals the kernel-space evaluation of the corresponding product node. Therefore, by structural induction over the finite expression tree,
$$
\operatorname{Eval}_{R}(\mathcal{T})\in\mathcal{R},
\qquad
\operatorname{Cov}\!\left[
\operatorname{Eval}_{R}(\mathcal{T})
\right]
=
\operatorname{Eval}_{K}(\mathcal{T}).
$$
\end{proof}

\subsection{Proof of Proposition~\ref{prop:spectral_tree_homomorphism}}
\label{sec:spectral_tree_homomorphism_proof}

\begin{proposition*}[Proposition~\ref{prop:spectral_tree_homomorphism} (Spectral isomorphism for compositional kernel trees)]
Let $\mathcal{K}_{\mathrm{stat}}$ be the commutative semiring of real-valued continuous stationary positive-semidefinite kernels on $\mathbb{R}$ under addition and pointwise multiplication. Let $\mathcal{M}_{+}$ be the commutative semiring of finite nonnegative \emph{symmetric} measures on $\mathbb{R}$ under measure addition and convolution. By Bochner's theorem, the spectral map
$$
\mathcal{S}:
(\mathcal{K}_{\mathrm{stat}},+,\cdot)
\longrightarrow
(\mathcal{M}_{+},+,\ast),
\qquad
k(\tau)=\int_{\mathbb{R}}\cos(\omega\tau)\,d\mathcal{S}(k)(\omega),
$$
is a semiring isomorphism: it is a bijection, it satisfies
$\mathcal{S}(k_1+k_2)=\mathcal{S}(k_1)+\mathcal{S}(k_2)$ and
$\mathcal{S}(k_1k_2)=\mathcal{S}(k_1)\ast\mathcal{S}(k_2)$, and it matches the identities, carrying the zero kernel to the zero measure and the constant kernel $k\equiv1$ to $\delta_{0}$. Consequently, for any finite sum-product expression tree $\mathcal{T}$ whose leaves belong to $\mathcal{K}_{\mathrm{stat}}$,
$$
\mathcal{S}\!\left(
  \operatorname{Eval}_{K}(\mathcal{T})
\right)
=
\operatorname{Eval}_{\mathcal S}(\mathcal{T}),
$$
where $\operatorname{Eval}_{\mathcal S}$ evaluates $\mathcal{T}$ in $(\mathcal{M}_{+},+,\ast)$ with each leaf replaced by its spectral measure.
\end{proposition*}

\begin{proof}
By Bochner's theorem, every real-valued continuous stationary positive-semidefinite kernel $k\in\mathcal{K}_{\mathrm{stat}}$ admits a unique finite nonnegative symmetric spectral measure $\mu_k\in\mathcal{M}_{+}$ such that
$$
k(\tau)
=
\int_{\mathbb{R}} e^{i\omega\tau}\,d\mu_k(\omega)
=
\int_{\mathbb{R}} \cos(\omega\tau)\,d\mu_k(\omega).
$$
Conversely, for any $\mu\in\mathcal{M}_{+}$ the function $\tau\mapsto\int_{\mathbb{R}}\cos(\omega\tau)\,d\mu(\omega)$ is real-valued by symmetry of $\mu$, continuous by dominated convergence since $\mu$ is finite and the integrand is bounded, and positive semidefinite; it therefore lies in
$\mathcal{K}_{\mathrm{stat}}$ and has spectral measure $\mu$. Uniqueness of $\mu_k$ gives injectivity, so $\mathcal{S}$ is a bijection. Restricting $\mathcal{M}_{+}$ to symmetric measures is necessary here: $\delta_{\omega_0}$ with $\omega_0\neq0$ is the spectral measure of $e^{i\omega_0\tau}$, which is
not a real-valued kernel and hence has no preimage in $\mathcal{K}_{\mathrm{stat}}$.

For addition, linearity of the integral gives
$$
k_1(\tau)+k_2(\tau)
=
\int_{\mathbb{R}} e^{i\omega\tau}\,
d\bigl(\mu_{k_1}+\mu_{k_2}\bigr)(\omega),
$$
and therefore
$$
\mathcal{S}(k_1+k_2)
=
\mathcal{S}(k_1)+\mathcal{S}(k_2).
$$

For pointwise multiplication, Fubini's theorem applies because $\mu_{k_1}\otimes\mu_{k_2}$ is a finite measure and the integrand has modulus one. Writing $\mu_{k_1}*\mu_{k_2}$ for the pushforward of $\mu_{k_1}\otimes\mu_{k_2}$ under $(\omega_1,\omega_2)\mapsto\omega_1+\omega_2$,
\begin{align}
k_1(\tau)k_2(\tau)
&=
\int_{\mathbb{R}}\int_{\mathbb{R}}
e^{i(\omega_1+\omega_2)\tau}\,
d\mu_{k_1}(\omega_1)\,d\mu_{k_2}(\omega_2) \\
&=
\int_{\mathbb{R}}
e^{i\omega\tau}\,
d(\mu_{k_1}*\mu_{k_2})(\omega),
\end{align}
so
$$
\mathcal{S}(k_1k_2)
=
\mathcal{S}(k_1)*\mathcal{S}(k_2).
$$
Addition and convolution preserve symmetry. Moreover,
$$
\mathcal{S}(0)=0,
\qquad
\mathcal{S}(1)=\delta_0,
$$
so $\mathcal{S}$ preserves the additive and multiplicative identities. Thus $\mathcal{S}$ is an isomorphism of commutative semirings.

It remains to establish the statement for expression trees. We proceed by structural induction on $\mathcal{T}$. If $\mathcal{T}$ consists of a single stationary kernel $k$, then
$$
\mathcal{S}\!\left(
\operatorname{Eval}_{K}(\mathcal{T})
\right)
=
\mathcal{S}(k)
=
\operatorname{Eval}_{\mathcal S}(\mathcal{T}).
$$

Now suppose the claim holds for two child expressions $\mathcal{T}_a$ and $\mathcal{T}_b$. If
$$
\mathcal{T}
=
\operatorname{Sum}(\mathcal{T}_a,\mathcal{T}_b),
$$
then
\begin{align}
\mathcal{S}\left(
\operatorname{Eval}_{K}(\mathcal{T})
\right)
&=
\mathcal{S}\left(
\operatorname{Eval}_{K}(\mathcal{T}_a)
+
\operatorname{Eval}_{K}(\mathcal{T}_b)
\right) \\
&=
\mathcal{S}\left(
\operatorname{Eval}_{K}(\mathcal{T}_a)
\right)
+
\mathcal{S}\left(
\operatorname{Eval}_{K}(\mathcal{T}_b)
\right) \\
&=
\operatorname{Eval}_{\mathcal S}(\mathcal{T}_a)
+
\operatorname{Eval}_{\mathcal S}(\mathcal{T}_b) \\
&=
\operatorname{Eval}_{\mathcal S}(\mathcal{T}).
\end{align}
If
$$
\mathcal{T}
=
\operatorname{Prod}(\mathcal{T}_a,\mathcal{T}_b),
$$
then
\begin{align}
\mathcal{S}\left(
\operatorname{Eval}_{K}(\mathcal{T})
\right)
&=
\mathcal{S}\left(
\operatorname{Eval}_{K}(\mathcal{T}_a)
\operatorname{Eval}_{K}(\mathcal{T}_b)
\right) \\
&=
\mathcal{S}\left(
\operatorname{Eval}_{K}(\mathcal{T}_a)
\right)
*
\mathcal{S}\left(
\operatorname{Eval}_{K}(\mathcal{T}_b)
\right) \\
&=
\operatorname{Eval}_{\mathcal S}(\mathcal{T}_a)
*
\operatorname{Eval}_{\mathcal S}(\mathcal{T}_b) \\
&=
\operatorname{Eval}_{\mathcal S}(\mathcal{T}).
\end{align}

Therefore, by structural induction,
$$
\mathcal{S}\!\left(
\operatorname{Eval}_{K}(\mathcal{T})
\right)
=
\operatorname{Eval}_{\mathcal S}(\mathcal{T})
$$
for every finite sum-product expression tree $\mathcal{T}$.
\end{proof}

\subsection{Theorem~\ref{thm:compilation}} \label{sec:thm:compilation_proof}

\begin{theorem*}[Theorem~\ref{thm:compilation} (Spectral tree compilation)]
Let $\mathcal{T}$ be any finite sum-product expression whose leaves are stationary kernels $k_1,\ldots,k_L$, and let $k=\operatorname{Eval}_{K}(\mathcal{T})$. Let $\mu_1,\ldots,\mu_L$ denote the corresponding spectral measures. Assume $k_\ell(0)>0$ and define the normalized leaf spectral laws $p_\ell(d\omega) = d\mu_\ell(\omega) / k_\ell(0)$. Then the normalized spectral law of the composite kernel can be sampled exactly by a recursively constructed program $\mathcal{P}_{\mathcal{T}}$:
\begin{enumerate}
\item \textbf{Leaf}$(k_\ell)$:
draw $\omega\sim p_\ell$.
\item \textbf{Sum}$(a,b)$: draw $\omega\sim\mathcal{P}_a$ with probability $\pi_a = k_a(0) / (k_a(0)+k_b(0)),$ and otherwise draw $\omega\sim\mathcal{P}_b$, where
$k_a=\operatorname{Eval}_{K}(a)$ and
$k_b=\operatorname{Eval}_{K}(b)$.
\item \textbf{Product}$(a,b)$:
independently draw
$\omega_a\sim\mathcal{P}_a$ and
$\omega_b\sim\mathcal{P}_b$, and return $\omega=\omega_a+\omega_b.$
\end{enumerate}
The output of $\mathcal{P}_{\mathcal{T}}$ has distribution
\begin{equation}
    p_{\mathcal{T}}(d\omega)
    =
    d\mu_{\mathcal{T}}(\omega)/k(0),
    \qquad
    \mu_{\mathcal{T}}
    =
    \operatorname{Eval}_{\mathcal S}(\mathcal{T}). \nonumber
\end{equation}
\end{theorem*}

\begin{proof}
We proceed by structural induction on the expression tree.

\paragraph{Base case (Leaf).}
For a leaf $k_\ell$, Bochner's representation gives
$\mu_\ell(\mathbb{R})=k_\ell(0)$. Hence
$p_\ell(d\omega)=d\mu_\ell(\omega)/k_\ell(0)$ is a probability measure,
which is exactly the law sampled by $\mathcal{P}_{k_\ell}$.

\paragraph{Inductive step (Sum).}
Suppose $\mathcal{P}_a$ and $\mathcal{P}_b$ sample from
$p_a=d\mu_a/k_a(0)$ and $p_b=d\mu_b/k_b(0)$, respectively.
For the sum kernel $k_+=k_a+k_b$, we have
$\mu_+=\mu_a+\mu_b$ and $k_+(0)=k_a(0)+k_b(0)$.
The mixture rule therefore induces
\begin{align}
p_+
&=
\frac{k_a(0)}{k_a(0)+k_b(0)}\,p_a
+
\frac{k_b(0)}{k_a(0)+k_b(0)}\,p_b \notag\\
&=
\frac{d\mu_a+d\mu_b}{k_a(0)+k_b(0)}
=
\frac{d\mu_+}{k_+(0)}.
\end{align}

\paragraph{Inductive step (Product).}
Suppose again that $\mathcal{P}_a$ and $\mathcal{P}_b$ sample from
$p_a=d\mu_a/k_a(0)$ and $p_b=d\mu_b/k_b(0)$.
For the product kernel $k_\times=k_a k_b$, we have
$\mu_\times=\mu_a*\mu_b$ and
$k_\times(0)=k_a(0)k_b(0)$.
Since the sum of two independent random variables with laws $p_a$ and $p_b$
has law $p_a*p_b$, the product rule induces
\begin{equation}
p_\times
=
p_a*p_b
=
\frac{d(\mu_a*\mu_b)}{k_a(0)k_b(0)}
=
\frac{d\mu_\times}{k_\times(0)}.
\end{equation}
Thus each recursive rule samples from the normalized spectral measure of the
corresponding subtree, completing the induction.
\end{proof}

\subsection{Proposition~\ref{cor:sampler}} \label{sec:cor:sampler_proof}

\begin{proposition}[$O(MT)$ spectral sampler]
\label{cor:sampler}
Given the compiled program $\mathcal{P}_{\mathcal{T}}$ for the composite kernel
$k=\operatorname{Eval}_{K}(\mathcal{T})$, define
\begin{equation}
f_M(t) = \sqrt{\frac{2\,k(0)}{M}}
\sum_{m=1}^{M}
\cos(\omega_m t+b_m),
\end{equation}
where $\omega_1,\ldots,\omega_M\overset{\mathrm{iid}}{\sim}\mathcal{P}_{\mathcal{T}}$
and
$b_1,\ldots,b_M\overset{\mathrm{iid}}{\sim}\mathrm{Unif}[0,2\pi]$.
Then: (i) For every finite $M$, $\mathbb{E}\!\left[f_M(t)f_M(t')\right] =     k(t-t') \text{ for all } t,t'$; (ii) as $M\to\infty$, the finite-dimensional distributions of
$f_M$ converge to those of the unique zero-mean GP $\mathcal{GP}(0,k)$. 
In particular, for any fixed $t_1,\ldots,t_d$, $\bigl(f_M(t_1),\ldots,f_M(t_d)\bigr) \xrightarrow{d} \mathcal{N}(0,K_d) \text{ and } (K_d)_{ij}=k(t_i-t_j)$; (iii) for fixed $d$ and nonsingular $K_d$, this finite-dimensional convergence admits a Berry-Esseen rate $O(M^{-1/2})$, with a constant depending on $d$, the evaluation points, and $K_d$; and (iv) the total cost is $O(nM+MT)$, where $n$ is the number of leaves.
\end{proposition}

\begin{proof}
Let $k=\operatorname{Eval}_{K}(\mathcal{T})$ and let
$p_{\mathcal{T}}(d\omega)=d\mu_{\mathcal{T}}(\omega)/k(0)$ be the output law
of $\mathcal{P}_{\mathcal{T}}$ from Theorem~\ref{thm:compilation}.

\paragraph{(i) Exact covariance.}
For a single feature, with $\omega\sim p_{\mathcal{T}}$ and
$b\sim\mathrm{Unif}[0,2\pi]$, the product-to-sum identity gives
\begin{equation}
\mathbb{E}_b[
\cos(\omega t+b)\cos(\omega t'+b)]
=
\tfrac{1}{2}\cos(\omega(t-t')).
\end{equation}
Since $\omega\sim p_{\mathcal{T}}$ with
$p_{\mathcal{T}}(d\omega)=d\mu_{\mathcal{T}}(\omega)/k(0)$,
\begin{align}
\mathbb{E}_{\omega}\!\left[\cos(\omega(t-t'))\right]
&=
\int_{\mathbb{R}}
\cos(\omega(t-t'))\,p_{\mathcal{T}}(d\omega) \\
&=
\frac{1}{k(0)}
\int_{\mathbb{R}}
\cos(\omega(t-t'))\,d\mu_{\mathcal{T}}(\omega).
\end{align}
Because $k$ is real-valued and stationary, its spectral measure is symmetric,
and Bochner's representation reduces to
\begin{equation}
k(\tau)
=
\int_{\mathbb{R}}
\cos(\omega\tau)\,d\mu_{\mathcal{T}}(\omega).
\end{equation}
Setting $\tau=t-t'$ therefore gives
\begin{equation}
\mathbb{E}_{\omega}\!\left[\cos(\omega(t-t'))\right]
=
\frac{k(t-t')}{k(0)}.
\end{equation}
Moreover, distinct features have zero cross-covariance because
$\mathbb{E}_{b_m}[\cos(\omega_m t+b_m)]=0$ and the pairs
$(\omega_m,b_m)$ are independent. Therefore,
\begin{equation}
\mathbb{E}[f_M(t)f_M(t')]
=
\frac{2k(0)}{M}
\sum_{m=1}^{M}
\frac{1}{2}\frac{k(t-t')}{k(0)}
=
k(t-t').
\end{equation}

\paragraph{(ii) Finite-dimensional convergence.}
Fix arbitrary time points $t_1,\ldots,t_r$ and let
\begin{equation}
    \mathbf{f}_M
    =
    \bigl(f_M(t_1),\ldots,f_M(t_r)\bigr)^\top.
\end{equation}
To prove convergence of $\mathbf{f}_M$, consider an arbitrary vector
$c=(c_1,\ldots,c_r)^\top\in\mathbb{R}^r$ and the scalar projection
\begin{equation}
    c^\top \mathbf{f}_M
    =
    \sum_{j=1}^{r} c_j f_M(t_j)
    =
    \frac{1}{\sqrt{M}}
    \sum_{m=1}^{M} Y_m,
\end{equation}
where
\begin{equation}
    Y_m
    =
    \sqrt{2k(0)}
    \sum_{j=1}^{r}
    c_j\cos(\omega_m t_j+b_m).
\end{equation}
Because $(\omega_m,b_m)$ are i.i.d.\ across $m$, the variables
$Y_1,\ldots,Y_M$ are i.i.d. Moreover,
$\mathbb{E}[Y_m]=0$ since
$\mathbb{E}_{b_m}[\cos(\omega_m t_j+b_m)]=0$, and $Y_m$ is bounded for fixed
$c$ and $r$, hence has finite variance.

Using the covariance identity from part~(i),
\begin{align}
    \operatorname{Var}(Y_m)
    &=
    2k(0)
    \sum_{j,\ell=1}^{r}
    c_jc_\ell
    \mathbb{E}\!\left[
        \cos(\omega_m t_j+b_m)
        \cos(\omega_m t_\ell+b_m)
    \right] \\
    &=
    \sum_{j,\ell=1}^{r}
    c_jc_\ell k(t_j-t_\ell).
\end{align}
Let $K_r\in\mathbb{R}^{r\times r}$ denote the covariance matrix with
$(K_r)_{j\ell}=k(t_j-t_\ell)$. Then
\begin{equation}
    \operatorname{Var}(Y_m)=c^\top K_r c.
\end{equation}
Therefore, by the classical central limit theorem,
\begin{equation}
    c^\top\mathbf{f}_M
    =
    \frac{1}{\sqrt{M}}\sum_{m=1}^{M}Y_m
    \xrightarrow{d}
    \mathcal{N}\!\left(0,c^\top K_r c\right).
\end{equation}

Now let $\mathbf{Z}\sim\mathcal{N}(0,K_r)$. For every
$c\in\mathbb{R}^r$,
\begin{equation}
    c^\top\mathbf{Z}
    \sim
    \mathcal{N}\!\left(0,c^\top K_r c\right).
\end{equation}
Hence every scalar projection $c^\top\mathbf{f}_M$ converges in distribution
to the corresponding scalar projection $c^\top\mathbf{Z}$.
By the Cram\'er--Wold theorem, this implies
\begin{equation}
    \mathbf{f}_M
    \xrightarrow{d}
    \mathbf{Z}
    \sim
    \mathcal{N}(0,K_r).
\end{equation}
Since the choice of the finite set
$t_1,\ldots,t_r$ was arbitrary, the finite-dimensional distributions of
$f_M$ converge to those of $\mathcal{GP}(0,k)$.

\paragraph{(iii) Finite-dimensional convergence rate.}
Fix $t_1,\ldots,t_r$ and assume that $K_r$ is nonsingular. Define the i.i.d. random vectors
\begin{equation}
X_m = \sqrt{2 \, k(0)} \, 
(\cos(\omega_m t_1+b_m),
\ldots, 
\cos(\omega_m t_r+b_m))^{\top}
\end{equation}
so that
\begin{equation}
\mathbf{f}_M
=
\frac{1}{\sqrt{M}}
\sum_{m=1}^{M} X_m.
\end{equation}
By part~(i),
\begin{equation}
\mathbb{E}[X_m]=0,
\qquad
\operatorname{Cov}(X_m)=K_r.
\end{equation}
Whiten the summands by setting
\begin{equation}
W_m=K_r^{-1/2}X_m.
\end{equation}
Then $\mathbb{E}[W_m]=0$ and $\operatorname{Cov}(W_m)=I_r$. Moreover, since $|\cos(\cdot)|\leq 1$,
\begin{equation}
\|X_m\|_2
\leq
\sqrt{2k(0)r},
\end{equation}
and hence
\begin{equation}
\mathbb{E}\|W_m\|_2^3
\leq
\left(
\frac{2k(0)r}
{\lambda_{\min}(K_r)}
\right)^{3/2}
<\infty.
\end{equation}

A multivariate Berry-Esseen bound~\citep{bentkus2003dependence} therefore gives, for the class $\mathcal{C}_r$ of convex Borel sets in $\mathbb{R}^r$,
\begin{equation}
\sup_{A\in\mathcal{C}_r}
\left|
\Pr\!\left(
\frac{1}{\sqrt{M}}
\sum_{m=1}^{M}W_m
\in A
\right)
-
\Pr(Z\in A)
\right|
\leq
\frac{C\,r^{1/4}}{\sqrt{M}}\,
\mathbb{E}\|W_1\|_2^3.
\end{equation}

where $Z\sim\mathcal{N}(0,I_r)$ and $C$ is a universal constant.
Since multiplication by the invertible matrix $K_r^{1/2}$ preserves convexity of sets, the same $M^{-1/2}$ rate applies to
$\mathbf{f}_M$ relative to $\mathcal{N}(0,K_r)$. Thus, for fixed $r$ and fixed evaluation points,
\begin{equation}
\sup_{A\in\mathcal{C}_r}
\left|
\Pr(\mathbf{f}_M\in A)
-
\Pr(\mathbf{Z}\in A)
\right|
=
O(M^{-1/2}),
\qquad
\mathbf{Z}\sim\mathcal{N}(0,K_r).
\end{equation}
where the constant depends on $r$, the evaluation points through $K_r$, and $k(0)$. Thus, for any fixed finite set of evaluation points, the induced
finite-dimensional distribution converges to the corresponding
Gaussian-process marginal in convex-set distance at the
Berry-Esseen rate $O(M^{-1/2})$, and therefore also converges weakly.

\paragraph{(iv) Complexity.}
Drawing one frequency from $\mathcal{P}_{\mathcal{T}}$ requires at most one
traversal of an expression tree with $n$ leaves: sum nodes recurse into one
selected child, whereas product nodes recurse into both children and add the
resulting frequencies. Thus, $M$ frequency draws cost $O(nM)$ in the worst
case. Evaluating the $M$ spectral features at $T$ time points costs $O(MT)$,
giving total complexity $O(nM+MT)$. When $n$ is bounded independently of
$T$, as in our generator, this is $O(MT)$ in sequence length.
\end{proof}

\subsection{Proof of Proposition~\ref{prop:feature_tree_homomorphism}}
\label{sec:feature_tree_homomorphism_proof}

\begin{proposition*}[Proposition~\ref{prop:feature_tree_homomorphism} (Finite-rank feature homomorphism)]
Fix an index set $\mathcal{X}$ and let $\mathcal{K}_{\mathrm{FR}}$ be the commutative semiring of finite-rank positive-semidefinite kernels on $\mathcal{X}$ under addition and pointwise multiplication. Let
$$
\mathcal{F}_{\mathrm{FR}}
=
\bigl\{\,\psi:\mathcal{X}\rightarrow\mathbb{R}^{r}\;:\;r\in\mathbb{N}_0\,\bigr\}
\big/\sim,
\qquad
\psi\sim\psi'
\iff
r=r'
\text{ and }
\psi'=Q\psi
\text{ for some }Q\in O(r)
$$
denote finite-dimensional feature maps modulo orthogonal equivalence, including the empty map $\varnothing:\mathcal{X}\rightarrow\mathbb{R}^{0}$. Equip $\mathcal{F}_{\mathrm{FR}}$ with feature concatenation and the tensor-product feature map,
$$
(\psi_1\oplus\psi_2)(t)
=
\begin{bmatrix}\psi_1(t)\\ \psi_2(t)\end{bmatrix},
\qquad
(\psi_1\otimes\psi_2)(t)
=
\psi_1(t)\otimes\psi_2(t),
$$
and define
$$
\kappa:\mathcal{F}_{\mathrm{FR}}\longrightarrow\mathcal{K}_{\mathrm{FR}},
\qquad
\kappa\bigl([\psi]\bigr)(t,t')=\psi(t)^\top\psi(t').
$$
Then $\oplus$, $\otimes$, and $\kappa$ are well defined on orthogonal-equivalence classes, $(\mathcal{F}_{\mathrm{FR}},\oplus,\otimes)$ is a commutative semiring with additive
identity $[\varnothing]$ and multiplicative identity $[\mathbf{1}]$, $\mathbf{1}(t)\equiv1$, and
$$
\kappa:
(\mathcal{F}_{\mathrm{FR}},\oplus,\otimes)
\longrightarrow
(\mathcal{K}_{\mathrm{FR}},+,\cdot)
$$
is a surjective semiring homomorphism. Consequently, for any finite sum-product expression tree $\mathcal{T}$ whose leaves are assigned finite-rank feature representations,
$$
\kappa\!\left(
\operatorname{Eval}_{\mathcal F}(\mathcal{T})
\right)
=
\operatorname{Eval}_{K}(\mathcal{T}).
$$
\end{proposition*}
\begin{corollary}[Compiled feature dimension]
\label{cor:feature_dimension}
The dimension map $\dim:[\psi]\mapsto r$ is a semiring homomorphism $(\mathcal{F}_{\mathrm{FR}},\oplus,\otimes)\rightarrow(\mathbb{N}_0,+,\times)$. Hence, if leaf $\ell$ is assigned a representation of dimension $r_\ell$, the compiled representation of $\mathcal{T}$ has dimension $\operatorname{Eval}_{\mathbb{N}_0}(\mathcal{T})$, the tree evaluated in $(\mathbb{N}_0,+,\times)$ with each leaf replaced by $r_\ell$, and
$$
\operatorname{rank}\operatorname{Eval}_{K}(\mathcal{T})
\;\leq\;
\dim\operatorname{Eval}_{\mathcal F}(\mathcal{T})
=
\operatorname{Eval}_{\mathbb{N}_0}(\mathcal{T}).
$$
The inequality can be strict: for $\psi(t)=(1,t)^\top$ and $k=\kappa([\psi])$, the product $\psi\otimes\psi$ has dimension $4$ while $\operatorname{rank}(k^2)=3$.
\end{corollary}

\begin{proof}
We first show that the operations and the map $\kappa$ are well defined on orthogonal-equivalence classes. Suppose $\psi_j'=Q_j\psi_j$ with $Q_j\in O(r_j)$ for $j\in\{1,2\}$. Then
$$
\psi_1'\oplus\psi_2'
=
\begin{bmatrix}
Q_1 & 0\\
0 & Q_2
\end{bmatrix}
(\psi_1\oplus\psi_2),
$$
and the block-diagonal matrix is orthogonal. Hence concatenation is well defined on equivalence classes. Likewise,
$$
\psi_1'\otimes\psi_2'
=
(Q_1\otimes Q_2)(\psi_1\otimes\psi_2),
$$
and $Q_1\otimes Q_2$ is orthogonal, so tensor-product composition is also well defined. Moreover, if $\psi'=Q\psi$ with $Q$ orthogonal, then
$$
\psi'(t)^\top\psi'(t')
=
\psi(t)^\top Q^\top Q\psi(t')
=
\psi(t)^\top\psi(t'),
$$
so $\kappa$ is well defined.

We next verify the semiring structure. Feature concatenation is associative and commutative up to orthogonal coordinate permutations, and has the empty feature map $[\varnothing]$ as its identity. Tensor-product composition is likewise associative and commutative up to orthogonal coordinate permutations, with $[\mathbf{1}]$ as its identity. It distributes over concatenation because
$$
\psi_1\otimes(\psi_2\oplus\psi_3)
$$
differs from
$$
(\psi_1\otimes\psi_2)\oplus(\psi_1\otimes\psi_3)
$$
only by a permutation of coordinates. Finally, $\varnothing\otimes\psi=\varnothing$, so the additive identity is absorbing under multiplication. Therefore $(\mathcal{F}_{\mathrm{FR}},\oplus,\otimes)$ is a commutative semiring.

Now let $k_j=\kappa([\psi_j])$. For addition,
\begin{align}
\kappa([\psi_1]\oplus[\psi_2])(t,t')
&=
(\psi_1\oplus\psi_2)(t)^\top
(\psi_1\oplus\psi_2)(t') \\
&=
\psi_1(t)^\top\psi_1(t')
+
\psi_2(t)^\top\psi_2(t') \\
&=
k_1(t,t')+k_2(t,t').
\end{align}
Hence
$$
\kappa([\psi_1]\oplus[\psi_2])
=
\kappa([\psi_1])+\kappa([\psi_2]).
$$
For multiplication, the Kronecker-product identity
$$
(a\otimes b)^\top(c\otimes d)
=
(a^\top c)(b^\top d)
$$
gives
\begin{align}
\kappa([\psi_1]\otimes[\psi_2])(t,t')
&=
(\psi_1(t)\otimes\psi_2(t))^\top
(\psi_1(t')\otimes\psi_2(t')) \\
&=
\bigl(\psi_1(t)^\top\psi_1(t')\bigr)
\bigl(\psi_2(t)^\top\psi_2(t')\bigr) \\
&=
k_1(t,t')\,k_2(t,t').
\end{align}
Therefore
$$
\kappa([\psi_1]\otimes[\psi_2])
=
\kappa([\psi_1])\,\kappa([\psi_2]).
$$
The identities are preserved:
$$
\kappa([\varnothing])=0,
\qquad
\kappa([\mathbf{1}])=1.
$$
Thus $\kappa$ is a semiring homomorphism.

By definition, every finite-rank positive-semidefinite kernel admits a finite-dimensional feature representation $k(t,t')=\psi(t)^\top\psi(t')$. Hence $\kappa$ is surjective.

Finally, consider any finite sum-product expression tree $\mathcal{T}$ whose leaves are assigned finite-dimensional feature maps. Since $\kappa$ preserves both semiring operations, structural induction on $\mathcal{T}$ gives
$$
\kappa\!\left(
\operatorname{Eval}_{\mathcal F}(\mathcal{T})
\right)
=
\operatorname{Eval}_{K}(\mathcal{T}).
$$
\end{proof}

\subsection{Proof of Proposition~\ref{prop:gaussian_modulation}}
\label{sec:prop:gaussian_modulation_proof}

\begin{proposition*}[Proposition~\ref{prop:gaussian_modulation} (Gaussian modulation)]
Let $k_{\mathrm{FR}}(t,t') = \sum_{j=1}^{r}\psi_j(t)\psi_j(t')$ be a finite-rank kernel and let $k_g$ be any kernel admitting a zero-mean Gaussian-process realization. If
$g_1,\ldots,g_r\overset{\mathrm{ind}}{\sim}\mathcal{GP}(0,k_g)$ and
\begin{equation}
    f(t)=\sum_{j=1}^{r}\psi_j(t)g_j(t),
\end{equation}
then
\begin{equation}
    f\sim\mathcal{GP}\!\left(0,k_{\mathrm{FR}}k_g\right),
    \qquad
    \operatorname{Cov}(f(t),f(t'))
    =
    k_{\mathrm{FR}}(t,t')k_g(t,t').
\end{equation}
\end{proposition*}

\begin{proof}
For any finite set of time points, $f$ is a linear transformation of the
jointly Gaussian variables $\{g_j(t_i)\}$ and is therefore Gaussian.
Moreover,
\begin{align}
\operatorname{Cov}(f(t),f(t'))
&=
\sum_{j,\ell=1}^{r}
\psi_j(t)\phi_\ell(t')
\operatorname{Cov}(g_j(t),g_\ell(t')) \\
&=
\sum_{j=1}^{r}
\psi_j(t)\psi_j(t')k_g(t,t') \\
&=
k_{\mathrm{FR}}(t,t')k_g(t,t'),
\end{align}
where the second equality follows from independence of the $g_j$.
\end{proof}

\section{Examples of \methodname{} Realization Operators}
\label{sec:method_realization_examples}

This section gives concrete examples of the realization operators used by \methodname{} and verifies their covariance properties. We distinguish \emph{law-preserving} realizations, which reproduce both the target covariance and Gaussian-process law, from \emph{covariance-preserving} realizations, which reproduce the target kernel exactly but may induce a non-Gaussian random-function prior.

\subsection{Finite-Rank Kernels}
\label{sec:finite_rank_examples}

For any finite-rank kernel
$k(t,t')=\psi(t)^\top\psi(t')$ with $\psi(t)\in\mathbb{R}^r$, drawing
$z\sim\mathcal{N}(0,I_r)$ and setting $f(t)=\psi(t)^\top z$ yields
\[
\operatorname{Cov}(f(t),f(t'))
=
\psi(t)^\top\mathbb{E}[zz^\top]\psi(t')
=
k(t,t').
\]
Because $f$ is a linear transformation of Gaussian coefficients, this
realization is exact and law-preserving.

\paragraph{Linear kernel.}
For
$k_{\mathrm{lin}}(t,t')=\sigma_0^2+\sigma_1^2tt'$,
take $\psi(t)=[\sigma_0,\sigma_1t]^\top$ and
$z=(z_0,z_1)^\top\sim\mathcal{N}(0,I_2)$. Then
$f(t)=\sigma_0z_0+\sigma_1z_1t$, i.e., a random affine trend, and
$\operatorname{Cov}(f(t),f(t'))=\sigma_0^2+\sigma_1^2tt'$.

\paragraph{Polynomial kernels.}
If a polynomial kernel admits the finite expansion
$k_{\mathrm{poly}}(t,t')=\sum_{j=0}^{r-1}\psi_j(t)\psi_j(t')$, define
$\psi(t)=[\phi_0(t),\ldots,\phi_{r-1}(t)]^\top$. The realization
$f(t)=\sum_{j=0}^{r-1}z_j\phi_j(t)$ with
$z_j\overset{\mathrm{iid}}{\sim}\mathcal{N}(0,1)$ is Gaussian and satisfies
$\operatorname{Cov}(f(t),f(t'))=k_{\mathrm{poly}}(t,t')$ exactly.

\paragraph{Jacobi and Hermite kernels.}
The same construction applies when the feature map is formed from a finite
collection of Jacobi or Hermite basis functions. If
$k(t,t')=\sum_{j=0}^{r-1}\phi_j(t)\phi_j(t')$, with $\phi_j$ drawn from the
corresponding polynomial family, then
$f(t)=\sum_{j=0}^{r-1}z_j\phi_j(t)$ is an exact law-preserving realization.
Thus these kernels can be sampled in $O(rT)$ time without materializing a
$T\times T$ covariance matrix.

\subsection{Recursive Infinite-Rank Realizations}
\label{sec:infinite_rank_examples}

Some nonstationary kernels are not finite rank but admit exact recursive realizations with fixed-dimensional Gaussian state.

\paragraph{Gaussian independent increments.}
Consider
\[
f(t_i)=f(t_{i-1})+\epsilon_i,
\qquad
\epsilon_i\sim\mathcal{N}(0,q_i),
\]
with independent increments and $f(t_0)=0$. Then
$f(t_i)=\sum_{\ell=1}^{i}\epsilon_\ell$, and therefore
\[
\operatorname{Cov}(f(t_i),f(t_j))
=
\sum_{\ell=1}^{\min(i,j)}q_\ell
=
V\!\left(\min(t_i,t_j)\right),
\]
where $V(t_i)=\sum_{\ell=1}^{i}q_\ell$. The resulting process is Gaussian,
so this is an exact law-preserving realization.

\paragraph{Wiener/min kernel.}
Choosing $q_i=\sigma^2(t_i-t_{i-1})$ gives
$V(t_i)=\sigma^2t_i$ and hence
\[
k_{\mathrm W}(t,t')
=
\sigma^2\min(t,t').
\]
Thus the Wiener, or min, kernel is sampled exactly by cumulative summation of
independent Gaussian increments in $O(T)$ time.

\paragraph{Integrated Wiener processes.}
Higher-order integrated Wiener processes require a finite-dimensional latent
state rather than a scalar recursion. In general, let
\[
x_{i+1}=A_i x_i+\eta_i,
\qquad
\eta_i\sim\mathcal{N}(0,Q_i),
\qquad
f(t_i)=C_i x_i,
\]
where $A_i$ is the state-transition matrix, $Q_i$ the innovation covariance, and $C_i$ the projection from latent state to the observed scalar process. For integrated Wiener processes, the state contains the current process value together with the required derivative or integral components. Since the recursion is linear Gaussian, the resulting process is Gaussian and its induced covariance is reproduced exactly by sequential simulation.

\paragraph{Finite-dimensional Gaussian state-space models.}
Consider
$$
x_{i+1}=A_i x_i+\eta_i,
\qquad
\eta_i\sim\mathcal N(0,Q_i),
\qquad
f(t_i)=C_i x_i,
$$
with Gaussian initial state and independent innovations. This defines a Gaussian process whose covariance is induced by the state recursion and can be sampled exactly by sequential simulation, without constructing the corresponding $T\times T$ covariance matrix. For fixed state dimension $d$, sampling costs $O(Td^2)$ in general and $O(T)$ when $d$ is fixed and the transition structure is constant-size.

\subsection{Composition in Realization Space}
\label{sec:realization_composition_examples}

\methodname{} combines independently realized child processes directly in
sample-path space. The resulting guarantees depend on the composition rule.

\paragraph{Independent sums.}
Let $f_a$ and $f_b$ be independent zero-mean processes with covariance
kernels $k_a$ and $k_b$, and define $f_+(t)=f_a(t)+f_b(t)$. Then
\[
\operatorname{Cov}(f_+(t),f_+(t'))
=
k_a(t,t')+k_b(t,t'),
\]
since the cross terms vanish by independence and zero means. If both child
processes are Gaussian, their sum is Gaussian; hence independent addition is
law-preserving in the Gaussian case.

\paragraph{Finite-rank $\times$ Gaussian: Gaussian modulation.}
Let
\[
k_{\mathrm{FR}}(t,t')
=
\sum_{j=1}^{r}\psi_j(t)\psi_j(t')
\]
and let
$g_j\overset{\mathrm{ind}}{\sim}\mathcal{GP}(0,k_g)$.
Define
\[
f(t)=\sum_{j=1}^{r}\psi_j(t)g_j(t).
\]
Then
\[
\operatorname{Cov}(f(t),f(t'))
=
\sum_{j=1}^{r}\psi_j(t)\psi_j(t')k_g(t,t')
=
k_{\mathrm{FR}}(t,t')k_g(t,t').
\]
Because $f$ is a linear combination of jointly GPs, it is
itself Gaussian. Gaussian modulation therefore preserves both the product
kernel and the full Gaussian-process law.

\paragraph{General independent products.}
Let $f_a$ and $f_b$ be independent zero-mean processes with covariance
kernels $k_a$ and $k_b$, and define
$f_\times(t)=f_a(t)f_b(t)$. Then
\[
\begin{aligned}
\operatorname{Cov}(f_\times(t),f_\times(t'))
&=
\mathbb{E}[f_a(t)f_a(t')f_b(t)f_b(t')] \\
&=
\mathbb{E}[f_a(t)f_a(t')]
\mathbb{E}[f_b(t)f_b(t')] \\
&=
k_a(t,t')k_b(t,t').
\end{aligned}
\]
Thus independent path multiplication preserves the target product kernel
exactly. Unlike Gaussian modulation, however, it does not generally preserve
Gaussian law.

\paragraph{Wiener $\times$ stationary.}
Let
$B\sim\mathcal{GP}(0,k_{\mathrm W})$ with
$k_{\mathrm W}(t,t')=\sigma^2\min(t,t')$, and let
$g\sim\mathcal{GP}(0,k_{\mathrm{stat}})$ independently. Setting
$f(t)=B(t)g(t)$ gives
\[
\operatorname{Cov}(f(t),f(t'))
=
\sigma^2\min(t,t')\,k_{\mathrm{stat}}(t-t')
\]
exactly. The marginals are generally product-normal rather than Gaussian, so
this realization is covariance-preserving but not law-preserving.

\paragraph{Summary.}
These examples illustrate the hierarchy used by \methodname{}. Whenever possible,
the generator uses a law-preserving realization---spectral synthesis in the
large-$M$ limit, exact finite-rank feature sampling, exact Gaussian
state-space simulation, or Gaussian modulation. When a Gaussian-preserving
product realization is unavailable, independent path multiplication provides
an exact covariance-preserving alternative. In all cases, the realization is
performed directly in frequency, feature, state, or sample-path space rather
than through dense covariance factorization.

\clearpage
\section{\methodname{} Implementation Details}
\label{sec:fks_details}

This section provides the full implementation details of the \methodname{} configuration used in our empirical evaluation.

\subsection{Kernel Bank}
\label{sec:kernel_bank_details}

The bank comprises 18 base kernels and stochastic processes, grouped below by temporal behavior.

\noindent\textbf{Stationary kernels} (RBF, Mat\'ern, RationalQuadratic,
Constant) generate the slowly varying processes that form the backbone of
most time series: their spectral mass concentrates at low frequencies (the
RBF spectrum is Gaussian and decays super-exponentially; Mat\'ern spectra
decay polynomially at a rate set by $\nu$, giving explicit control over
sample-path differentiability).

\noindent\textbf{Periodic kernels} (ExpSineSquared, PeriodicWaveform) produce seasonal and cyclical patterns. The addition of non-sinusoidal waveforms (square, triangle, sawtooth, comb) captures the sharp transitions seen in industrial demand, sensor duty cycles, and power systems.

\noindent\textbf{Trend and growth kernels} (DotProduct, Polynomial, Jacobi, Hermite, Wiener, IntegratedWiener) model nonstationary level shifts. Polynomial and orthogonal-basis kernels generate structured trends; Wiener and IntegratedWiener produce stochastic drift.

\noindent\textbf{Regime and transient kernels} (ChangePoint, Windowed, ArcCosine) produce structural breaks and localized events. When multiplied with stationary kernels, ChangePoint yields series with distinct regimes separated by smooth sigmoidal transitions, while Windowed produces transient oscillations confined to a temporal window---patterns absent from both the original KernelSynth bank and ARIMA-based generators like SarSim0.

\noindent\textbf{Noise processes.} White noise and Student-$t$ noise share the
same flat-spectrum covariance; they differ in law, not kernel. A covariance
function is blind to tail behavior, so heavy-tailed marginals cannot be obtained from any Gaussian covariance-based sampler; \methodname{} attaches the Student-$t$ law through a direct time-domain sampler while preserving the white second-order structure.

Table~\ref{tab:expended_kernel_bank} lists all bank entries with their hyperparameter grids and sampling weights.

\begin{table}[h]
\centering
\caption{Complete bank of base kernels and stochastic processes used in \methodname{}.
Weights determine the relative probability of selecting each bank entry as{selecting each kernel type as}
a leaf in the expression tree. Hyperparameters are drawn uniformly from the
listed discrete grids.
\textcolor{blue}{Blue} entries are new additions beyond the legacy
KernelSynth bank~\citep{ansari2024chronos}.
}
\label{tab:expended_kernel_bank}
\setlength{\tabcolsep}{4pt}
\newcolumntype{P}[1]{>{\raggedright\arraybackslash}p{#1}}
\begin{tabular}{%
  P{0.20\linewidth}
  P{0.15\linewidth}
  c
  P{0.30\linewidth}
  P{0.17\linewidth}}
\toprule
\textbf{Kernel / process} & \textbf{Class} & \textbf{Weight} &
\textbf{Hyperparameters} & \textbf{Realization Space} \\
\midrule

\multicolumn{5}{l}{\textit{Smooth, stationary: slowly varying, multi-scale, and controlled-roughness processes}} \\
RBF & Stationary & 3.0 &
length\_scale $\in$ \{20.48, 51.2, 102.4, 204.8, 358.4, 1024, 10240\}$/1024$ &
Spectral \\
\textcolor{blue}{Mat\'ern} & Stationary & 1.0 &
length\_scale $\in$ \{20.48, 51.2, 102.4, 204.8\}$/1024$;
$\nu \in$ \{0.5, 1.5, 2.5\} & Spectral \\
RationalQuadratic & Stationary & 3.0 &
length\_scale $\in$ \{51.2, 102.4, 204.8, 1024\}$/1024$;
$\alpha \in$ \{0.1, 1, 3, 10, 30\} & Spectral \\
Constant & Stationary & 1.0 & --- & Spectral \\

\midrule
\multicolumn{5}{l}{\textit{Periodic, stationary: smooth seasonal cycles and sharp-overtone periodicity}} \\
ExpSineSquared & Stationary & 21.0 &
period $\in$ \{24, 48, 96, 168, 336, 672, 7, 14, 30, 60, 365, 730,
4, 26, 52, 6, 12, 40, 10\} & Spectral tree \\
\textcolor{blue}{PeriodicWaveform} & Stationary & 1.0 &
shape $\in$ \{square, triangle, sawtooth, comb\};
period $\in$ \{10.24, 20.48, 51.2, 102.4, 256\}$/1024$ & Spectral \\

\midrule
\multicolumn{5}{l}{\textit{Rough / noisy: uncorrelated Gaussian and heavy-tailed fluctuations}} \\
White & Stationary & 2.0 &
noise\_level $\in$ \{0.1, 1.0\} & Spectral \\
\textcolor{blue}{Student $t$-dist)} & Stationary & 1.0 &
noise\_level $\in$ \{0.1, 1.0\}; df $\in$ \{3, 5, 8\} & Time-domain \\

\midrule
\multicolumn{5}{l}{\textit{Trend / growth: linear, polynomial, stochastic, and nonlinear nonstationarity}} \\
DotProduct & Non-Stationary Finite-Rank & 3.0 &
$\sigma_0 \in$ \{0, 1, 10\} & Feature \\
\textcolor{blue}{Polynomial} & Non-Stationary Finite-Rank & 1.0 &
degree $\in$ \{1, 2, 3, 4, 5\} & Feature \\
\textcolor{blue}{Jacobi} & Non-Stationary Finite-Rank & 1.0 &
degree $\in$ \{2, 3, 4, 5\};
$a \in$ \{0.5, 1, 2, 4\};
$b \in$ \{0.5, 1, 2, 4\} & Feature \\
\textcolor{blue}{Hermite} & Non-Stationary Finite-Rank & 1.0 &
degree $\in$ \{2, 3, 4, 5\};
scale $\in$ \{0.5, 1, 1.5, 2\} & Feature \\
\textcolor{blue}{Wiener} & Structured Infinite-Rank & 5.0 &
$\sigma = 1.0$ & Time-domain \\
\textcolor{blue}{IntegratedWiener} & Structured Infinite-Rank & 5.0 &
order $k \in$ \{1, 2\}; $\sigma = 1.0$ & Time-domain \\
\textcolor{blue}{ArcCosine} & Structured Infinite-Rank & 5.0 &
order $\in$ \{0, 1\};
$n_\text{features} \in$ \{64, 128, 256\} & Time-domain \\

\midrule
\multicolumn{5}{l}{\textit{Regime / transient: structural breaks, localized events, and modulated stochastic dynamics}} \\
\textcolor{blue}{Windowed} & Non-Stationary Finite-Rank & 1.0 &
type $\in$ \{hann, tukey, gauss\};
$\mu \sim U(0.2, 0.8)$;
param $\sim U(0.2, 0.7)$ & Feature \\
\textcolor{blue}{ChangePoint} & Non-Stationary Finite-Rank & 1.0 &
location $\sim U(0.2, 0.8)$;
width $\sim U(0.02, 0.1)$ & Feature \\
\textcolor{blue}{Wiener$\times$Stationary} & Structured Infinite-Rank & 5.0 &
$\sigma = 1.0$ & Time-domain \\
\bottomrule
\end{tabular}
\end{table}

\paragraph{Spectral densities (stationary kernels).}
Stationary kernels are sampled via spectral compilation (Theorem~\ref{thm:compilation}). Their normalized spectral densities $p(\omega) = S(\omega)/k(0)$ are:
\begin{align}
    \text{RBF:} \quad p(\omega) &= \mathcal{N}(\omega; 0, (2\pi\ell)^{-2}), \\
    \text{Mat\'ern:} \quad p(\omega) &\propto \left(\frac{2\nu}{\ell^2} + 4\pi^2\omega^2\right)^{-(\nu + 1/2)}, \\
    \text{ESS:} \quad p(\omega) &= \sum_{n=-\infty}^{\infty} I_n(\eta)\, e^{-\eta}\, \delta(\omega - n/P), \quad \eta = \ell^{-2}, \\
    \text{RQ:} \quad p(\omega) &\propto |\omega|^{\alpha-1/2} K_{\alpha-1/2}(2\pi\ell\sqrt{2\alpha}\,|\omega|), \\
\text{White:} \quad p(\omega) &= \mathrm{Unif}[-\pi,\pi] \quad \text{(flat on the Nyquist band)},\\
    \text{Waveform:} \quad p(\omega) &= \sum_{n=1}^{N_h} c_n\, \delta(\omega - n/P),
\end{align}
where $\ell$ is the length scale, $P$ the period, $I_n$ are modified Bessel functions, and $c_n$ are the Fourier coefficients of the waveform shape.

The white-noise kernel $k(\tau)=\sigma^{2}\delta_{\tau,0}$, with $\delta_{\tau,0}$ the Kronecker delta on integer lags, is discontinuous at the origin and therefore not an element of $\mathcal{K}_{\mathrm{stat}}$ as a kernel on $\mathbb{R}$; a constant density on $\mathbb{R}$ is likewise not a finite measure. It is instead handled by the discrete-time (Herglotz) form of Bochner's theorem on the uniform sampling grid, where, with unit spacing, its spectral measure
is $\sigma^{2}\,\mathrm{Unif}[-\pi,\pi]$, since
$$
\frac{\sigma^{2}}{2\pi}\int_{-\pi}^{\pi}\cos(\omega\tau)\,d\omega
=
\sigma^{2}\,\frac{\sin(\pi\tau)}{\pi\tau}
=
\sigma^{2}\delta_{\tau,0}
\qquad\text{for every integer }\tau.
$$
Convolution at a product node can push sampled frequencies outside $[-\pi,\pi]$; this is immaterial on the grid, because $e^{i\omega\tau}$ is $2\pi$-periodic in $\omega$ for integer $\tau$, so out-of-band frequencies alias onto band-equivalent ones without changing the realized covariance.

\paragraph{Feature maps (finite-rank kernels).}
Nonstationary kernels with $k(t, t') = \psi(t)^\top \psi(t')$ are sampled via Gaussian modulation (Proposition~\ref{prop:gaussian_modulation}). Their feature maps are:
\begin{align}
    \text{DotProduct:} \quad \psi(t) &= [\sigma_0,\, t]^\top, \quad r = 2, \\
    \text{Polynomial:} \quad \psi(t) &= [1,\, t,\, t^2, \ldots, t^d]^\top, \quad r = d + 1, \\
    \text{Windowed:} \quad \psi(t) &= w(t; \mu, \sigma_w), \quad r = 1, \\
    \text{ChangePoint:} \quad \psi(t) &= [\sigma(a(t - c)),\, 1 - \sigma(a(t - c))]^\top, \quad r = 2,
\end{align}
where $w$ is the window function (Hann, Tukey, or Gaussian), $\sigma$ is the sigmoid, $c$ is the changepoint location, and $a = 1/\text{width}$ controls sharpness.

\paragraph{Direct samplers.}
Wiener and IntegratedWiener kernels are sampled via cumulative summation in $O(T)$: $W(t) = \sigma \sum_{i=1}^{t} \epsilon_i$ with $\epsilon_i \sim \mathcal{N}(0, 1/T)$, and integrated Wiener applies $k$ successive cumulative sums. ArcCosine kernels use a random feature approximation with ReLU (order 1) or Heaviside (order 0) activation applied to random projections.

\subsection{Kernel Composition}
\label{sec:kernel_composition_details}

Expression trees are sampled as follows:
\begin{enumerate}
    \item Draw the number of leaves $K \sim \mathrm{Uniform}\{1, 2, 3, 4, 5\}$ (i.e., $n_K = 5$).
    \item Sample $K$ leaf kernels independently from the weighted kernel bank (Table~\ref{tab:expended_kernel_bank}).
    \item Fold left-associatively: starting from the first leaf, at each step combine with the next leaf using addition ($+$) with probability $p_\text{add} = 0.5$ or multiplication ($\times$) with probability $0.5$.
\end{enumerate}

The resulting expression tree is then partitioned:
\begin{itemize}
    \item \textbf{Stationary subtrees} (all leaves are stationary) are compiled into a single spectral sampling program via Theorem~\ref{thm:compilation}.
    \item \textbf{Mixed products} (stationary $\times$ finite-rank) are handled via Gaussian modulation (Proposition~\ref{prop:gaussian_modulation}).
    \item \textbf{Remaining leaves} (Wiener, ArcCosine, Student-t) use their dedicated $O(T)$ samplers.
\end{itemize}

\subsection{Sampling}
\label{sec:sampling_details}

Path synthesis uses $M = 64$ random Fourier features. For a compiled stationary expression with spectral program $\mathcal{P}$, the sample path is:
\begin{equation}
    f(t) = \sqrt{\frac{2\,k(0)}{M}} \sum_{m=1}^{M} \cos(2\pi\omega_m t + b_m), \quad \omega_m \sim \mathcal{P},\; b_m \sim \mathrm{Unif}[0, 2\pi].
\end{equation}

\begin{figure}[h]
    \centering
    \includegraphics[width=\textwidth]{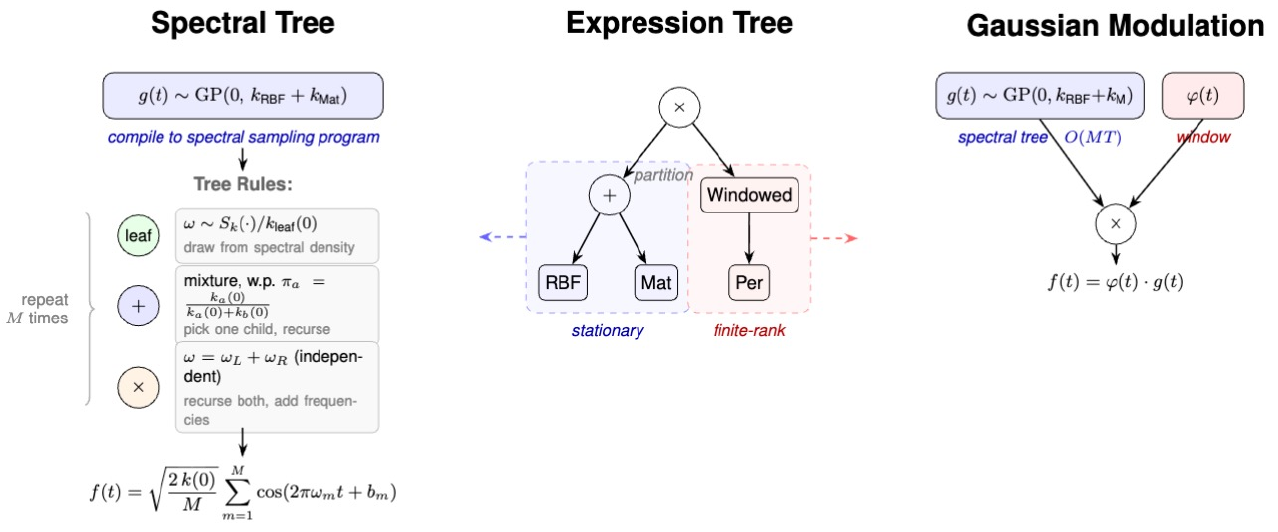}
    \caption{Sampling diagram illustrating spectral tree compilation and Gaussian modulation. Stationary kernel expression trees are compiled into spectral sampling programs that draw frequencies directly, while nonstationary finite-rank factors are incorporated via deterministic envelope modulation of independent GP draws.}
    \label{fig:sampling_diagram}
\end{figure}

Figure~\ref{fig:sampling_diagram} illustrates sampling procedure of an example tree with both stationary and non-stationary finite-rank kernels, showing how spectral tree compilation converts kernel expression trees into frequency draws and how Gaussian modulation handles nonstationary factors.

Generation is performed on-the-fly during training with no pre-materialized dataset, providing an effectively infinite and non-repeating pretraining corpus.

\subsection{Augmentation}
\label{sec:augmentation_details}

Generated series undergo a two-stage augmentation pipeline:

\paragraph{Stage 1: Offline augmentation (SCM).}
Applied with probability 1.0. A Structural Causal Model (SCM) augmentation correlates independently generated series via random DAG propagation:
\begin{itemize}
    \item A random DAG with $N_\text{nodes} = 8$ nodes and maximum in-degree 6 is sampled.
    \item Root nodes are assigned series from the generated batch.
    \item Non-root nodes compute $z = \sigma(\sum_j w_j \cdot \text{parent}_j + b)$, where $\sigma$ is drawn uniformly from \{linear, ReLU, sigmoid, sin, mod, leakyReLU\} and $w_j \sim \mathcal{N}(0, 1)$.
    \item $N_\text{channels} = 4$ output nodes are selected per group, producing correlated  series from independent GP draws.
\end{itemize}

\paragraph{Stage 2: Online augmentation (value transforms).}
Applied with probability $p = 0.5$. One of the following transforms is selected uniformly at random:

\begin{itemize}
    \item \textbf{Quantization}: Snaps continuous values to $L \sim U(3, 20)$ non-equidistant levels uniformly distributed within the series range, simulating discrete/integer demand data.
    \item \textbf{SpikeInjection}: Adds periodic spike trains following TiRex Algorithm~3. Parameters: period $\pi \sim U(10, 512)$, kernel width $\sim U(1, 20)$, kernel shape $\in$ \{tophat, RBF, triangle\}, periodic pattern $\in$ \{simple, 3-periodic, 4-periodic\}, amplitude $\sim \text{LogNormal}(0, 1) \times 3\sigma_y$.
    \item \textbf{AmplitudeModulation}: Multiplies by a piecewise-linear envelope with $k \sim U(0, 5)$ random changepoints and amplitudes $a_i \sim \mathcal{N}(1, 1)$, producing non-stationary scale changes and heteroscedastic variance.
\end{itemize}

\clearpage
\section{Pretraining Details}
\label{sec:training_details}
\subsection{Model pretraining at \texorpdfstring{$L=1024$}{L=1024} for all synthetic generators}
\label{sec:pretraining_l1024}
In this section, we describe in details the training configs used for each model for results in Table~\ref{tab:main_result_1}. 
All generators generate sequence of length $L=1024$ and all share the same training protocol within each model.

\newcolumntype{Y}{>{\raggedright\arraybackslash}p{0.34\textwidth}}
\newcolumntype{Z}{>{\raggedright\arraybackslash}p{0.58\textwidth}}

\begin{table}[htbp]
\centering\small\setlength{\tabcolsep}{4pt}
\caption{N-BEATS pretraining hyperparameters ($L=1024$).}
\label{tab:hp_nbeats}
\begin{tabular}{@{}YZ@{}}
\toprule
\textbf{Hyperparameter} & \textbf{Value} \\
\midrule
\multicolumn{2}{@{}l}{\emph{Architecture}} \\
Backbone & N-BEATS, generic blocks \\
Blocks / FC layers per block & 10 / 3 \\
Layer width & 1024 \\
Weight sharing across blocks & no \\
Input / output size & $896$ / $128\times 9$ quantiles \\
\midrule
\multicolumn{2}{@{}l}{\emph{Data}} \\
Series length / horizon & 1024 / 128 \\
Training context & $\mathrm{Unif}[8, 896]$ \\
Batch size & 256 per GPU, 2 GPUs \\
\midrule
\multicolumn{2}{@{}l}{\emph{Optimization}} \\
Optimizer & Adam, lr $10^{-4}$, no weight decay \\
LR schedule & 10k warmup, cosine to $0.1\times$ peak \\
Steps & 250k \\
Gradient clipping & 0.1 \\
Precision & bf16-mixed \\
Loss & pinball, quantiles $\{0.1,\dots,0.9\}$ \\
\bottomrule
\end{tabular}
\end{table}\begin{table}[htbp]
\centering\small\setlength{\tabcolsep}{4pt}
\caption{MQCNN pretraining hyperparameters ($L=1024$).}
\label{tab:hp_mqcnn}
\begin{tabular}{@{}YZ@{}}
\toprule
\textbf{Hyperparameter} & \textbf{Value} \\
\midrule
\multicolumn{2}{@{}l}{\emph{Architecture}} \\
Backbone & MQ-CNN, univariate \\
Encoder & dilated causal Conv1d, kernel 2, dilations $1,2,\dots,512$ (10 layers), residual connections \\
Encoder hidden size & 128 \\
Decoder hidden sizes & horizon-agnostic context 100, horizon-specific context 20, local decoder 20 \\
Dropout & 0.1 \\
Input / output size & $896$ / $128\times 9$ quantiles \\
\midrule
\multicolumn{2}{@{}l}{\emph{Data}} \\
Series length / horizon & 1024 / 128 \\
Training context & $\mathrm{Unif}[8, 896]$ \\
Batch size & 256 per GPU, 2 GPUs \\
\midrule
\multicolumn{2}{@{}l}{\emph{Optimization}} \\
Optimizer & AdamW, lr $10^{-3}$, no weight decay \\
LR schedule & 10k warmup, cosine to $0.1\times$ peak \\
Steps & 250k \\
Gradient clipping & 0.1 \\
Precision & bf16-mixed \\
Loss & pinball, quantiles $\{0.1,\dots,0.9\}$ \\
\bottomrule
\end{tabular}
\end{table}

\begin{table}[htbp]
\centering\small\setlength{\tabcolsep}{4pt}
\caption{Chronos-2 pretraining hyperparameters ($L=1024$).}
\label{tab:hp_chronos2}
\begin{tabular}{@{}YZ@{}}
\toprule
\textbf{Hyperparameter} & \textbf{Value} \\
\midrule
\multicolumn{2}{@{}l}{\emph{Architecture}} \\
Backbone & Chronos-2 base (T5-style encoder) \\
$d_{\mathrm{model}}$ / $d_{\mathrm{ff}}$ / $d_{\mathrm{kv}}$ & 768 / 3072 / 64 \\
Layers / heads & 12 / 12 \\
Feed-forward / positions & ReLU / RoPE ($\theta=10^{4}$) \\
Dropout / init.\ factor & 0.1 / 0.05 \\
Patch size (input $=$ output, stride) & 16 \\
Max.\ output patches & 8 ($=H/16$) \\
Quantiles & 21 levels: $0.01$, $0.05$, $0.1$, $0.15$, \dots, $0.95$, $0.99$ \\
\midrule
\multicolumn{2}{@{}l}{\emph{Data}} \\
Context / horizon & 1024 / 128 \\
Min.\ context / value-drop prob. & 64 / 0.2 \\
Training mode & univariate \\
Batch size & 32 per GPU, 8 GPUs (256) \\
\midrule
\multicolumn{2}{@{}l}{\emph{Optimization}} \\
Optimizer & AdamW (fused), lr $10^{-4}$ \\
LR schedule & cosine, 5\% warmup \\
Steps & 2M \\
\bottomrule
\end{tabular}
\end{table}\begin{table}[htbp]
\centering\small\setlength{\tabcolsep}{4pt}
\caption{PatchTST-FM pretraining hyperparameters ($L=1024$).}
\label{tab:hp_patchtstfm}
\begin{tabular}{@{}YZ@{}}
\toprule
\textbf{Hyperparameter} & \textbf{Value} \\
\midrule
\multicolumn{2}{@{}l}{\emph{Architecture}} \\
Backbone & PatchTST-FM base (pre-norm encoder) \\
$d_{\mathrm{model}}$ / layers / heads & 1024 / 20 / 16 \\
Patch size & 16 \\
Quantile head & 99 levels $\{0.01,\dots,0.99\}$ \\
Context length & 1024 \\
Masking & ratio 0.4, contiguous blocks of 8 patches \\
Prediction tail mask & up to 128 steps ($=H$) \\
\midrule
\multicolumn{2}{@{}l}{\emph{Data}} \\
Series length / horizon & 1024 / 128 \\
Training context & $\mathrm{Unif}[64, 896]$ \\
Batch size & 32 per GPU, 8 GPUs, $4\times$ accumulation (1024) \\
\midrule
\multicolumn{2}{@{}l}{\emph{Optimization}} \\
Optimizer & AdamW, lr $3\cdot 10^{-4}$, $\beta=(0.9, 0.95)$, wd 0.1 \\
LR schedule & 5k warmup, cosine to $0.033\times$ peak \\
Steps & 100k \\
Gradient clipping & 1.0 \\
Precision & fp16-mixed \\
\bottomrule
\end{tabular}
\end{table}
\begin{table}[htbp]
\centering\small\setlength{\tabcolsep}{4pt}
\caption{S4D pretraining hyperparameters ($L=1024$).}
\label{tab:hp_s4d}
\begin{tabular}{@{}YZ@{}}
\toprule
\textbf{Hyperparameter} & \textbf{Value} \\
\midrule
\multicolumn{2}{@{}l}{\emph{Architecture}} \\
Backbone & S4D \\
Width / state size & 512 / 128 \\
Depth / expansion & 6 / 4 \\
Initialization & S4D-Lin \\
Dropout & 0 \\
Context / output & 1024 / $128\times 9$ quantiles \\
\midrule
\multicolumn{2}{@{}l}{\emph{Data}} \\
Series length / horizon & 1024 / 128 \\
Training context & $\mathrm{Unif}[8, 896]$ \\
Batch size & 32 per GPU, 8 GPUs (256) \\
\midrule
\multicolumn{2}{@{}l}{\emph{Optimization}} \\
Optimizer & AdamW, lr $10^{-3}$, wd 0.03 \\
LR schedule & 5k warmup, cosine to $0.01\times$ peak \\
Steps & 250k \\
Gradient clipping & 1.0 \\
Precision & bf16-mixed \\
Loss & pinball, quantiles $\{0.1,\dots,0.9\}$ \\
\bottomrule
\end{tabular}
\end{table}

\begin{table}[htbp]
\centering\small\setlength{\tabcolsep}{4pt}
\caption{TiRex pretraining hyperparameters ($L=1024$).}
\label{tab:hp_tirex}
\begin{tabular}{@{}YZ@{}}
\toprule
\textbf{Hyperparameter} & \textbf{Value} \\
\midrule
\multicolumn{2}{@{}l}{\emph{Architecture}} \\
Backbone & TiRex (xLSTM, sLSTM blocks), 35M parameters \\
Blocks / embedding dim / heads & 12 / 512 / 4 \\
Feed-forward dim & 2048 \\
Patch size (input $=$ output) & 32 \\
Quantiles & 9 levels $\{0.1,\dots,0.9\}$ \\
\midrule
\multicolumn{2}{@{}l}{\emph{Data}} \\
Series length / training context & 1024 / windows of 192--1024 \\
Prediction tail mask & 128 steps (fixed), $\geq 64$ visible \\
Context masking & up to 25\% of patches in up to 5 blocks \\
Batch size & 256 (global) \\
\midrule
\multicolumn{2}{@{}l}{\emph{Optimization}} \\
Learning rate & $10^{-3}$, cosine to $10^{-4}$, 5\% warmup \\
Weight decay & 0.01 \\
Steps & 500k \\
Gradient clipping & 1.0 \\
Precision & bf16 \\
\bottomrule
\end{tabular}
\end{table}

\clearpage
\subsection{Model pretraining at \texorpdfstring{$L=8192$}{L=8192} for HF comparison}
\label{sec:pretraining_l8192}

For the comparison against published HuggingFace checkpoints (Figure~\ref{fig:speed_gap_comparison_combined}, right), PatchTST-FM and Chronos-2 are pretrained on \methodname{} at a maximum context length of $8192$ so that the model configuration matches the released \texttt{ibm-research/patchtst-fm-r1} and \texttt{amazon/chronos-2} checkpoints rather than the shared $L=1024$ protocol above. 
Both models are evaluated in univariate mode (without cross-learning for Chronos-2) with context $8192$. 
For PatchTST-FM, to match the inference of PatchTST-FM-HF, no autoregressive rollout is used at inference.
The architectures are those of Tables~\ref{tab:hp_patchtstfm} and~\ref{tab:hp_chronos2}; Tables~\ref{tab:hp_patchtstfm_l8192} and~\ref{tab:hp_chronos2_l8192} list the settings that differ. 
\begin{table}[htbp]
\centering\small\setlength{\tabcolsep}{4pt}
\caption{PatchTST-FM pretraining hyperparameters at $L=8192$ (HF comparison). Architecture and optimizer as in Table~\ref{tab:hp_patchtstfm}.}
\label{tab:hp_patchtstfm_l8192}
\begin{tabular}{@{}YZ@{}}
\toprule
\textbf{Hyperparameter} & \textbf{Value} \\
\midrule
Context length & 8192 \\
Series length / horizon & 8192 / 128 \\
Training context & $\mathrm{Unif}[64, 8064]$ \\
Masking & ratio 0.4, contiguous blocks of 8 patches \\
Prediction tail mask & up to 512 steps (PatchTST-FM default) \\
Data & \methodname{} on the fly, $L=8192$ configuration \\
Batch size & 32 per GPU, 8 GPUs, $4\times$ accumulation (1024) \\
Optimizer & AdamW, lr $3\cdot 10^{-4}$, $\beta=(0.9,0.95)$, wd 0.1 \\
LR schedule & 5k warmup, cosine to $0.033\times$ peak \\
Steps & 100k \\
Gradient clipping / precision & 1.0 / fp16-mixed \\
\bottomrule
\end{tabular}
\end{table}

\begin{table}[htbp]
\centering\small\setlength{\tabcolsep}{4pt}
\caption{Chronos-2 two-stage pretraining to $L=8192$ (HF comparison). Architecture as in Table~\ref{tab:hp_chronos2}; stage 2 warm-starts from the stage-1 weights with a fresh optimizer and schedule.}
\label{tab:hp_chronos2_l8192}
\begin{tabular}{@{}>{\raggedright\arraybackslash}p{0.30\textwidth} >{\raggedright\arraybackslash}p{0.28\textwidth} >{\raggedright\arraybackslash}p{0.30\textwidth}@{}}
\toprule
\textbf{Hyperparameter} & \textbf{Stage 1} & \textbf{Stage 2} \\
\midrule
Context length & 2048 & 8192 \\
Max.\ output patches & 16 (256 steps) & 64 (1024 steps) \\
Prediction length & random & random \\
Time-encoding scale & 8192 & 8192 \\
Data & \methodname{} on the fly, $L=2048$ configuration & \methodname{} on the fly, $L=8192$ configuration \\
Min.\ context / value-drop prob. & 64 / 0.2 & 64 / 0.2 \\
Initialization & random & stage-1 final checkpoint \\
Steps & 2M & 100k \\
Optimizer & AdamW (fused), lr $10^{-4}$ & AdamW (fused), lr $10^{-4}$ \\
LR schedule & cosine, 5\% warmup & cosine, 1\% warmup \\
Batch size & 32 per GPU, 8 GPUs (256) & 32 per GPU, 8 GPUs (256) \\
\bottomrule
\end{tabular}
\end{table}
\clearpage

\section{Benchmark and Evaluation Details}
\label{sec:benchmark_details}
\paragraph{Benchmark Details.} Table~\cref{tab:mseries_datasets,tab:gifteval_datasets,tab:fevbench_datasets_1,tab:fevbench_datasets_2} give detailed dataset-level descriptions of each benchmark. 

\paragraph{Evaluation Protocol.} For task-level performance, we follow each benchmark's default metrics: sCRPS for M-Series and GiftEval and SQL for FEV-Bench. We additionally report MASE for point forecasting performance. For benchmark-level performance, we follow \cite{shchur2025fev} and aggregate task-level errors into two quantities, defined below. Throughout, a \emph{task} is a (dataset, frequency, horizon) triple; there are 13 tasks in M-Series, 97 in GiftEval, and 100 in FEV-Bench, for a total of 210.

\paragraph{Skill Score.} Let $\mathcal{T}$ be the set of tasks in a benchmark, let $e_m(\tau)$ denote the error of model $m$ on task $\tau\in\mathcal{T}$ under the benchmark's default metric, and let $e_{\mathrm{SN}}(\tau)$ denote the error of the Seasonal Na\"ive baseline on the same task and metric. The Skill Score of $m$ on the benchmark is
\begin{equation}
\label{eq:skill_score}
\mathrm{SS}(m) \;=\; 100 \times \Bigg(1 - \Big(\prod_{\tau\in\mathcal{T}} r_m(\tau)\Big)^{1/|\mathcal{T}|}\Bigg),
\qquad
r_m(\tau) \;=\; \mathrm{clip}\!\left(\frac{e_m(\tau)}{e_{\mathrm{SN}}(\tau)},\, 10^{-2},\, 10^{2}\right),
\end{equation}
i.e., one minus the geometric mean of the clipped error ratios relative to Seasonal Na\"ive, in percent. A score of $0$ matches Seasonal Na\"ive, positive values indicate improvement over it, and the geometric mean makes the aggregate invariant to the scale of individual tasks. Skill Scores are computed w.r.t.\ sCRPS for M-Series and GiftEval and w.r.t.\ SQL for FEV-Bench (Table~\ref{tab:main_result_1}), and w.r.t.\ MASE for point forecasting (Appendix~\ref{sec:additional_results}).

\paragraph{Pairwise Win Rate.} For two models $a$ and $b$ evaluated on a common task set $\mathcal{T}$, the pairwise win rate of $a$ over $b$ is the fraction of tasks on which $a$ attains the lower error, with ties counted as half a win:
\begin{equation}
\label{eq:win_rate}
\mathrm{WR}(a \succ b) \;=\; \frac{100}{|\mathcal{T}|}\sum_{\tau\in\mathcal{T}} \Big(\mathbf{1}\{e_a(\tau) < e_b(\tau)\} + \tfrac{1}{2}\,\mathbf{1}\{e_a(\tau) = e_b(\tau)\}\Big).
\end{equation}
The comparison is paired: both models are evaluated on the same task $\tau$ before the indicator is formed. The error $e(\tau)$ is the benchmark's default metric for that task, i.e., sCRPS for M-Series and GiftEval tasks and SQL for FEV-Bench tasks, matching the metrics used for the Skill Score; win rates are then pooled over all 210 tasks of the three benchmarks.

\paragraph{Confidence intervals.} All 95\% confidence intervals for win rates are percentile bootstrap intervals with $B=1{,}000$ resamples and a fixed random seed. The resampling unit is the task: in every resample, $|\mathcal{T}|$ tasks are drawn with replacement, the win rate is recomputed on the resampled tasks, and the interval is given by the $2.5$th and $97.5$th percentiles of the resulting $B$ values. Two variants appear in the paper.
\begin{itemize}
\item \emph{Single architecture} (Table~\ref{tab:pairwise_winrate_aug_baselines}): $a$ and $b$ are two pretraining priors for the same architecture, $\mathcal{T}$ is the set of 210 tasks, and \eqref{eq:win_rate} is bootstrapped directly over tasks.
\item \emph{Pooled across architectures} (Figure~\ref{fig:fig1}(b)): the win rate is pooled over all (task, architecture) pairs for the six architectures in Table~\ref{tab:main_result_1}, i.e., the sum of the indicators in \eqref{eq:win_rate} over all pairs divided by the number of pairs. The bootstrap remains task-clustered: tasks are resampled with replacement and each drawn task carries the results of all six architectures as a block, so the within-task correlation across architectures is preserved rather than treated as independent evidence.
\end{itemize}

\begin{table}[h]
\centering
\caption{Summary of M-Series forecasting datasets used in our empirical study.}
\label{tab:mseries_datasets}
\begin{tabular}{llccccc}
\toprule
& \textbf{Frequency} & \textbf{Seasonality} & \textbf{Horizon} & \textbf{Series} & \textbf{Min Length} & \textbf{Max Length} \\
\midrule
\multirow{3}{*}{M1}
    & Monthly & 12 & 18 & 617 & 48 & 150 \\
    & Quarterly & 4 & 8 & 203 & 18 & 114 \\
    & Yearly & 1 & 6 & 181 & 15 & 58 \\
\midrule
\multirow{4}{*}{M3}
    & Other & 4 & 8 & 174 & 71 & 104 \\
    & Monthly & 12 & 18 & 1,428 & 66 & 144 \\
    & Quarterly & 4 & 8 & 756 & 24 & 72 \\
    & Yearly & 1 & 6 & 645 & 20 & 47 \\
\midrule
\multirow{6}{*}{M4}
    & Hourly & 24 & 48 & 414 & 748 & 1,008 \\
    & Daily & 1 & 14 & 4,227 & 107 & 9,933 \\
    & Weekly & 1 & 13 & 359 & 93 & 2,610 \\
    & Monthly & 12 & 18 & 48,000 & 60 & 2,812 \\
    & Quarterly & 4 & 8 & 24,000 & 24 & 874 \\
    & Yearly & 1 & 6 & 23,000 & 19 & 841 \\
\midrule
\multirow{3}{*}{Tourism}
    & Monthly & 12 & 24 & 366 & 91 & 333 \\
    & Quarterly & 4 & 8 & 427 & 30 & 130 \\
    & Yearly & 1 & 4 & 518 & 11 & 47 \\
\bottomrule
\end{tabular}
\end{table}

\begin{table}[h]
\centering
\caption{Summary of GiftEval forecasting datasets used in our empirical study.}
\label{tab:gifteval_datasets}
\resizebox{\textwidth}{!}{%
\begin{tabular}{llllcccccc}
\toprule
\textbf{Dataset} & \textbf{Source} & \textbf{Domain} & \textbf{Freq.} & \textbf{\# Series} & \textbf{Avg} & \textbf{Min} & \textbf{Max} & \textbf{\# Obs} \\
\midrule
Jena Weather & Autoformer (Wu et al.\ 2021) & Nature & 10T & 1 & 52,704 & 52,704 & 52,704 & 52,704 \\
Jena Weather & Autoformer (Wu et al.\ 2021) & Nature & H & 1 & 8,784 & 8,784 & 8,784 & 8,784 \\
Jena Weather & Autoformer (Wu et al.\ 2021) & Nature & D & 1 & 366 & 366 & 366 & 366 \\
BizITObs - Application & AutoMixer (Palaskar et al.\ 2024) & Web/CloudOps & 10S & 1 & 8,834 & 8,834 & 8,834 & 8,834 \\
BizITObs - Service & AutoMixer (Palaskar et al.\ 2024) & Web/CloudOps & 10S & 21 & 8,835 & 8,835 & 8,835 & 185,535 \\
BizITObs - L2C & AutoMixer (Palaskar et al.\ 2024) & Web/CloudOps & 5T & 1 & 31,968 & 31,968 & 31,968 & 31,968 \\
BizITObs - L2C & AutoMixer (Palaskar et al.\ 2024) & Web/CloudOps & H & 1 & 2,664 & 2,664 & 2,664 & 2,664 \\
Bitbrains - Fast Storage & Grid Workloads Archive (Shen et al.\ 2015) & Web/CloudOps & 5T & 1,250 & 8,640 & 8,640 & 8,640 & 10,800,000 \\
Bitbrains - Fast Storage & Grid Workloads Archive (Shen et al.\ 2015) & Web/CloudOps & H & 1,250 & 721 & 721 & 721 & 901,250 \\
Bitbrains - rnd & Grid Workloads Archive (Shen et al.\ 2015) & Web/CloudOps & 5T & 500 & 8,640 & 8,640 & 8,640 & 4,320,000 \\
Bitbrains - rnd & Grid Workloads Archive (Shen et al.\ 2015) & Web/CloudOps & H & 500 & 720 & 720 & 720 & 360,000 \\
Restaurant & Recruit Rest.\ Comp.\ (Howard et al.\ 2017) & Sales & D & 807 & 358 & 67 & 478 & 289,303 \\
ETT1 & Informer (Zhou et al.\ 2020) & Energy & 15T & 1 & 69,680 & 69,680 & 69,680 & 69,680 \\
ETT1 & Informer (Zhou et al.\ 2020) & Energy & H & 1 & 17,420 & 17,420 & 17,420 & 17,420 \\
ETT1 & Informer (Zhou et al.\ 2020) & Energy & D & 1 & 725 & 725 & 725 & 725 \\
ETT1 & Informer (Zhou et al.\ 2020) & Energy & W-THU & 1 & 103 & 103 & 103 & 103 \\
ETT2 & Informer (Zhou et al.\ 2020) & Energy & 15T & 1 & 69,680 & 69,680 & 69,680 & 69,680 \\
ETT2 & Informer (Zhou et al.\ 2020) & Energy & H & 1 & 17,420 & 17,420 & 17,420 & 17,420 \\
ETT2 & Informer (Zhou et al.\ 2020) & Energy & D & 1 & 725 & 725 & 725 & 725 \\
ETT2 & Informer (Zhou et al.\ 2020) & Energy & W-THU & 1 & 103 & 103 & 103 & 103 \\
Loop Seattle & LibCity (Wang et al.\ 2023a) & Transport & 5T & 323 & 105,120 & 105,120 & 105,120 & 33,953,760 \\
Loop Seattle & LibCity (Wang et al.\ 2023a) & Transport & H & 323 & 8,760 & 8,760 & 8,760 & 2,829,480 \\
Loop Seattle & LibCity (Wang et al.\ 2023a) & Transport & D & 323 & 365 & 365 & 365 & 117,895 \\
SZ-Taxi & LibCity (Wang et al.\ 2023a) & Transport & 15T & 156 & 2,976 & 2,976 & 2,976 & 464,256 \\
SZ-Taxi & LibCity (Wang et al.\ 2023a) & Transport & H & 156 & 744 & 744 & 744 & 116,064 \\
M\_DENSE & LibCity (Wang et al.\ 2023a) & Transport & H & 30 & 17,520 & 17,520 & 17,520 & 525,600 \\
M\_DENSE & LibCity (Wang et al.\ 2023a) & Transport & D & 30 & 730 & 730 & 730 & 21,900 \\
Solar & LSTNet (Lai et al.\ 2017) & Energy & 10T & 137 & 52,560 & 52,560 & 52,560 & 7,200,720 \\
Solar & LSTNet (Lai et al.\ 2017) & Energy & H & 137 & 8,760 & 8,760 & 8,760 & 1,200,120 \\
Solar & LSTNet (Lai et al.\ 2017) & Energy & D & 137 & 365 & 365 & 365 & 50,005 \\
Solar & LSTNet (Lai et al.\ 2017) & Energy & W-FRI & 137 & 52 & 52 & 52 & 7,124 \\
Hierarchical Sales & Mancuso et al.\ (2020) & Sales & D & 118 & 1,825 & 1,825 & 1,825 & 215,350 \\
Hierarchical Sales & Mancuso et al.\ (2020) & Sales & W-WED & 118 & 260 & 260 & 260 & 30,680 \\
M4 Yearly & Monash (Godahewa et al.\ 2021) & Econ/Fin & A-DEC & 22,974 & 37 & 19 & 284 & 845,109 \\
M4 Quarterly & Monash (Godahewa et al.\ 2021) & Econ/Fin & Q-DEC & 24,000 & 100 & 24 & 874 & 2,406,108 \\
M4 Monthly & Monash (Godahewa et al.\ 2021) & Econ/Fin & M & 48,000 & 234 & 60 & 2,812 & 11,246,411 \\
M4 Weekly & Monash (Godahewa et al.\ 2021) & Econ/Fin & W-SUN & 359 & 1,035 & 93 & 2,610 & 371,579 \\
M4 Daily & Monash (Godahewa et al.\ 2021) & Econ/Fin & D & 4,227 & 2,371 & 107 & 9,933 & 10,023,836 \\
M4 Hourly & Monash (Godahewa et al.\ 2021) & Econ/Fin & H & 414 & 902 & 748 & 1,008 & 373,372 \\
Hospital & Monash (Godahewa et al.\ 2021) & Healthcare & M & 767 & 84 & 84 & 84 & 64,428 \\
COVID Deaths & Monash (Godahewa et al.\ 2021) & Healthcare & D & 266 & 212 & 212 & 212 & 56,392 \\
US Births & Monash (Godahewa et al.\ 2021) & Healthcare & D & 1 & 7,305 & 7,305 & 7,305 & 7,305 \\
US Births & Monash (Godahewa et al.\ 2021) & Healthcare & W-TUE & 1 & 1,043 & 1,043 & 1,043 & 1,043 \\
US Births & Monash (Godahewa et al.\ 2021) & Healthcare & M & 1 & 240 & 240 & 240 & 240 \\
Saugeen & Monash (Godahewa et al.\ 2021) & Nature & D & 1 & 23,741 & 23,741 & 23,741 & 23,741 \\
Saugeen & Monash (Godahewa et al.\ 2021) & Nature & W-THU & 1 & 3,391 & 3,391 & 3,391 & 3,391 \\
Saugeen & Monash (Godahewa et al.\ 2021) & Nature & M & 1 & 780 & 780 & 780 & 780 \\
Temperature Rain & Monash (Godahewa et al.\ 2021) & Nature & D & 32,072 & 725 & 725 & 725 & 780 \\
KDD Cup 2018 & Monash (Godahewa et al.\ 2021) & Nature & H & 270 & 10,898 & 9,504 & 10,920 & 2,942,364 \\
KDD Cup 2018 & Monash (Godahewa et al.\ 2021) & Nature & D & 270 & 455 & 396 & 455 & 122,791 \\
Car Parts & Monash (Godahewa et al.\ 2021) & Sales & M & 2,674 & 51 & 51 & 51 & 136,374 \\
Electricity & UCI ML Archive (Trindade 2015) & Energy & 15T & 370 & 140,256 & 140,256 & 140,256 & 51,894,720 \\
Electricity & UCI ML Archive (Trindade 2015) & Energy & H & 370 & 35,064 & 35,064 & 35,064 & 12,973,680 \\
Electricity & UCI ML Archive (Trindade 2015) & Energy & D & 370 & 1,461 & 1,461 & 1,461 & 540,570 \\
Electricity & UCI ML Archive (Trindade 2015) & Energy & W-FRI & 370 & 208 & 208 & 208 & 76,960 \\
\bottomrule
\end{tabular}%
}
\end{table}

\begin{table}[h]
\centering
\caption{Summary of FEV-Bench forecasting tasks used in our empirical study (Part 1 of 2). We evaluate on 100 tasks spanning univariate, multivariate, and covariate tracks.}
\label{tab:fevbench_datasets_1}
\resizebox{\textwidth}{!}{%
\begin{tabular}{lllccccccc}
\toprule
\textbf{Task} & \textbf{Domain} & \textbf{Freq.} & $H$ & $W$ & \textbf{Median len.} & \textbf{\# Series} & \textbf{\# Targets} & \textbf{\# Past cov.} & \textbf{\# Known cov.} \\
\midrule
\multicolumn{10}{l}{\textit{GIFT-Eval corpus (Aksu et al., 2024)}} \\
\midrule
BizITObs - L2C & cloud & 5T & 288 & 20 & 31,968 & 1 & 7 & 0 & 0 \\
BizITObs - L2C & cloud & H & 24 & 20 & 2,664 & 1 & 7 & 0 & 0 \\
ETT & energy & 15T & 96 & 20 & 69,680 & 2 & 7 & 0 & 0 \\
ETT & energy & H & 168 & 20 & 17,420 & 2 & 7 & 0 & 0 \\
ETT & energy & D & 28 & 20 & 724 & 2 & 7 & 0 & 0 \\
ETT & energy & W & 13 & 5 & 103 & 2 & 7 & 0 & 0 \\
Hierarchical Sales & retail & D & 28 & 10 & 1,825 & 118 & 1 & 0 & 0 \\
Hierarchical Sales & retail & W & 13 & 10 & 260 & 118 & 1 & 0 & 0 \\
Hospital & healthcare & M & 12 & 4 & 84 & 767 & 1 & 0 & 0 \\
Jena Weather & nature & 10T & 144 & 20 & 52,704 & 1 & 21 & 0 & 0 \\
Jena Weather & nature & D & 28 & 11 & 366 & 1 & 21 & 0 & 0 \\
Jena Weather & nature & H & 24 & 20 & 8,784 & 1 & 21 & 0 & 0 \\
Loop Seattle & mobility & D & 28 & 10 & 365 & 323 & 1 & 0 & 0 \\
Loop Seattle & mobility & 5T & 288 & 10 & 105,120 & 323 & 1 & 0 & 0 \\
Loop Seattle & mobility & H & 168 & 10 & 8,760 & 323 & 1 & 0 & 0 \\
M-DENSE & mobility & D & 28 & 10 & 730 & 30 & 1 & 0 & 0 \\
M-DENSE & mobility & H & 168 & 10 & 17,520 & 30 & 1 & 0 & 0 \\
SZ Taxi & mobility & 15T & 96 & 10 & 2,976 & 156 & 1 & 0 & 0 \\
SZ Taxi & mobility & H & 168 & 2 & 744 & 156 & 1 & 0 & 0 \\
Solar & energy & W & 13 & 1 & 52 & 137 & 1 & 0 & 0 \\
Solar & energy & D & 28 & 10 & 365 & 137 & 1 & 0 & 0 \\
\midrule
\multicolumn{10}{l}{\textit{Macroeconomic datasets}} \\
\midrule
Australian Tourism & econ & Q & 8 & 2 & 36 & 89 & 1 & 0 & 0 \\
FRED-MD - CEE & econ & M & 12 & 20 & 798 & 1 & 3 & 4 & 0 \\
FRED-MD - Macro & econ & M & 12 & 20 & 798 & 1 & 51 & 0 & 0 \\
FRED-QD - CEE & econ & Q & 8 & 20 & 266 & 1 & 3 & 4 & 0 \\
FRED-QD - Macro & econ & Q & 8 & 20 & 266 & 1 & 51 & 0 & 0 \\
GVAR & econ & Q & 8 & 10 & 178 & 33 & 6 & 3 & 0 \\
US Consumption & econ & M & 12 & 10 & 792 & 31 & 1 & 0 & 0 \\
US Consumption & econ & Q & 8 & 10 & 262 & 31 & 1 & 0 & 0 \\
US Consumption & econ & Y & 5 & 10 & 64 & 31 & 1 & 0 & 0 \\
World CO2 Emissions & econ & Y & 5 & 9 & 60 & 191 & 1 & 0 & 0 \\
World Life Expectancy & econ & Y & 5 & 10 & 74 & 237 & 1 & 0 & 0 \\
World Tourism & econ & Y & 5 & 2 & 21 & 178 & 1 & 0 & 0 \\
\midrule
\multicolumn{10}{l}{\textit{Energy generation and consumption}} \\
\midrule
ENTSO-e Load & energy & 15T & 96 & 20 & 175,292 & 6 & 1 & 0 & 3 \\
ENTSO-e Load & energy & 30T & 96 & 20 & 87,645 & 6 & 1 & 0 & 3 \\
ENTSO-e Load & energy & H & 168 & 20 & 43,822 & 6 & 1 & 0 & 3 \\
EPF-BE & energy & H & 24 & 20 & 52,416 & 1 & 1 & 0 & 2 \\
EPF-DE & energy & H & 24 & 20 & 52,416 & 1 & 1 & 0 & 2 \\
EPF-FR & energy & H & 24 & 20 & 52,416 & 1 & 1 & 0 & 2 \\
EPF-NP & energy & H & 24 & 20 & 52,416 & 1 & 1 & 0 & 2 \\
EPF-PJM & energy & H & 24 & 20 & 52,416 & 1 & 1 & 0 & 2 \\
ERCOT & energy & D & 28 & 20 & 6,452 & 8 & 1 & 0 & 0 \\
ERCOT & energy & H & 168 & 20 & 154,872 & 8 & 1 & 0 & 0 \\
ERCOT & energy & M & 12 & 15 & 211 & 8 & 1 & 0 & 0 \\
ERCOT & energy & W & 13 & 20 & 921 & 8 & 1 & 0 & 0 \\
GFC12 & energy & H & 168 & 10 & 39,414 & 11 & 1 & 0 & 1 \\
GFC14 & energy & H & 168 & 20 & 17,520 & 1 & 1 & 0 & 1 \\
GFC17 & energy & H & 168 & 20 & 17,544 & 8 & 1 & 0 & 1 \\
Solar with Weather & energy & 15T & 96 & 20 & 198,600 & 1 & 1 & 2 & 7 \\
Solar with Weather & energy & H & 24 & 20 & 49,648 & 1 & 1 & 2 & 7 \\
\bottomrule
\end{tabular}%
}
\end{table}

\begin{table}[h]
\centering
\caption{Summary of FEV-Bench forecasting tasks (Part 2 of 2). Continued from Table~\ref{tab:fevbench_datasets_1}.}
\label{tab:fevbench_datasets_2}
\resizebox{\textwidth}{!}{%
\begin{tabular}{lllccccccc}
\toprule
\textbf{Task} & \textbf{Domain} & \textbf{Freq.} & $H$ & $W$ & \textbf{Median len.} & \textbf{\# Series} & \textbf{\# Targets} & \textbf{\# Past cov.} & \textbf{\# Known cov.} \\
\midrule
\multicolumn{10}{l}{\textit{BOOMLET (Cohen et al., 2025)}} \\
\midrule
BOOMLET - 1062 & cloud & 5T & 288 & 20 & 16,384 & 1 & 21 & 0 & 0 \\
BOOMLET - 1209 & cloud & 5T & 288 & 20 & 16,384 & 1 & 53 & 0 & 0 \\
BOOMLET - 1225 & cloud & T & 60 & 20 & 16,384 & 1 & 49 & 0 & 0 \\
BOOMLET - 1230 & cloud & 5T & 288 & 20 & 16,384 & 1 & 23 & 0 & 0 \\
BOOMLET - 1282 & cloud & T & 60 & 20 & 16,384 & 1 & 35 & 0 & 0 \\
BOOMLET - 1487 & cloud & 5T & 288 & 20 & 16,384 & 1 & 54 & 0 & 0 \\
BOOMLET - 1631 & cloud & 30T & 96 & 20 & 10,463 & 1 & 40 & 0 & 0 \\
BOOMLET - 1676 & cloud & 30T & 96 & 20 & 10,463 & 1 & 100 & 0 & 0 \\
BOOMLET - 1855 & cloud & H & 24 & 20 & 5,231 & 1 & 52 & 0 & 0 \\
BOOMLET - 1975 & cloud & H & 24 & 20 & 5,231 & 1 & 75 & 0 & 0 \\
BOOMLET - 2187 & cloud & H & 24 & 20 & 5,231 & 1 & 100 & 0 & 0 \\
BOOMLET - 285 & cloud & T & 60 & 20 & 16,384 & 1 & 75 & 0 & 0 \\
BOOMLET - 619 & cloud & T & 60 & 20 & 16,384 & 1 & 52 & 0 & 0 \\
BOOMLET - 772 & cloud & T & 60 & 20 & 16,384 & 1 & 67 & 0 & 0 \\
BOOMLET - 963 & cloud & T & 60 & 20 & 16,384 & 1 & 28 & 0 & 0 \\
\midrule
\multicolumn{10}{l}{\textit{Retail and forecasting competitions}} \\
\midrule
Favorita Store Sales & retail & M & 12 & 2 & 54 & 1,579 & 1 & 1 & 1 \\
Favorita Store Sales & retail & W & 13 & 10 & 240 & 1,579 & 1 & 1 & 1 \\
Favorita Store Sales & retail & D & 28 & 10 & 1,688 & 1,579 & 1 & 1 & 2 \\
Favorita Transactions & retail & M & 12 & 2 & 54 & 51 & 1 & 1 & 0 \\
Favorita Transactions & retail & W & 13 & 10 & 240 & 51 & 1 & 1 & 0 \\
Favorita Transactions & retail & D & 28 & 10 & 1,688 & 51 & 1 & 1 & 1 \\
KDD Cup 2022 & energy & D & 14 & 10 & 243 & 134 & 1 & 9 & 0 \\
KDD Cup 2022 & energy & 10T & 288 & 10 & 35,279 & 134 & 1 & 9 & 0 \\
KDD Cup 2022 & energy & 30T & 96 & 10 & 11,758 & 134 & 1 & 9 & 0 \\
M5 & retail & M & 12 & 1 & 58 & 30,490 & 1 & 0 & 8 \\
M5 & retail & W & 13 & 1 & 257 & 30,490 & 1 & 0 & 8 \\
M5 & retail & D & 28 & 1 & 1,810 & 30,490 & 1 & 0 & 8 \\
Restaurant & retail & D & 28 & 8 & 296 & 817 & 1 & 0 & 0 \\
Rohlik Orders & retail & W & 8 & 5 & 170 & 7 & 1 & 9 & 4 \\
Rohlik Orders & retail & D & 61 & 5 & 1,197 & 7 & 1 & 9 & 4 \\
Rohlik Sales & retail & W & 8 & 1 & 150 & 5,243 & 1 & 1 & 13 \\
Rohlik Sales & retail & D & 14 & 1 & 1,046 & 5,390 & 1 & 1 & 13 \\
Rossmann & retail & W & 13 & 8 & 133 & 1,115 & 1 & 1 & 4 \\
Rossmann & retail & D & 48 & 10 & 942 & 1,115 & 1 & 1 & 5 \\
Walmart & retail & W & 39 & 1 & 143 & 2,936 & 1 & 0 & 10 \\
\midrule
\multicolumn{10}{l}{\textit{Other sources}} \\
\midrule
ECDC ILI & healthcare & W & 13 & 10 & 201 & 25 & 1 & 0 & 0 \\
Hermes & retail & W & 52 & 1 & 261 & 10,000 & 1 & 0 & 1 \\
Hospital Admissions & healthcare & D & 28 & 20 & 1,731 & 8 & 1 & 0 & 0 \\
Hospital Admissions & healthcare & W & 13 & 16 & 246 & 8 & 1 & 0 & 0 \\
Redset & cloud & 5T & 288 & 10 & 25,920 & 118 & 1 & 0 & 0 \\
Redset & cloud & 15T & 96 & 10 & 8,640 & 126 & 1 & 0 & 0 \\
Redset & cloud & H & 24 & 10 & 2,160 & 138 & 1 & 0 & 0 \\
UCI Air Quality & nature & H & 168 & 20 & 9,357 & 1 & 4 & 0 & 3 \\
UCI Air Quality & nature & D & 28 & 11 & 389 & 1 & 4 & 0 & 3 \\
UK COVID - Nation - Cumulative & healthcare & D & 28 & 20 & 729 & 4 & 3 & 5 & 0 \\
UK COVID - Nation - Cumulative & healthcare & W & 8 & 4 & 105 & 4 & 3 & 5 & 0 \\
UK COVID - Nation - New & healthcare & D & 28 & 20 & 729 & 4 & 3 & 5 & 0 \\
UK COVID - Nation - New & healthcare & W & 8 & 4 & 105 & 4 & 3 & 5 & 0 \\
UK COVID - UTLA - Cumulative & healthcare & W & 13 & 5 & 104 & 214 & 1 & 0 & 0 \\
UK COVID - UTLA - New & healthcare & D & 28 & 10 & 721 & 214 & 1 & 0 & 0 \\
\bottomrule
\end{tabular}%
}
\end{table}

\clearpage
\section{Additional Empirical Results}
\label{sec:additional_results}

\subsection{Probability Forecasting Performance}
Table~\ref{tab:main_result_weighted_average} reports zero-shot probabilistic forecasting performance as the weighted average sCRPS across all datasets within each benchmark, complementing the Skill Scores reported in Table~\ref{tab:main_result_1}.

\begin{table}[!ht]
\centering
\small
\setlength{\tabcolsep}{3pt}
\renewcommand{\arraystretch}{0.95}
\caption{Zero-shot Probabilistic Forecasting Performance (weighted average, sCRPS $\downarrow$). M-Series 13 tasks, GiftEval 97, FEV-Bench 100. \textbf{Bold} indicates best and \underline{underlined} indicates second best.}
\label{tab:main_result_weighted_average}
\begin{tabular}{lcccccc}
\toprule
\textbf{Generator} & N-BEATS & MQCNN & Chronos-2 & PatchTST-FM & S4D & TiRex \\
\midrule
\multicolumn{7}{l}{\emph{M-Series}} \\
ETS & 0.0978 & \underline{0.0982} & \textbf{0.0963} & 0.0968 & 0.0978 & \underline{0.0983} \\
ForecastPFN & 0.1035 & 0.1064 & 0.1084 & 0.1033 & 0.1030 & 0.1056 \\
KernelSynth & 0.1127 & 0.1095 & 0.1131 & 0.1142 & 0.1107 & 0.1143 \\
CauKer & 0.1055 & 0.1013 & 0.1094 & 0.1047 & 0.1042 & 0.1089 \\
SarSim0 & \underline{0.0970} & 0.1051 & \underline{0.0974} & \underline{0.0948} & \underline{0.0949} & \textbf{0.0972} \\
\textbf{\methodname{} (Ours)} & \textbf{0.0954} & \textbf{0.0950} & 0.0982 & \textbf{0.0921} & \textbf{0.0946} & \textbf{0.0972} \\
\midrule
\multicolumn{7}{l}{\emph{GiftEval}} \\
ETS & 0.3949 & 0.4068 & 0.3988 & 0.4055 & 0.3897 & 0.3973 \\
ForecastPFN & 0.3773 & 0.3957 & 0.3727 & 0.3843 & 0.3914 & 0.3898 \\
KernelSynth & 0.4102 & 0.4163 & 0.4262 & 0.4273 & 0.4065 & 0.4212 \\
CauKer & \underline{0.3496} & \underline{0.3485} & \underline{0.3319} & \underline{0.3343} & \underline{0.3338} & \underline{0.3337} \\
SarSim0 & 0.3782 & 0.3781 & 0.3939 & 0.3830 & 0.3743 & 0.3961 \\
\textbf{\methodname{} (Ours)} & \textbf{0.3364} & \textbf{0.3411} & \textbf{0.3232} & \textbf{0.3243} & \textbf{0.3256} & \textbf{0.3254} \\
\midrule
\multicolumn{7}{l}{\emph{FEV-Bench}} \\
ETS & 0.3155 & 0.3269 & 0.3200 & 0.3155 & 0.3124 & 0.3259 \\
ForecastPFN & 0.3047 & 0.3184 & 0.3054 & 0.3031 & 0.3065 & 0.3077 \\
KernelSynth & 0.3204 & 0.3291 & 0.3208 & 0.3145 & 0.3080 & 0.3282 \\
CauKer & \underline{0.2929} & \underline{0.3003} & \underline{0.2946} & \underline{0.2881} & \underline{0.2852} & \underline{0.2907} \\
SarSim0 & 0.2989 & 0.3084 & 0.2988 & 0.2948 & 0.2910 & 0.3042 \\
\textbf{\methodname{} (Ours)} & \textbf{0.2858} & \textbf{0.2923} & \textbf{0.2831} & \textbf{0.2805} & \textbf{0.2799} & \textbf{0.2841} \\
\bottomrule
\end{tabular}
\end{table}

\subsection{Point Forecasting Performance}
\label{sec:point_forecasting}
Besides probabilistic forecasting results in Table \ref{tab:main_result_1} and \ref{tab:main_result_weighted_average}, here we report point forecasting performance using both average skill score and weighted average w.r.t. MASE across all models and benchmarks in Table~\ref{tab:main_result_1_point_forecast_skill_score} and \ref{tab:main_result_1_point_forecast_weighted_average}, confirming that \methodname{}'s advantages extend beyond probabilistic metrics to deterministic accuracy.

\begin{table}[!ht]
\centering
\small
\setlength{\tabcolsep}{3pt}
\renewcommand{\arraystretch}{0.95}
\caption{Zero-shot Point Forecasting Performance (Skill Score $\uparrow$ w.r.t.\ MASE, relative to Seasonal Naive). M-Series 13 tasks, GiftEval 97, FEV-Bench 100. \textbf{Bold} indicates best and \underline{underlined} indicates second best.}
\label{tab:main_result_1_point_forecast_skill_score}
\begin{tabular}{lcccccc}
\toprule
\textbf{Generator} & N-BEATS & MQCNN & Chronos-2 & PatchTST-FM & S4D & TiRex \\
\midrule
\multicolumn{7}{l}{\emph{M-Series}} \\
ETS & 10.84 & 2.97 & 4.58 & 11.83 & 11.51 & 7.93 \\
ForecastPFN & 5.18 & 0.20 & $-$2.63 & 6.92 & 5.46 & 4.29 \\
KernelSynth & 2.68 & 2.59 & $-$2.33 & 0.86 & 5.89 & $-$1.63 \\
CauKer & 11.05 & \underline{8.75} & 4.41 & 10.14 & 12.76 & 8.71 \\
SarSim0 & \underline{13.42} & $-$2.55 & \textbf{14.57} & \underline{15.11} & \underline{16.38} & \underline{13.62} \\
\textbf{\methodname{} (Ours)} & \textbf{18.80} & \textbf{13.66} & \underline{13.77} & \textbf{20.69} & \textbf{20.34} & \textbf{16.69} \\
\midrule
\multicolumn{7}{l}{\emph{GiftEval}} \\
ETS & $-$21.07 & $-$24.89 & $-$9.56 & $-$8.41 & $-$4.84 & $-$23.53 \\
ForecastPFN & $-$10.08 & $-$23.99 & $-$9.14 & $-$12.64 & $-$8.35 & $-$24.88 \\
KernelSynth & 1.96 & $-$7.23 & 3.47 & 4.31 & 7.38 & $-$25.22 \\
CauKer & \underline{12.61} & \underline{5.43} & \underline{14.47} & \underline{16.15} & \underline{17.69} & \underline{11.05} \\
SarSim0 & $-$1.35 & $-$14.21 & 2.39 & 5.71 & 6.95 & $-$6.21 \\
\textbf{\methodname{} (Ours)} & \textbf{16.70} & \textbf{8.17} & \textbf{20.91} & \textbf{21.25} & \textbf{20.36} & \textbf{13.22} \\
\midrule
\multicolumn{7}{l}{\emph{FEV-Bench}} \\
ETS & 9.65 & 4.73 & 8.83 & 11.26 & 12.39 & 7.89 \\
ForecastPFN & 12.41 & 3.89 & 12.13 & 14.71 & 13.55 & 9.45 \\
KernelSynth & 12.27 & 8.75 & 9.90 & 13.80 & 16.13 & 8.17 \\
CauKer & \underline{20.93} & \underline{17.82} & \underline{19.69} & \underline{23.18} & \underline{24.88} & \underline{21.25} \\
SarSim0 & 16.33 & 7.62 & 17.87 & 17.32 & 18.83 & 15.58 \\
\textbf{\methodname{} (Ours)} & \textbf{23.93} & \textbf{20.67} & \textbf{24.31} & \textbf{27.75} & \textbf{27.54} & \textbf{24.17} \\
\bottomrule
\end{tabular}
\end{table}

\begin{table}[!ht]
\centering
\small
\setlength{\tabcolsep}{3pt}
\renewcommand{\arraystretch}{0.95}
\caption{Zero-shot Point Forecasting Performance (weighted average, MASE $\downarrow$). M-Series 13 tasks, GiftEval 97, FEV-Bench 100. \textbf{Bold} indicates best and \underline{underlined} indicates second best.}
\label{tab:main_result_1_point_forecast_weighted_average}
\begin{tabular}{lcccccc}
\toprule
\textbf{Generator} & N-BEATS & MQCNN & Chronos-2 & PatchTST-FM & S4D & TiRex \\
\midrule
\multicolumn{7}{l}{\emph{M-Series}} \\
ETS & 1.8630 & \underline{1.8605} & 1.8076 & \underline{1.7728} & 1.8251 & \textbf{1.8197} \\
ForecastPFN & 1.9522 & 2.0249 & 1.9486 & 1.8497 & 1.8906 & 2.0054 \\
KernelSynth & 2.1058 & 2.0627 & 2.0243 & 2.2023 & 2.0513 & 2.1522 \\
CauKer & 1.9810 & 1.8747 & 2.0580 & 2.0224 & 1.9591 & 2.1057 \\
SarSim0 & \underline{1.8201} & 2.0308 & \textbf{1.7923} & 1.7828 & \underline{1.7796} & 1.8797 \\
\textbf{\methodname{} (Ours)} & \textbf{1.7476} & \textbf{1.7523} & \underline{1.7957} & \textbf{1.6810} & \textbf{1.7399} & \underline{1.8373} \\
\midrule
\multicolumn{7}{l}{\emph{GiftEval}} \\
ETS & 1.9372 & 1.9675 & 1.7518 & 1.8015 & 1.6719 & 1.9984 \\
ForecastPFN & 1.6953 & 1.7951 & 1.6037 & 1.6268 & 1.6178 & 1.7963 \\
KernelSynth & 1.8095 & 1.9098 & 1.7724 & 1.9166 & 1.6961 & 3.3874 \\
CauKer & \underline{1.5263} & \underline{1.5364} & \underline{1.5134} & \underline{1.5068} & \underline{1.4709} & \underline{1.5600} \\
SarSim0 & 1.6663 & 1.8072 & 1.6242 & 1.6553 & 1.5777 & 1.7019 \\
\textbf{\methodname{} (Ours)} & \textbf{1.4377} & \textbf{1.4838} & \textbf{1.3971} & \textbf{1.3808} & \textbf{1.3922} & \textbf{1.5325} \\
\midrule
\multicolumn{7}{l}{\emph{FEV-Bench}} \\
ETS & 1.4749 & 1.5179 & 1.4928 & 1.4621 & 1.4721 & 1.5023 \\
ForecastPFN & 1.4209 & 1.5125 & 1.4004 & 1.3975 & 1.3879 & 1.4336 \\
KernelSynth & 1.4962 & 1.4886 & 1.5030 & 1.4855 & 1.4359 & 1.5276 \\
CauKer & \underline{1.3837} & \underline{1.4102} & 1.4134 & 1.3850 & \underline{1.3441} & \underline{1.3794} \\
SarSim0 & 1.3858 & 1.4665 & \underline{1.3781} & \underline{1.3841} & 1.3700 & 1.3874 \\
\textbf{\methodname{} (Ours)} & \textbf{1.3529} & \textbf{1.3661} & \textbf{1.3336} & \textbf{1.3110} & \textbf{1.3053} & \textbf{1.3430} \\
\bottomrule
\end{tabular}
\end{table}

\subsection{Performance by Frequency}
\label{sec:per_freq_results}

We break down GiftEval performance by sampling frequency to assess whether the gains of \methodname{} are concentrated at particular time scales. Table~\ref{tab:frequency_benchmark_default} reports the Skill Score of every architecture--generator combination on the ten GiftEval frequencies. \methodname{} is the best synthetic prior for all six architectures at the 10T, hourly, daily and weekly frequencies, which together account for 60 of the 97 tasks, and for five of six architectures at 5T; the largest margins over the strongest baseline occur at 10T. At the remaining frequencies the picture is mixed: the 10S, quarterly and yearly groups contain one to six tasks each, and the monthly group is dominated by SarSim0 for several architectures, so their scores are correspondingly noisy.

\begin{table}[!ht]
\centering
\small
\setlength{\tabcolsep}{3pt}
\renewcommand{\arraystretch}{0.95}
\caption{GiftEval performance by sampling frequency (Skill Score $\uparrow$ w.r.t.\ sCRPS, relative to Seasonal Naive). The number of tasks per frequency is given in parentheses; Q and A each contain a single task. \textbf{Bold} indicates best and \underline{underlined} indicates second best.}
\label{tab:frequency_benchmark_default}
\begin{tabular}{lcccccccccc}
\toprule
\textbf{Generator} & 10S & 5T & 10T & 15T & H & D & W & M & Q & A \\
 & (6) & (12) & (6) & (12) & (31) & (15) & (8) & (5) & (1) & (1) \\
\midrule
\multicolumn{11}{l}{\emph{N-BEATS}} \\
ETS & $-$125.69 & 24.32 & 25.93 & $-$54.07 & 21.99 & 50.47 & 17.39 & 21.05 & 15.23 & $-$0.76 \\
ForecastPFN & $-$85.22 & 18.48 & 17.60 & $-$13.29 & 28.60 & 48.53 & 26.31 & 17.11 & 14.75 & $-$3.67 \\
KernelSynth & 9.50 & 20.84 & 11.46 & \underline{20.28} & 38.65 & 45.16 & 22.22 & 10.73 & 7.58 & $-$17.75 \\
CauKer & \textbf{23.14} & \underline{28.85} & \underline{34.87} & 17.94 & \underline{43.16} & \underline{54.36} & 31.23 & \underline{23.45} & 13.81 & $-$10.71 \\
SarSim0 & 1.15 & 26.84 & 19.12 & $-$16.08 & 39.69 & 52.43 & \underline{31.83} & \textbf{26.69} & \underline{17.10} & \underline{1.08} \\
\textbf{\methodname{} (Ours)} & \underline{15.48} & \textbf{35.10} & \textbf{54.34} & \textbf{21.73} & \textbf{46.39} & \textbf{54.93} & \textbf{34.39} & 23.42 & \textbf{21.00} & \textbf{2.80} \\
\midrule
\multicolumn{11}{l}{\emph{MQCNN}} \\
ETS & $-$217.04 & 22.34 & 27.80 & $-$60.98 & 16.63 & 50.56 & 4.09 & \underline{20.94} & 13.11 & \underline{3.31} \\
ForecastPFN & $-$162.45 & 16.73 & 5.42 & $-$62.18 & 20.51 & 46.87 & 12.38 & 17.75 & 11.68 & $-$8.92 \\
KernelSynth & $-$49.72 & 22.42 & 13.12 & \textbf{18.49} & 36.75 & 46.80 & 19.50 & 14.44 & 10.96 & $-$16.44 \\
CauKer & \textbf{$-$16.07} & \underline{31.14} & \underline{34.76} & 13.09 & \underline{42.12} & \underline{53.42} & \underline{28.70} & \underline{20.94} & \underline{16.57} & $-$1.58 \\
SarSim0 & $-$65.90 & 27.51 & 16.35 & $-$38.39 & 35.29 & 51.45 & 25.81 & 14.53 & 13.90 & $-$14.45 \\
\textbf{\methodname{} (Ours)} & \underline{$-$30.02} & \textbf{34.18} & \textbf{38.35} & \underline{16.60} & \textbf{42.33} & \textbf{53.81} & \textbf{33.12} & \textbf{25.95} & \textbf{22.19} & \textbf{5.34} \\
\midrule
\multicolumn{11}{l}{\emph{Chronos-2}} \\
ETS & $-$47.43 & 31.27 & 27.75 & $-$33.55 & 29.52 & 49.96 & 16.93 & 17.76 & 15.06 & \textbf{8.92} \\
ForecastPFN & $-$126.94 & 24.55 & 2.88 & 2.27 & 36.76 & 45.37 & 24.40 & 16.66 & 8.09 & $-$3.01 \\
KernelSynth & 18.23 & 15.92 & 5.66 & \underline{26.11} & 42.25 & 45.70 & 19.31 & 8.32 & 5.92 & $-$5.25 \\
CauKer & \underline{24.28} & \textbf{39.08} & \underline{51.56} & 24.81 & \underline{48.16} & \underline{55.69} & 28.40 & 18.13 & 6.43 & $-$15.56 \\
SarSim0 & $-$29.64 & 20.11 & 15.58 & $-$6.46 & 43.11 & 53.89 & \underline{35.36} & \textbf{30.53} & \textbf{19.89} & $-$3.82 \\
\textbf{\methodname{} (Ours)} & \textbf{29.39} & \underline{39.03} & \textbf{52.47} & \textbf{31.87} & \textbf{52.70} & \textbf{58.02} & \textbf{37.05} & \underline{29.52} & \underline{17.85} & \underline{1.47} \\
\midrule
\multicolumn{11}{l}{\emph{PatchTST-FM}} \\
ETS & $-$70.84 & 25.90 & 29.26 & $-$50.36 & 27.30 & 52.17 & 16.06 & 21.58 & 14.57 & 5.17 \\
ForecastPFN & $-$315.50 & 8.89 & 24.81 & $-$34.94 & 36.02 & 49.29 & 26.96 & 16.41 & 12.91 & 5.01 \\
KernelSynth & 17.86 & 16.95 & 4.62 & \underline{22.77} & 41.45 & 46.62 & 18.55 & 4.26 & 7.09 & $-$14.62 \\
CauKer & 24.82 & \underline{31.37} & \underline{44.50} & 20.38 & \underline{47.20} & \underline{56.70} & 31.14 & 22.16 & 15.33 & $-$10.71 \\
SarSim0 & \textbf{36.45} & 20.93 & 15.97 & $-$21.68 & 42.50 & 53.17 & \underline{32.20} & \textbf{28.73} & \underline{17.84} & \underline{5.89} \\
\textbf{\methodname{} (Ours)} & \underline{26.63} & \textbf{35.51} & \textbf{62.04} & \textbf{23.21} & \textbf{49.07} & \textbf{57.87} & \textbf{37.20} & \underline{28.43} & \textbf{22.99} & \textbf{11.21} \\
\midrule
\multicolumn{11}{l}{\emph{S4D}} \\
ETS & $-$49.55 & 27.40 & 23.06 & $-$25.05 & 29.13 & 52.17 & 12.84 & 21.43 & 15.48 & $-$0.37 \\
ForecastPFN & $-$155.62 & 16.57 & 7.15 & $-$18.27 & 32.55 & 47.61 & 26.60 & 22.85 & 15.04 & \underline{2.64} \\
KernelSynth & 3.47 & 21.69 & 10.27 & 24.27 & 42.87 & 48.35 & 25.31 & 15.24 & 10.42 & $-$5.96 \\
CauKer & \textbf{18.90} & \underline{34.41} & \underline{41.55} & \underline{24.94} & \underline{49.15} & \underline{55.95} & 35.07 & 21.50 & 16.16 & $-$6.62 \\
SarSim0 & $-$1.70 & 27.69 & 28.97 & $-$12.07 & 39.51 & 54.40 & \underline{36.34} & \textbf{30.98} & \underline{21.96} & 1.85 \\
\textbf{\methodname{} (Ours)} & \underline{18.89} & \textbf{36.01} & \textbf{55.32} & \textbf{25.51} & \textbf{49.89} & \textbf{56.63} & \textbf{38.21} & \underline{25.63} & \textbf{22.96} & \textbf{5.45} \\
\midrule
\multicolumn{11}{l}{\emph{TiRex}} \\
ETS & $-$175.55 & 27.60 & 26.96 & $-$50.66 & 23.54 & 51.32 & 11.69 & 23.64 & 15.08 & \textbf{0.85} \\
ForecastPFN & $-$213.34 & 20.38 & $-$11.27 & $-$45.05 & 25.47 & 47.32 & 25.03 & 23.57 & 15.99 & $-$11.54 \\
KernelSynth & $-$44.68 & 21.22 & 2.10 & 13.11 & 32.08 & 44.02 & 26.22 & 7.41 & 5.52 & $-$17.61 \\
CauKer & \textbf{5.29} & \underline{37.74} & \underline{40.45} & \underline{22.84} & \underline{45.19} & \underline{55.22} & \underline{37.75} & 21.94 & 16.45 & $-$29.74 \\
SarSim0 & $-$96.91 & 20.33 & $-$4.28 & $-$30.83 & 31.92 & 52.81 & 34.81 & \underline{27.04} & \underline{21.03} & \underline{$-$6.65} \\
\textbf{\methodname{} (Ours)} & \underline{$-$24.60} & \textbf{40.59} & \textbf{47.11} & \textbf{24.20} & \textbf{49.10} & \textbf{56.29} & \textbf{40.63} & \textbf{31.56} & \textbf{23.65} & $-$7.86 \\
\bottomrule
\end{tabular}
\end{table}

\subsection{Performance by Horizon}
\label{sec:per_horizon_results}

We break down GiftEval performance by forecast horizon (short, medium, long) to assess how well \methodname{}-pretrained models extrapolate to longer prediction windows, reporting Skill Score (Table~\ref{tab:horizon_benchmark_default}) and weighted sCRPS (Table~\ref{tab:horizon_weighted}).

\begin{table}[!ht]
\centering
\small
\setlength{\tabcolsep}{3pt}
\renewcommand{\arraystretch}{0.95}
\caption{GiftEval performance by forecast horizon (Skill Score $\uparrow$ w.r.t.\ sCRPS, relative to Seasonal Naive). \textbf{Bold} indicates best and \underline{underlined} indicates second best.}
\label{tab:horizon_benchmark_default}
\begin{tabular}{lcccccc}
\toprule
\textbf{Generator} & N-BEATS & MQCNN & Chronos-2 & PatchTST-FM & S4D & TiRex \\
\midrule
\multicolumn{7}{l}{\emph{Short horizon (55 tasks)}} \\
ETS & 30.15 & 26.53 & 29.34 & 29.63 & 31.65 & 28.60 \\
ForecastPFN & 31.77 & 23.73 & 30.05 & 33.51 & 31.41 & 29.55 \\
KernelSynth & 31.55 & 30.44 & 32.39 & 31.93 & 34.75 & 29.44 \\
CauKer & \underline{40.63} & \underline{38.93} & \underline{42.79} & \underline{43.95} & \underline{44.01} & \underline{42.55} \\
SarSim0 & 36.07 & 32.44 & 37.65 & 38.54 & 39.11 & 36.57 \\
\textbf{\methodname{} (Ours)} & \textbf{42.64} & \textbf{40.65} & \textbf{46.50} & \textbf{46.93} & \textbf{46.04} & \textbf{44.99} \\
\midrule
\multicolumn{7}{l}{\emph{Medium horizon (21 tasks)}} \\
ETS & $-$7.73 & $-$17.15 & 9.87 & 3.58 & 8.22 & $-$4.74 \\
ForecastPFN & 2.73 & $-$17.03 & 8.83 & $-$2.61 & $-$0.61 & $-$13.00 \\
KernelSynth & 25.80 & 21.49 & 28.37 & 27.30 & 27.45 & 15.83 \\
CauKer & \underline{30.40} & \textbf{27.35} & \underline{39.61} & \underline{33.81} & \underline{35.94} & \underline{34.35} \\
SarSim0 & 22.78 & 12.92 & 19.88 & 24.06 & 22.49 & 3.13 \\
\textbf{\methodname{} (Ours)} & \textbf{36.55} & \underline{27.30} & \textbf{45.01} & \textbf{41.00} & \textbf{38.99} & \textbf{37.25} \\
\midrule
\multicolumn{7}{l}{\emph{Long horizon (21 tasks)}} \\
ETS & $-$9.97 & $-$17.51 & 14.59 & 5.76 & 8.19 & $-$5.70 \\
ForecastPFN & 3.36 & $-$9.86 & 16.52 & $-$18.66 & 1.09 & $-$18.01 \\
KernelSynth & 26.22 & 21.28 & 28.58 & 27.48 & 29.67 & 13.60 \\
CauKer & \underline{31.62} & \underline{26.47} & \underline{38.63} & \underline{33.74} & \underline{37.20} & \underline{33.45} \\
SarSim0 & 20.84 & 4.86 & 22.53 & 22.20 & 20.92 & $-$10.86 \\
\textbf{\methodname{} (Ours)} & \textbf{37.79} & \textbf{27.70} & \textbf{43.61} & \textbf{37.38} & \textbf{38.67} & \textbf{34.94} \\
\bottomrule
\end{tabular}
\end{table}

\begin{table}[!ht]
\centering
\small
\setlength{\tabcolsep}{3pt}
\renewcommand{\arraystretch}{0.95}
\caption{GiftEval performance by forecast horizon (weighted average, sCRPS $\downarrow$). \textbf{Bold} indicates best and \underline{underlined} indicates second best.}
\label{tab:horizon_weighted}
\begin{tabular}{lcccccc}
\toprule
\textbf{Generator} & N-BEATS & MQCNN & Chronos-2 & PatchTST-FM & S4D & TiRex \\
\midrule
\multicolumn{7}{l}{\emph{Short horizon (55 tasks)}} \\
ETS & 0.3764 & 0.3848 & 0.3890 & 0.3854 & 0.3767 & 0.3837 \\
ForecastPFN & 0.3645 & 0.3746 & 0.3689 & 0.3677 & 0.3685 & 0.3681 \\
KernelSynth & 0.4139 & 0.4200 & 0.4237 & 0.4272 & 0.4070 & 0.4223 \\
CauKer & \underline{0.3487} & \underline{0.3480} & \underline{0.3390} & \underline{0.3341} & \underline{0.3350} & \underline{0.3372} \\
SarSim0 & 0.3698 & 0.3661 & 0.3730 & 0.3645 & 0.3624 & 0.3621 \\
\textbf{\methodname{} (Ours)} & \textbf{0.3392} & \textbf{0.3403} & \textbf{0.3287} & \textbf{0.3261} & \textbf{0.3268} & \textbf{0.3294} \\
\midrule
\multicolumn{7}{l}{\emph{Medium horizon (21 tasks)}} \\
ETS & 0.4897 & 0.5326 & 0.4353 & 0.4895 & 0.4391 & 0.4691 \\
ForecastPFN & 0.4261 & 0.4944 & 0.3798 & 0.3941 & 0.4577 & 0.5080 \\
KernelSynth & 0.3766 & 0.3862 & 0.4053 & 0.3881 & 0.3890 & 0.3955 \\
CauKer & \underline{0.3433} & \underline{0.3326} & \underline{0.2747} & \underline{0.3150} & \underline{0.3142} & \underline{0.3003} \\
SarSim0 & 0.4105 & 0.4233 & 0.4666 & 0.4576 & 0.4166 & 0.5188 \\
\textbf{\methodname{} (Ours)} & \textbf{0.3054} & \textbf{0.3290} & \textbf{0.2740} & \textbf{0.2919} & \textbf{0.2978} & \textbf{0.2858} \\
\midrule
\multicolumn{7}{l}{\emph{Long horizon (21 tasks)}} \\
ETS & 0.5299 & 0.5519 & 0.4868 & 0.5726 & 0.5039 & 0.4939 \\
ForecastPFN & 0.4904 & 0.5603 & 0.4144 & 0.5905 & 0.6153 & 0.5396 \\
KernelSynth & 0.3999 & 0.4013 & 0.4817 & 0.4742 & 0.4196 & 0.4355 \\
CauKer & \underline{0.3681} & \underline{0.3726} & \textbf{0.3052} & \underline{0.3588} & \textbf{0.3399} & \underline{0.3257} \\
SarSim0 & 0.4519 & 0.4844 & 0.5836 & 0.5401 & 0.4822 & 0.7021 \\
\textbf{\methodname{} (Ours)} & \textbf{0.3354} & \textbf{0.3642} & \underline{0.3062} & \textbf{0.3380} & \underline{0.3415} & \textbf{0.3177} \\
\bottomrule
\end{tabular}
\end{table}

\subsection{Performance by Task Type}
\label{sec:per_task_type_results}

We stratify FEV-Bench results by task type (univariate, multivariate, covariate) to examine whether \methodname{}'s univariate generation translates to gains on multivariate and covariate forecasting tasks, reporting Skill Score (Table~\ref{tab:task_type_benchmark_default}) and weighted sCRPS (Table~\ref{tab:task_type_weighted}).

\begin{table}[!ht]
\centering
\small
\setlength{\tabcolsep}{3pt}
\renewcommand{\arraystretch}{0.95}
\caption{FEV-Bench performance by task type (Skill Score $\uparrow$ w.r.t.\ SQL, relative to Seasonal Naive). \textbf{Bold} indicates best and \underline{underlined} indicates second best.}
\label{tab:task_type_benchmark_default}
\begin{tabular}{lcccccc}
\toprule
\textbf{Generator} & N-BEATS & MQCNN & Chronos-2 & PatchTST-FM & S4D & TiRex \\
\midrule
\multicolumn{7}{l}{\emph{Univariate (32 tasks)}} \\
ETS & 18.98 & 13.96 & 16.95 & 18.65 & 19.86 & 15.77 \\
ForecastPFN & 19.17 & 9.72 & 20.96 & 23.44 & 22.75 & 17.95 \\
KernelSynth & 19.31 & 14.76 & 18.13 & 20.21 & 23.46 & 18.71 \\
CauKer & \underline{26.11} & \underline{23.76} & \underline{26.07} & \underline{26.88} & \underline{29.87} & \underline{27.35} \\
SarSim0 & 23.01 & 13.22 & 24.48 & 23.48 & 23.74 & 24.15 \\
\textbf{\methodname{} (Ours)} & \textbf{28.03} & \textbf{25.49} & \textbf{30.30} & \textbf{31.29} & \textbf{31.71} & \textbf{29.90} \\
\midrule
\multicolumn{7}{l}{\emph{Multivariate (26 tasks)}} \\
ETS & 37.26 & 35.28 & 39.12 & 39.13 & 39.32 & 36.30 \\
ForecastPFN & 39.42 & 36.03 & 41.53 & 42.73 & 41.25 & 39.50 \\
KernelSynth & 34.90 & 33.39 & 35.44 & 39.63 & 41.93 & 29.30 \\
CauKer & \underline{47.09} & \underline{45.45} & \underline{50.17} & \underline{50.67} & \underline{50.74} & \underline{47.99} \\
SarSim0 & 42.66 & 38.33 & 45.98 & 46.19 & 45.58 & 41.02 \\
\textbf{\methodname{} (Ours)} & \textbf{50.11} & \textbf{47.56} & \textbf{52.44} & \textbf{53.06} & \textbf{52.37} & \textbf{51.23} \\
\midrule
\multicolumn{7}{l}{\emph{Covariate (42 tasks)}} \\
ETS & 19.44 & 14.54 & 17.97 & 20.19 & 21.31 & 17.93 \\
ForecastPFN & 22.41 & 14.42 & 20.53 & 22.86 & 22.39 & 20.49 \\
KernelSynth & 24.63 & 22.56 & 22.84 & 26.96 & 27.90 & 20.94 \\
CauKer & \underline{31.26} & \underline{28.05} & \underline{27.39} & \underline{33.55} & \underline{34.90} & \underline{31.40} \\
SarSim0 & 25.38 & 19.20 & 26.96 & 26.48 & 28.95 & 24.93 \\
\textbf{\methodname{} (Ours)} & \textbf{33.16} & \textbf{30.81} & \textbf{32.21} & \textbf{36.99} & \textbf{37.17} & \textbf{33.06} \\
\bottomrule
\end{tabular}
\end{table}

\begin{table}[!ht]
\centering
\small
\setlength{\tabcolsep}{3pt}
\renewcommand{\arraystretch}{0.95}
\caption{FEV-Bench performance by task type (weighted average, sCRPS $\downarrow$). \textbf{Bold} indicates best and \underline{underlined} indicates second best.}
\label{tab:task_type_weighted}
\begin{tabular}{lcccccc}
\toprule
\textbf{Generator} & N-BEATS & MQCNN & Chronos-2 & PatchTST-FM & S4D & TiRex \\
\midrule
\multicolumn{7}{l}{\emph{Univariate (32 tasks)}} \\
ETS & 0.2079 & 0.2161 & 0.2107 & 0.2088 & 0.2048 & 0.2125 \\
ForecastPFN & 0.2022 & 0.2127 & 0.1972 & 0.1972 & 0.1936 & 0.1994 \\
KernelSynth & 0.2155 & 0.2268 & 0.2184 & 0.2099 & 0.2020 & 0.2209 \\
CauKer & \underline{0.1904} & \underline{0.1935} & \underline{0.1894} & \underline{0.1868} & \textbf{0.1801} & \underline{0.1868} \\
SarSim0 & 0.1975 & 0.2047 & 0.1961 & 0.1941 & 0.1896 & 0.2061 \\
\textbf{\methodname{} (Ours)} & \textbf{0.1861} & \textbf{0.1891} & \textbf{0.1827} & \textbf{0.1831} & \underline{0.1807} & \textbf{0.1866} \\
\midrule
\multicolumn{7}{l}{\emph{Multivariate (26 tasks)}} \\
ETS & 0.4718 & 0.4930 & 0.4568 & 0.4557 & 0.4513 & 0.4839 \\
ForecastPFN & 0.4402 & 0.4889 & 0.4485 & 0.4230 & 0.4867 & 0.4483 \\
KernelSynth & 0.4701 & 0.5080 & 0.4849 & 0.4429 & 0.4233 & 0.5134 \\
CauKer & \underline{0.3834} & \underline{0.4015} & \underline{0.3457} & \underline{0.3491} & \underline{0.3533} & \underline{0.3747} \\
SarSim0 & 0.4316 & 0.4789 & 0.4008 & 0.3874 & 0.3951 & 0.4405 \\
\textbf{\methodname{} (Ours)} & \textbf{0.3610} & \textbf{0.3913} & \textbf{0.3366} & \textbf{0.3319} & \textbf{0.3412} & \textbf{0.3461} \\
\midrule
\multicolumn{7}{l}{\emph{Covariate (42 tasks)}} \\
ETS & 0.3211 & 0.3321 & 0.3283 & 0.3228 & 0.3201 & 0.3326 \\
ForecastPFN & 0.3117 & 0.3218 & 0.3127 & 0.3127 & 0.3105 & 0.3153 \\
KernelSynth & 0.3262 & 0.3309 & 0.3244 & 0.3227 & 0.3182 & 0.3303 \\
CauKer & \underline{0.3052} & 0.3122 & 0.3122 & \underline{0.3036} & \underline{0.3007} & \underline{0.3040} \\
SarSim0 & 0.3059 & \underline{0.3114} & \underline{0.3097} & 0.3064 & 0.3015 & 0.3100 \\
\textbf{\methodname{} (Ours)} & \textbf{0.2992} & \textbf{0.3038} & \textbf{0.2993} & \textbf{0.2963} & \textbf{0.2949} & \textbf{0.2987} \\
\bottomrule
\end{tabular}
\end{table}
\clearpage

\subsection{Comparison of SPECTOR with baseline generators with augmentation}
\label{sec:comparison_generator_with_aug}
Table~\ref{tab:ablation_generator_augmentation} compares performance of \methodname{} with performance of all baseline generators in composition with \methodname{} augmentation.
\begin{table}
\centering
\caption{Comparison of SPECTOR and baseline generators using SPECTOR Augmentation pipeline. Pairwise win rate over 210 tasks in 3 benchmarks with 95\% CI.}
\label{tab:pairwise_winrate_aug_baselines}
\begin{tabular}{lccc}
\toprule
\textbf{Comparison} & $N$ & \textbf{Win rate (\%)} & \textbf{95\% CI} \\
\midrule
\methodname{} vs KernelSynth + Aug. & 210 & 70.0 & [63.8, 75.7] \\
\methodname{} vs CauKer + Aug. & 210 & 71.9 & [65.7, 78.1] \\
\bottomrule
\end{tabular}%

\end{table}
\begin{table}[h]
\centering
\small
\setlength{\tabcolsep}{4pt}
\caption{Comparison of \methodname{} and baseline generators using the same augmentation pipeline. \textbf{Bold} indicates best and \underline{underlined} indicates second best.}
\label{tab:ablation_generator_augmentation}
\begin{tabular}{lccc}
\toprule
\textbf{Generator} & \textbf{M-Series} & \textbf{GiftEval} & \textbf{FEV-Bench} \\
\midrule
ETS & 13.85 & 30.42 & 31.46 \\
ForecastPFN & 18.08 & 32.46 & 32.93 \\
KernelSynth & 16.12 & \underline{41.97} & \underline{38.08} \\
CauKer & \underline{19.07} & 41.83 & 37.75 \\
SarSim0 & 17.87 & 36.93 & 35.77 \\
\midrule
\textbf{\methodname{} (Ours)} & \textbf{20.96} & \textbf{43.72} & \textbf{39.99} \\
\bottomrule
\end{tabular}
\end{table}

\subsection{Mixture Ablation}
\label{sec:mixture_ablation}
\begin{figure}[h]
\centering
\includegraphics[width=0.75\textwidth]{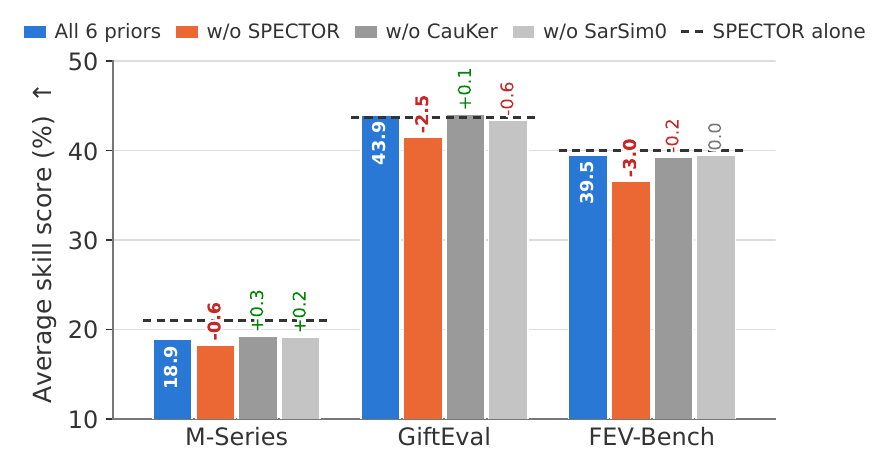}
\caption{\textbf{Mixture ablation.} Leave-one-out ablation of the 6-prior mixture for PatchTST-FM (Skill Score $\%$) on M-Series, GiftEval, and FEV-Bench. Removing \methodname{} costs far more than removing any other prior, and the full mixture does not outperform standalone \methodname{}.}
\label{fig:mixture_ablation}
\end{figure}

Figure~\ref{fig:mixture_ablation} reports the leave-one-out mixture ablation discussed in Section~\ref{sec:experiments}. PatchTST-FM is trained on a uniform mixture of all six synthetic generators (ETS, ForecastPFN, SarSim0, KernelSynth, CauKer, and \methodname{}), drawing each batch from one uniformly selected prior, and we then remove each of the three strongest standalone generators in turn. The full mixture does not improve over standalone \methodname{} on M-Series or FEV-Bench and only marginally on GiftEval, and removing \methodname{} causes by far the largest degradation among the leave-one-out variants.

\subsection{Impact of Number of Spectral Features}
\label{sec:m_features_ablation}
\begin{figure}[h]
\centering
\begin{minipage}[c]{0.40\textwidth}
\centering
\includegraphics[width=\linewidth]{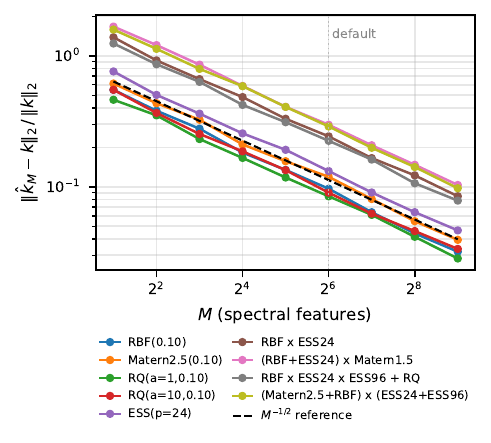}
\end{minipage}\hfill
\begin{minipage}[c]{0.58\textwidth}
\centering
\small
\setlength{\tabcolsep}{4pt}
\begin{tabular}{c ccc}
\toprule
$M$ & \textbf{M-Series} & \textbf{GiftEval} & \textbf{FEV-Bench} \\
\midrule
16  & 20.71 & 43.22 & 39.46 \\
32  & \textbf{21.44} & \textbf{44.10} & 39.68 \\
\rowcolor{gray!20}
64  & 20.96 & 43.72 & 39.99 \\
128 & 21.13 & 43.92 & \textbf{40.08} \\
256 & 20.89 & 43.77 & 40.00 \\
\bottomrule
\end{tabular}
\captionof{table}{Zero-shot skill score (\%, $\uparrow$) of PatchTST-FM pretrained on \methodname{} with different numbers of spectral features $M$ (all other settings as in the shaded row of Table~\ref{tab:ablations_combined}; $M=64$ is the default used for all main results ~\ref{tab:main_result_1}).}
\label{tab:m_features_zs}
\end{minipage}
\caption{\textbf{Effect of the number of spectral features $M$.} Relative $L_2$ error of the induced kernel $\hat k_M$ against the analytical composite kernel $k$ on lags $\tau<T/4$ ($T=1024$, mean over 200 draws) for nine stationary leaves and composites of the \methodname{} bank; the dashed line is the $M^{-1/2}$ Monte Carlo rate and the dotted line marks the default $M=64$. The per-draw fluctuation at $M=64$ is $5$--$15\%$, while the covariance is exact in expectation at every $M$.}
\label{fig:m_features_induced_kernel}
\end{figure}

The only approximation in the \methodname{} pipeline enters through the number of spectral features $M$ in Corollary~\ref{cor:sampler}. Theorem~\ref{thm:compilation} draws every frequency $\omega_m$ exactly from the composite spectral law, and the time-domain realization $f_M(t)=\sqrt{2k(0)/M}\sum_{m=1}^{M}\cos(\omega_m t+b_m)$ then represents that law by $M$ sampled frequencies. Each realization is a random finite-rank kernel draw: the kernel it induces, $\hat k_M(\tau)=\tfrac{k(0)}{M}\sum_m\cos(\omega_m\tau)$, is unbiased for the target $k(\tau)$ for every finite $M$ (Corollary~\ref{cor:sampler}(i)), while its Monte Carlo fluctuation and the deviation of the finite-dimensional laws from the Gaussian limit shrink with $M$ (Corollary~\ref{cor:sampler}(ii)--(iii)). Generation cost grows linearly in $M$ (Corollary~\ref{cor:sampler}(iv)), so $M$ trades fidelity to the exact GP prior against throughput. All experiments in the main text use $M=64$. Figure~\ref{fig:m_features_induced_kernel} measures the approximation directly and Table~\ref{tab:m_features_zs} its downstream effect. Zero-shot skill is remarkably insensitive to $M$: across a $16\times$ range ($M=16$ to $256$) the scores vary by at most $0.9$~pp on any benchmark, with no monotone trend, so the default $M=64$ sits comfortably on the plateau while keeping generation cost low.

\subsection{Ablation Studies}

\begin{table}[h]
\centering
\setlength{\tabcolsep}{3.5pt}
\newcommand{\yes}{\checkmark}
\newcommand{\no}{$\times$}
\caption{Ablations of different components in the full \methodname{} pipeline, including sampling, kernel bank, and augmentation. All ablations use PatchTST-FM and report skill score \% $\uparrow$). ``10M'' denotes a fixed offline corpus of 10 million series; ``OTF'' denotes on-the-fly generation during training.}
\label{tab:ablations_combined}
\begin{tabular}{llcccc c ccc ccc}
\toprule
\multicolumn{5}{c}{\textbf{Method}} & \textbf{M-Series} & \multicolumn{3}{c}{\textbf{GiftEval}} & \multicolumn{3}{c}{\textbf{FEV-Bench}} \\
\cmidrule(lr){1-5} \cmidrule(lr){7-9} \cmidrule(lr){10-12}
\shortstack{Data\\Budget} & Sampling & \shortstack{Aug.} & \shortstack{Exp.\\Bank} & $L$ & (13) & \shortstack{Short\\(55)} & \shortstack{Medium\\(21)} & \shortstack{Long\\(21)} & \shortstack{Univariate\\(32)} & \shortstack{Multivariate\\(26)} & \shortstack{Covariate\\(42)} \\
\midrule
10M & Cholesky    & \no  & \no  & 1024 &  1.94 & 31.93 & 27.30 & 27.48 & 20.21 & 39.63 & 26.96 \\
10M & \methodname{} & \no  & \no  & 1024 &  4.43 & 38.99 & 32.16 & 32.43 & 24.91 & 47.75 & 28.26 \\
\midrule
OTF & \methodname{} & \no  & \no  & 1024 &  2.31 & 39.23 & 31.62 & 33.11 & 24.05 & 47.50 & 28.50 \\
OTF & \methodname{} & \no  & \yes & 1024 & 20.63 & 43.51 & 30.69 & 27.31 & 29.90 & 49.19 & 35.32 \\
\addlinespace[2pt]
OTF & \methodname{} & \yes & \no  & 1024 & 14.76 & 45.38 & 39.81 & 36.69 & 28.46 & 52.01 & 34.87 \\
\rowcolor{gray!20}
OTF & \methodname{} & \yes & \yes & 1024 & \textbf{20.96} & 46.93 & 41.00 & 37.38 & 31.29 & 53.06 & 36.99 \\
\midrule
OTF & \methodname{} & \yes & \yes & 2048 & 20.53 & 48.43 & 42.63 & 38.95 & 31.62 & 54.52 & 38.03 \\
OTF & \methodname{} & \yes & \yes & 4096 & 20.75 & 48.40 & 43.27 & 40.85 & 31.89 & 54.93 & 38.53 \\
OTF & \methodname{} & \yes & \yes & 8192 & 19.92 & \textbf{48.76} & \textbf{52.20} & \textbf{52.61} & \textbf{33.12} & \textbf{56.56} & \textbf{38.95} \\
\bottomrule
\end{tabular}
\end{table}

\subsection{Adaptation of \methodname{} to multivariate and covariate forecasting}
\label{sec:multivariate}
Though our study is scoped to univariate forecasting, here we present preliminary results on extending \methodname{} to multivariate and covariate forecasting.

Table~\ref{tab:chronos2_multivariate_adaptation} demonstrates that SPECTOR can directly support pretraining for multivariate and covariate-aware forecasting using Chronos-2 and FEV-Bench. SPECTOR’s existing SCM augmentation generates groups of correlated series. We used these groups to construct multivariate and covariate-aware training examples using default settings of Chronos-2 training pipeline (50\% of series are used as univariate inputs, 25\% as multivariate and 25\% as covariate). We then compared two pretraining settings under the same inference protocol. Mixed covariate/multivariate aware pretraining improves aggregate skill in all three task groups. The largest gain was on covariate-aware tasks (+5.33 points), with a smaller gain on multivariate tasks (+0.56 points). These preliminary results demonstrate a direct path from SPECTOR’s existing generator to multivariate pretraining.

\begin{table}[!ht]
\centering
\small
\setlength{\tabcolsep}{3pt}
\caption{Comparison of Chronos2 pretraining performance with SPECTOR univariate and multivariate/covariate adaptation. FEV-Bench SQL Skill Score (\%, $\uparrow$).}
\label{tab:chronos2_multivariate_adaptation}
\begin{tabular}{@{}>{\raggedright\arraybackslash}p{0.27\linewidth}>{\raggedright\arraybackslash}p{0.27\linewidth}ccc@{}}
\toprule
\textbf{Training} & \textbf{Inference} & \shortstack{\textbf{univariate}\\\textbf{(32)}} & \shortstack{\textbf{multivariate}\\\textbf{(26)}} & \shortstack{\textbf{covariate}\\\textbf{(42)}} \\
\midrule
SPECTOR 100\% univariate & multivariate + covariate & 33.66 & 55.46 & 38.40 \\
SPECTOR 50\% univariate + 25\% multivariate + 25\% covariate & multivariate + covariate & 35.53 (+1.87) & 56.02 (+0.56) & 43.73 (+5.33) \\
\bottomrule
\end{tabular}
\par\smallskip
\end{table}
\clearpage

\subsection{Sensitivity to Kernel Weights and Augmentation Probabilities}
\label{app:sensitivity}

We trained PatchTST-FM with the default prior and four variants,
following the training procedure in Appendix~\ref{sec:pretraining_l1024}.
B1 and B2 flatten or sharpen the sampling weights,
$p_k^{(\alpha)} \propto w_k^\alpha$, with $\alpha=0.5$ and $1.5$,
respectively. B3 reduces the SCM probability from 1.0 to 0.5, while B4
reduces the value-transform probability from 0.5 to 0.25.
Table~\ref{tab:sensitivity_weights_aug_compact} reports the results.

All four variants remain above the best augmented baseline in
Table~\ref{tab:ablation_generator_augmentation} on each benchmark.
Relative to the published default, the largest absolute changes in aggregate
skill are 1.71 percentage points on M-Series, 1.21 on GIFT-Eval and 0.55
on FEV-Bench. Each of the four variants improves aggregate skill on at least one
benchmark and lowers it on another. These results suggest
that the default settings are robust to the changes in kernel
weights and augmentation probabilities tested here.

\begin{table}[h]
\centering
\small
\setlength{\tabcolsep}{4pt}
\caption{Sensitivity of \methodname{} to sampling weights and
augmentation probabilities, compared with CauKer, the strongest baseline
generator (PatchTST-FM, skill \%, higher is better).}
\label{tab:sensitivity_weights_aug_compact}
\begin{tabular}{@{}lccc@{}}
\toprule
\textbf{Configuration} & \textbf{M-Series} & \textbf{GIFT-Eval} & \textbf{FEV-Bench} \\
\midrule
\methodname{} (default) & 20.96 & 43.72 & 39.99 \\
CauKer (Table~\ref{tab:main_result_1}) & 13.23 & 39.76 & 36.59 \\
CauKer + aug.\ (Table~\ref{tab:ablation_generator_augmentation}) & 19.07 & 41.83 & 37.75 \\
\midrule
B1: base weights, $\alpha=0.5$ & 22.67 & 42.51 & 39.44 \\
B2: base weights, $\alpha=1.5$ & 19.55 & 44.18 & 40.08 \\
B3: SCM $p=0.5$ & 21.39 & 42.91 & 39.70 \\
B4: value transforms $p=0.25$ & 21.59 & 43.77 & 39.73 \\
\bottomrule
\end{tabular}
\end{table}

\section{Comparison of Covariance-based Sampling and \methodname{} Sampling}
\label{sec:sampling_analysis}

In this section, we discuss both theoretical and empirical analysis of the difference between Cholesky sampling and SPECTOR. 

\textbf{Theoretical analysis.}
Cholesky sampling and \methodname{} produce paths with the same covariance, and therefore the same \emph{expected} power at every frequency (Prop.~\ref{cor:sampler}(i)). They differ in which frequencies appear in an \emph{individual} path. On a regular grid a stationary kernel gives a symmetrical Toeplitz matrix.
When this matrix is circulant, the Fourier vectors are its eigenvectors and its eigenvalues are given by the spectral measure of the kernel.
An exact Cholesky path then contains every Fourier mode of the
kernel, whereas a \methodname{} path with $M$ frequencies contains at most $M$ of them, each with a
probability determined by the share of the variance that the mode carries.
For a general stationary kernel the covariance matrix is only approximately diagonalized by the Fourier basis, and we quantify the approximation.

Let $k$ be a stationary kernel with spectral density $S$, so that
$k(\tau)=\int e^{\mathrm{i}\omega\tau}S(\omega)\,d\omega$, and assume $\sum_{n\in\mathbb Z}|k(n)|<\infty$.
Because $e^{\mathrm{i}\omega r}$ is $2\pi$-periodic in $\omega$ for integer $r$, frequencies outside
$[-\pi,\pi]$ alias onto the grid, and the relevant density is the folded density
$\tilde S(\theta)=\sum_{n\in\mathbb Z}S(\theta+2\pi n)=\frac{1}{2\pi}\sum_{n\in\mathbb Z}k(n)e^{-\mathrm{i}n\theta}$,
which is continuous under the summability assumption.

Let $\theta_{j} = 2 \pi \frac{j}{T}$ and denote the Fourier orthonormal basis as 
\begin{equation*}
    \begin{split}
      \bm{u}_{l} \in \mathbb{C}^{T}, \qquad 
      u_{l,j} = \frac{1}{\sqrt{T}} e^{\mathrm{i} \theta_{j} l} \qquad
      l = 0, \dots, T-1
      .
    \end{split}
\end{equation*}

Moreover, denote the Fej\'er kernel as
\begin{equation*}
    \begin{split}
      \Gamma\left(\nu\right) = \frac{1}{T} \left|\sum_{t=0}^{T-1} e^{\mathrm{i} \nu t}\right|^{2} = \frac{1}{T} \frac{\sin^{2}\left(T \nu /2\right)}{\sin^{2}\left(\nu / 2\right)}.
    \end{split}
\end{equation*}
We use it to show that, as $T\to\infty$, the variance of $\bm K$ along each Fourier vector approaches the folded spectral density.

\begin{proposition}[Fourier quadratic forms of a stationary kernel matrix]
  Let $\bm{K} \in \mathbb{R}^{T \times T}$ be the kernel matrix derived for the stationary kernel $k$. Then,
  \begin{equation*}
      \begin{split}
        \rho_{j} = \bm{u}_{j}^{*} \bm{K} \bm{u}_{j} = \int_{}^{} \Gamma\left(\omega - \theta_{j}\right) S\left(\omega\right) d \omega
        \quad \text{and} \quad
        \max_{j} \left|\rho_{j} - 2 \pi \tilde{S}\left(\theta_{j}\right)\right| \to 0 \text{ as } T \to \infty
      \end{split}
  \end{equation*}
  where $\tilde{S}\left(\theta\right) = \sum_{n \in \mathbb{Z}}^{} S\left(\theta + 2 \pi n\right)$ is the folded density of $S$ and we assume that it is continuous.
\end{proposition}

\begin{proof}
  Since $K_{r,l} = k\left(r - l\right) = \int_{}^{} e^{\mathrm{i} \omega (r - l)} S\left(\omega \right) d \omega$ we have that
  \begin{equation*}
      \begin{split}
        \bm{u}_{j}^{*} \bm{K} \bm{u}_{j}
        &=  \int_{}^{} \frac{1}{T} \sum_{r,l}^{} e^{\mathrm{i} (\omega - \theta_{j}) r
        r} e^{-\mathrm{i} (\omega - \theta_{j})l} S\left(\omega\right) d \omega
        \\
        &= \int_{}^{} \frac{1}{T} \left| \sum_{r}^{} e^{\mathrm{i} (\omega - \theta_{j})r} \right|^{2} S\left(\omega\right) d \omega
        = \int_{}^{} \Gamma\left(\omega - \theta_{j}\right) S\left(\omega\right) d \omega.
      \end{split}
  \end{equation*}
  Now, since $\Gamma$ is a periodic function then
  \begin{equation*}
      \begin{split}
        \rho_{j} = \int_{-\pi}^{\pi} \Gamma\left(\omega - \theta_{j}\right) \tilde{S}\left(\omega\right) d \omega
        = 2 \pi \mu[\tilde{S}]\left(\theta_{j}\right)
      \end{split}
  \end{equation*}
  where $\mu$ is the Fej\'er mean operator applied to the folded spectral density $\tilde{S}$.
  Fej\'er's theorem states that $\mu[\tilde{S}]\left(\theta_{j}\right) \to \tilde{S}\left(\theta_{j}\right)$ uniformly.
\end{proof}

In other words, the variance of $\bm{K}$ along the $j$-th Fourier vector averaged over a window of order $1/T$ around $\theta_{j}$ converges to the spectral density $2 \pi \tilde{S}\left(\theta_{j}\right)$. Moreover, $\bm K$ is asymptotically equivalent to the circulant matrix $\bm C=\sum_j \rho_j \bm u_j \bm u_j^{*}$, whose eigenvectors are exactly the Fourier vectors \citep{gray2006toeplitz,grenander2013toeplitz}. A Cholesky path $\bm y=\bm K^{1/2}\bm\epsilon$, $\bm\epsilon\sim\mathcal N(0,\bm I)$, is therefore asymptotically equivalent in law to $\sum_j \rho_j^{1/2}\bm u_j\epsilon_j$, with conjugate pairs $(j,T-j)$ combined into real cosine and sine modes. Its coefficient on every mode with $\rho_j>0$ is nonzero with probability one, so a Cholesky path contains every frequency at which the kernel has spectral mass, however small.
In contrast, a \methodname{} path is
\begin{equation*}
    \begin{split}
      y_{t} = \sqrt{\frac{2 k\left(0\right)}{M}} \sum_{m=1}^{M} \cos\left(\omega_{m} t + b_{m}\right),
      \qquad \omega_{m} \sim \frac{S}{k\left(0\right)},
      \qquad b_{m} \sim \mathrm{Unif}\left[0, 2 \pi\right],
    \end{split}
\end{equation*}
a sum of $M$ sinusoids, and therefore contains at most $M$ frequencies.
Frequency $\theta_{j}$ is represented in the path only if at least one of the $M$ draws falls in the band
of width $2 \pi / T$ around $\pm \theta_{j}$.
A single draw does so with probability
\begin{equation*}
    \begin{split}
      q_{j} \approx \frac{2 \pi}{T} \cdot \frac{2 \tilde{S}\left(\theta_{j}\right)}{k\left(0\right)}
      \approx \frac{2 \rho_{j}}{T k\left(0\right)},
    \end{split}
\end{equation*}
which is the share of the total variance $\operatorname{tr} \bm{K} = T k\left(0\right)$ carried by that frequency, so the frequency is represented with probability $1 - \left(1 - q_{j}\right)^{M} \leq M q_{j}$. Frequencies that carry a large share of the variance are therefore present in almost every \methodname{} path, whereas frequencies that carry a small share, which for a decaying spectral density are the high frequencies, are present in few of them. As $M$ increases this probability increases for every frequency and tends to one, so a growing proportion of paths contains the high-frequency components, and the Cholesky behaviour is recovered in the limit.
\begin{remark}[Discrete spectra]
Periodic kernels such as ExpSineSquared and PeriodicWaveform have discrete spectral measures
$\sum_n c_n\,\delta_{\pm\omega_n}$ with $\sum_n c_n = k(0)$, to which the density-based argument does
not apply directly. The conclusion is then immediate: a Cholesky path contains every harmonic with
$c_n>0$, whereas a \methodname{} path contains harmonic $n$ only if one of its $M$ draws selects it,
which happens with probability $1-(1-c_n/k(0))^{M}$. Harmonics carrying a small share of the
variance therefore appear in few \methodname{} paths.
\end{remark}

\begin{figure}[t]
    \centering
    \includegraphics[width=1\linewidth]{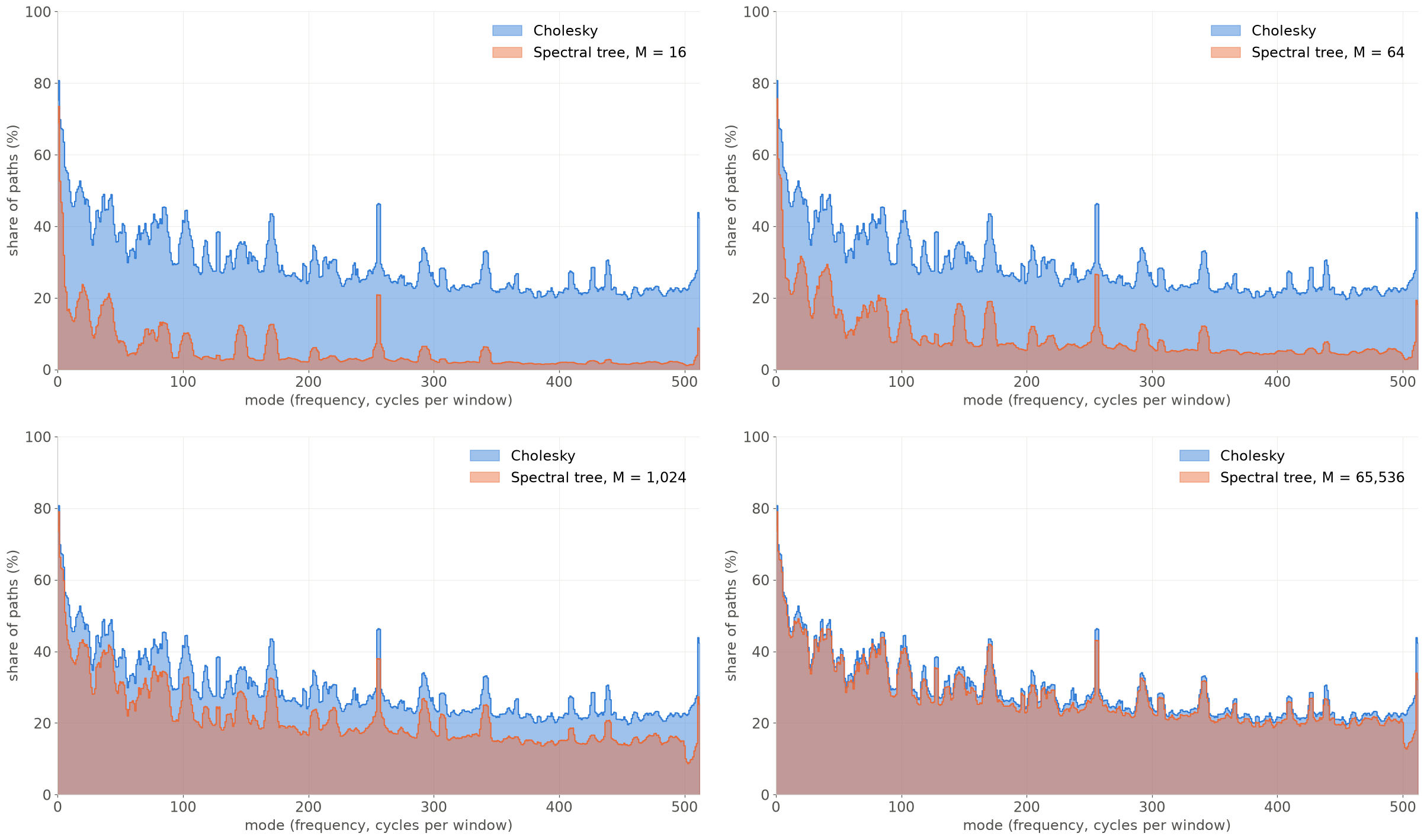}
    \caption{
    Low frequency modes are almost always present in \methodname{}'s sample paths and higher order frequencies appear more often as we increase $M$.
    In contrast, Cholesky sampling captures all the frequencies in almost every path.
    We plot the \% of samples paths that contain a given mode across
    100K draws from the original KernelSynth bank.
    }
    \label{fig:spectral_analysis}
\end{figure}

Figure~\ref{fig:spectral_analysis} validates our theory by comparing the \% of paths
that share a frequency mode in Cholesky versus \methodname{} at for different values of $M$.

\begin{figure}[t]
    \centering
    \includegraphics[width=1\linewidth]{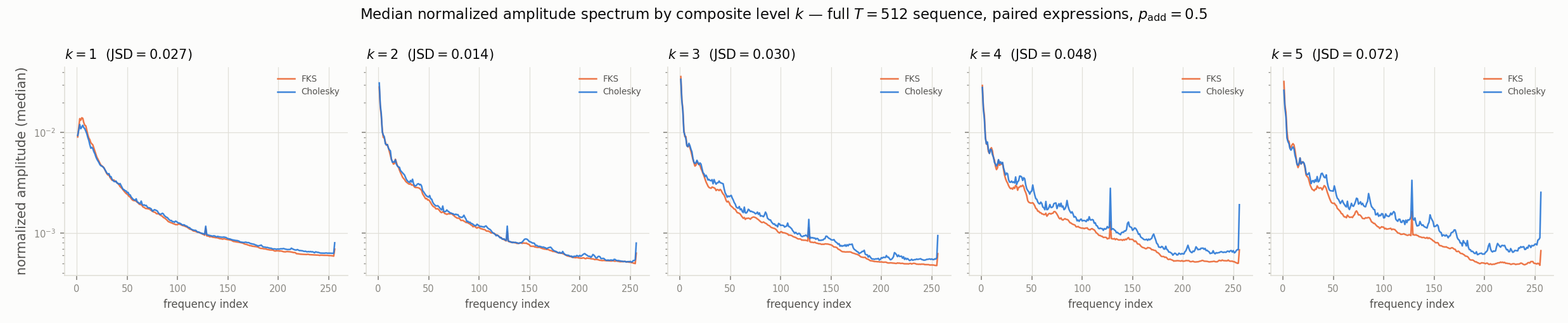}
    \caption{As composite depth increases, Cholesky sampling yields a higher power of high-frequency components while \methodname{} does not.}
    \label{fig:spectral_analysis_k_level}
\end{figure}

\textbf{Empirical analysis.} Figure~\ref{fig:spectral_analysis_k_level} compares the average power spectra of the two samplers as a function of the depth of the composite kernel. Exact draws accumulate mid- and high-frequency power as the composition deepens, whereas \methodname{} draws do not: for the stationary kernels in the bank the finite set of $M$ sampled frequencies constrains the spectral complexity of every composite, and the effect compounds with depth, giving up to $1.5\times$ lower mid- and high-frequency energy while the low-frequency structure of the exact prior is retained.

\section{Additional Synthetic Evaluation and Qualitative Analysis}
\label{sec:mechanistic}
Section~\ref{sec:experiments} shows that pretraining on \methodname{} outperforms pretraining on baseline synthetic priors on real-world benchmarks, but not \emph{what} the prior changes in the resulting model. 
This appendix section studies the six PatchTST-FM variants in Table~\ref{tab:main_result_1} and ablated variants of \methodname{} on synthetic inputs to gain a better understanding of what inductive biases \methodname{} provides. See~\citet{yu2026understanding} for similar analyses and a discussion of why these analyses are important in revealing the inductive biases of each model.

\begin{figure}[t]
\centering
\includegraphics[width=\textwidth]{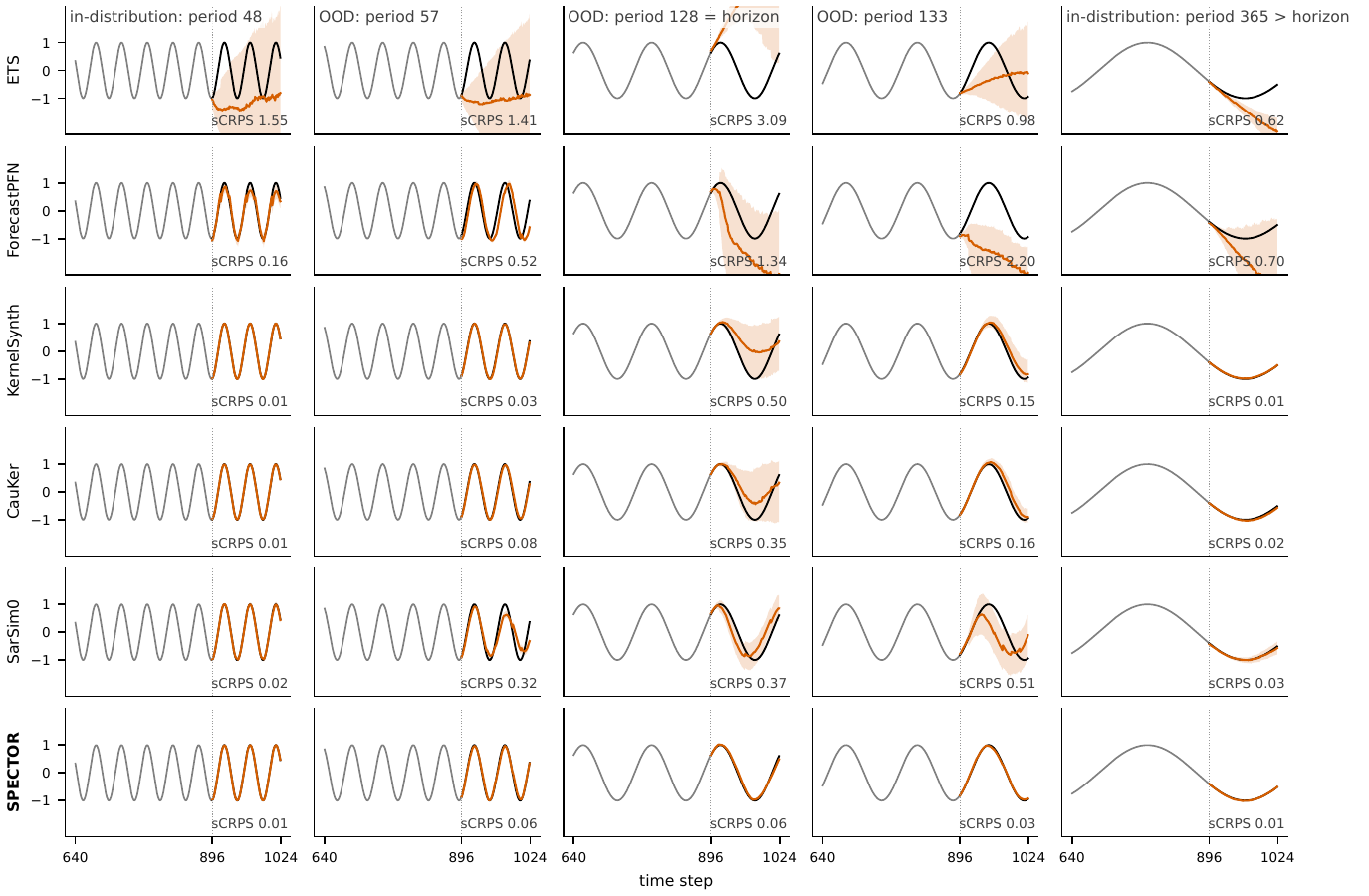}
\caption{Forecasts on in-distribution vs.\ out-of-distribution periodicity. Median forecast (orange) with 10--90\% band for the six PatchTST-FM checkpoints (rows). Only \methodname{} generalizes to OOD periods beyond training horizon. }
\label{fig:mech_sine_anecdotes}
\end{figure}

\paragraph{\methodname{} generalizes to OOD periods absent from the kernel bank, including periods longer than the training forecast window.}
We define a sinusoid as in-distribution (ID) if its period lies on the periodic-kernel grid shared by the legacy and expanded banks, and OOD otherwise. We evaluate 100 unit-amplitude sinusoids with random phase at five ID periods (4, 12, 48, 96, 365) and four OOD periods (16, 57, 128, 133), using context 896 and horizon 128. Both Table~\ref{tab:mech_freqresp} and Figure~\ref{fig:mech_sine_anecdotes} show that all kernel-based priors perform well on ID periods, whereas \methodname{} is the only prior that generalizes reliably to OOD periods. This advantage is concentrated at OOD periods at or beyond the training horizon: at periods 16 and 57, \methodname{} is competitive with the best prior, while at 128 and 133 it maintains accurate phase extrapolation as KernelSynth, CauKer, and SarSim0 revert toward the mean and ForecastPFN and ETS extrapolate the slow oscillation as a trend. Because \methodname{} and KernelSynth use the same periodic-kernel grid, this behavior reflects improved OOD generalization rather than broader kernel coverage. 

\begin{table}[t]
\centering
\small
\setlength{\tabcolsep}{6pt}
\caption{\textbf{Comparison of PatchTST-FM variants pretrained on different generatiors on synthetic in-distribution and out-of-distribution periodicity.}
 \methodname{} outperforms KernelSynth and CauKer in tasks with OOD periodic patterns.
}
\label{tab:mech_freqresp}
\begin{tabular}{lcccc}
\toprule
 & \multicolumn{2}{c}{sCRPS} & \multicolumn{2}{c}{MASE} \\
\cmidrule(lr){2-3}\cmidrule(lr){4-5}
Pretraining prior & ID & OOD & ID & OOD \\
\midrule
ETS & 0.807 & 1.634 & 19.19 & 30.63 \\
ForecastPFN & 0.336 & 0.980 & 11.96 & 22.45 \\
SarSim0 & 0.148 & 0.292 & 2.83 & 6.52 \\
KernelSynth & \textbf{0.011} & \underline{0.175} & \underline{0.32} & \underline{4.26} \\
CauKer & \underline{0.023} & 0.183 & 0.41 & 4.47 \\
\textbf{\methodname{} (Ours)} & \textbf{0.011} & \textbf{0.051} & \textbf{0.27} & \textbf{0.87} \\
\bottomrule
\end{tabular}
\end{table}

\begin{figure}[t]
\centering
\includegraphics[width=0.6\textwidth]{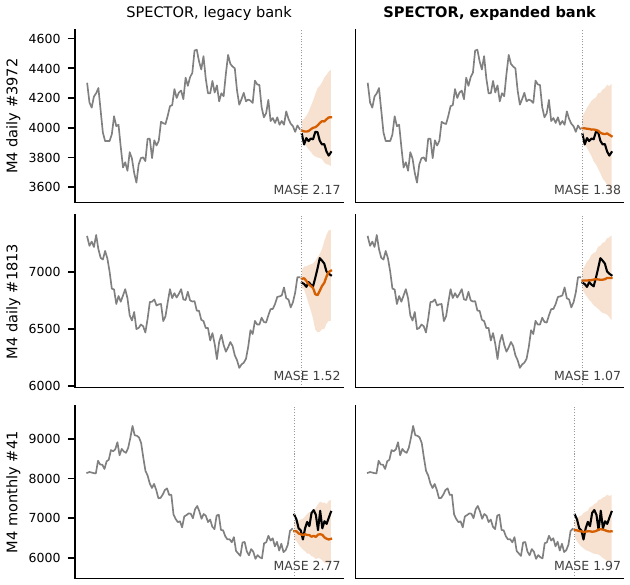}
\caption{Anecdotes from M-Series (M4): forecast by PatchTST-FM pretrained on \methodname{} with the legacy bank (left) and with the expanded bank (right), both with augmentation. }
\label{fig:mech_real_rw_anecdotes}
\end{figure}

\paragraph{Expanded bank with more non-stationary kernels yields significant improvement in regime / structural break scenarios.} 
Table~\ref{tab:mech_parametric_ablation} ablates the \methodname{} pipeline on 19 parametric synthetic tasks. The 13 smooth trend, seasonality, and noise tasks show little difference across variants, while \textbf{the gains concentrate on regime and mixed scenarios}. Relative to the legacy-bank \methodname{} model, expanding the bank reduces loss by 68\% on mean shifts, 66\% on GARCH variance, and 62\% on the full mixture. Augmentation further reduces the overall loss, from $0.349$ to $0.165$ (53\%), primarily by improving the remaining regime failures. Thus, expanding the kernel bank is the main source of improvement on structural changes, while augmentation provides an additional refinement.

\begin{table}[t]
\centering
\small
\setlength{\tabcolsep}{3pt}
\caption{Ablation of the \methodname{} pipeline on 19 parametric synthetic tasks (scaled pinball loss, lower is better; PatchTST-FM). Percentages in parentheses denote relative loss change from \methodname{} with the legacy bank. Green and red indicate improvements and regressions greater than 10\%, respectively.}
\label{tab:mech_parametric_ablation}
\begin{tabular}{l C{1.7cm} C{1.8cm} C{2.2cm}}
\toprule
Scenario
& \methodname{} w/ legacy bank
& \methodname{} w/ expanded bank
& \methodname{} w/ expanded bank + aug.\ (Ours) \\
\midrule

\multicolumn{4}{l}{\emph{Trend isolation}} \\
\quad Linear
& 0.027 & 0.025\;(-7\%) & 0.026\;(-4\%) \\
\quad Quadratic
& 0.023 & 0.022\;(-4\%) & \cellcolor{red!15}0.027\;(+17\%) \\
\quad Sigmoid
& 0.007 & 0.007\;(0\%) & 0.007\;(0\%) \\
\quad \emph{Group mean}
& 0.019 & 0.018\;(-5\%) & 0.020\;(+5\%) \\
\midrule

\multicolumn{4}{l}{\emph{Seasonality isolation}} \\
\quad Period 7
& 0.007 & 0.007\;(0\%) & 0.007\;(0\%) \\
\quad Period 24
& 0.007 & \cellcolor{green!15}0.006\;(-14\%) & \cellcolor{green!15}0.006\;(-14\%) \\
\quad Period 52
& 0.007 & 0.007\;(0\%) & 0.007\;(0\%) \\
\quad Double (7+24)
& 0.010 & 0.011\;(+10\%) & \cellcolor{red!15}0.012\;(+20\%) \\
\quad Atypical (16)
& 0.007 & 0.007\;(0\%) & \cellcolor{red!15}0.008\;(+14\%) \\
\quad Atypical (100)
& 0.008 & \cellcolor{green!15}0.007\;(-13\%) & \cellcolor{red!15}0.009\;(+13\%) \\
\quad \emph{Group mean}
& 0.008 & \cellcolor{green!15}0.007\;(-13\%) & 0.008\;(0\%) \\
\midrule

\multicolumn{4}{l}{\emph{Noise isolation}} \\
\quad Gaussian
& 0.040 & 0.038\;(-5\%) & 0.038\;(-5\%) \\
\quad Poisson
& 0.038 & 0.035\;(-8\%) & 0.036\;(-5\%) \\
\quad Lognormal
& 0.014 & 0.015\;(+7\%) & 0.015\;(+7\%) \\
\quad Gamma
& 0.013 & 0.013\;(0\%) & 0.013\;(0\%) \\
\quad \emph{Group mean}
& 0.026 & 0.025\;(-4\%) & 0.025\;(-4\%) \\
\midrule

\multicolumn{4}{l}{\emph{Regime / structural}} \\
\quad Mean shift
& 0.115 & \cellcolor{green!15}0.037\;(-68\%) & \cellcolor{green!15}0.018\;(-84\%) \\
\quad Variance (GARCH)
& 3.436 & \cellcolor{green!15}1.169\;(-66\%) & \cellcolor{green!15}0.945\;(-72\%) \\
\quad Zero-inflated
& 1.055 & 0.996\;(-6\%) & \cellcolor{green!15}0.821\;(-22\%) \\
\quad \emph{Group mean}
& 1.535 & \cellcolor{green!15}0.734\;(-52\%) & \cellcolor{green!15}0.594\;(-61\%) \\
\midrule

\multicolumn{4}{l}{\emph{Mixed compositions}} \\
\quad Trend+Season+Noise
& 0.038 & 0.039\;(+3\%) & 0.039\;(+3\%) \\
\quad Full mix
& 0.160 & \cellcolor{green!15}0.061\;(-62\%) & \cellcolor{green!15}0.072\;(-55\%) \\
\quad Zero+Regime
& 1.614 & \cellcolor{green!15}1.377\;(-15\%) & \cellcolor{green!15}1.039\;(-36\%) \\
\quad \emph{Group mean}
& 0.604 & \cellcolor{green!15}0.492\;(-19\%) & \cellcolor{green!15}0.383\;(-37\%) \\
\midrule

\textbf{Mean (19 tasks)}
& \textbf{0.349}
& \cellcolor{green!15}\textbf{0.204\;(-42\%)}
& \cellcolor{green!15}\textbf{0.165\;(-53\%)} \\
\bottomrule
\end{tabular}
\end{table}

\begin{figure}[t]
\centering
\includegraphics[width=\textwidth]{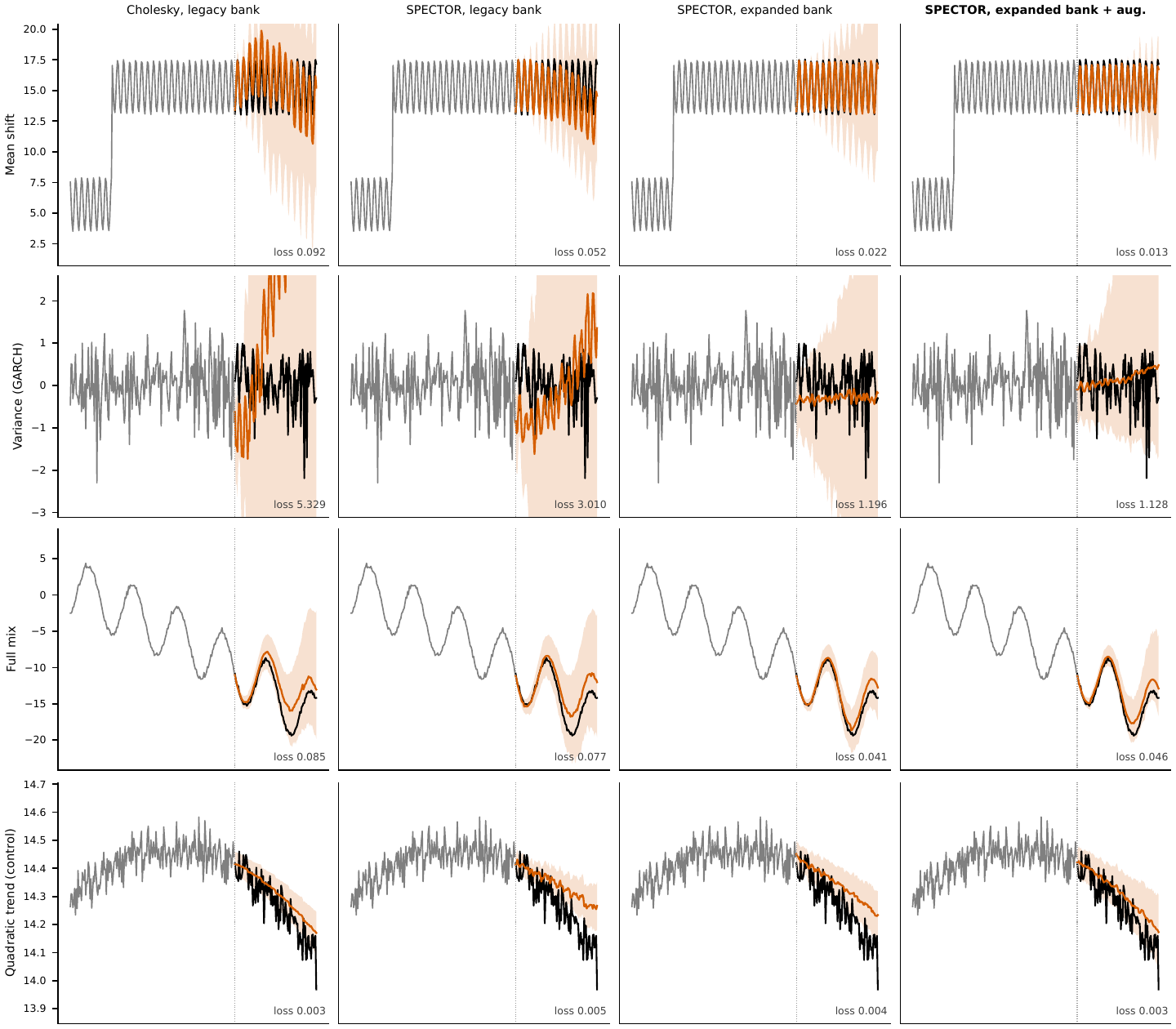}
\caption{Forecast anecdotes for the pipeline ablation of Table~\ref{tab:mech_parametric_ablation} on the mean-shift, GARCH-variance and full-mixture tasks and on the quadratic-trend control (rows), for the four PatchTST-FM checkpoints (columns). For each task the plotted series is the one with the median loss difference between the two bank variants among the 200 scored series. Grey: last 192 context steps; black: truth over the 96-step horizon; colour: median with 10--90\% band; scaled pinball loss per panel.}
\label{fig:mech_parametric_ablation_anecdotes}
\end{figure}

\clearpage

\section{Additional Analysis on Synthetic Data Priors}
\label{sec:prior_analysis}
Figure~\ref{fig:umap_supersedes} compares \methodname{} with other synthetic generators only. Here we compare each generator directly with real data. We use 5{,}000 max-normalized context windows per source from M4 Monthly, GiftEval (Short), and FEV-Bench (Univariate), and 5{,}000 series from each generator.

\textbf{Coverage.} We measure \emph{contour recall} as the fraction of real windows inside each generator's 95\% kernel-density contour. This is the same metric as in Figure~\ref{fig:umap_supersedes}, now applied to real windows instead of baseline samples. We also report \emph{kNN coverage}~\citep{naeem2020reliable}: the fraction of real windows whose $k$-nearest-neighbor ball ($k=5$, defined among the real windows) contains at least one synthetic window. The two metrics complement each other. A sufficiently dispersed prior can enclose real windows within a broad contour, so contour recall alone can reward a prior that is merely wider. kNN coverage credits a real window only when a synthetic sample lies within its local neighborhood, so it is robust to such dispersion.

Table~\ref{tab:coverage_real} reports both metrics. On M4 Monthly, \methodname{} achieves the highest recall and coverage under both metrics, including the dispersion-robust kNN coverage (0.442 vs.\ 0.357 for CauKer, the best baseline). On GiftEval (Short) and FEV-Bench (Univariate), \methodname{} and CauKer have the highest recall and coverage, within 0.03 of each other under both metrics.

\begin{table}[!ht]
\centering
\small
\setlength{\tabcolsep}{4pt}
\caption{Recall and Coverage of real context windows by each synthetic generator (higher is better).}
\label{tab:coverage_real}
\begin{tabular}{lcccccc}
\toprule
 & \multicolumn{2}{c}{\textbf{M4 Monthly}} & \multicolumn{2}{c}{\textbf{GiftEval (Short)}} & \multicolumn{2}{c}{\textbf{FEV-Bench (Univ.)}} \\
\cmidrule(lr){2-3}\cmidrule(lr){4-5}\cmidrule(lr){6-7}
\textbf{Generator} & Contour~$\uparrow$ & kNN~$\uparrow$ & Contour~$\uparrow$ & kNN~$\uparrow$ & Contour~$\uparrow$ & kNN~$\uparrow$ \\
\midrule
\methodname{} & \textbf{0.951} & \textbf{0.442} & \underline{0.612} & \textbf{0.327} & \underline{0.555} & 0.271 \\
KernelSynth & 0.361 & 0.245 & 0.346 & 0.144 & 0.440 & 0.088 \\
CauKer & \underline{0.874} & \underline{0.357} & \textbf{0.628} & \underline{0.310} & \textbf{0.581} & \underline{0.305} \\
SarSim0 & 0.575 & 0.253 & 0.502 & 0.233 & 0.508 & 0.209 \\
ETS & 0.799 & 0.250 & 0.419 & 0.225 & 0.292 & 0.153 \\
ForecastPFN & 0.661 & 0.289 & 0.458 & 0.289 & 0.405 & \textbf{0.307} \\
\midrule
\textit{Real (held-out)} & \textit{0.942} & \textit{0.969} & \textit{0.919} & \textit{0.935} & \textit{0.881} & \textit{0.851} \\
\bottomrule
\end{tabular}
\par\smallskip
\end{table}

\textbf{Distributional distance.} We also measure the distributional distance between each generator and the real data using MMD$^2$ and the AUC of a two-layer classifier (Table~\ref{tab:distance_real}). Distance metrics, however, penalize any synthetic pattern outside the benchmark's support. For a zero-shot pretraining prior, such patterns are desirable, because the model must generalize to structures beyond any single benchmark. Accordingly, ETS (M4 Monthly) and ForecastPFN (GiftEval Short, FEV-Bench Univariate) are closest to real data, yet they are among the weakest generators in zero-shot forecasting (Table~\ref{tab:main_result_1}).

\begin{table}[!ht]
\centering
\small
\setlength{\tabcolsep}{4pt}
\caption{Distributional distance between each synthetic generator and real context windows (lower is better).}
\label{tab:distance_real}
\begin{tabular}{lcccccc}
\toprule
 & \multicolumn{2}{c}{\textbf{M4 Monthly}} & \multicolumn{2}{c}{\textbf{GiftEval (Short)}} & \multicolumn{2}{c}{\textbf{FEV-Bench (Univ.)}} \\
\cmidrule(lr){2-3}\cmidrule(lr){4-5}\cmidrule(lr){6-7}
\textbf{Generator} & MMD$^2$~$\downarrow$ & AUC~$\downarrow$ & MMD$^2$~$\downarrow$ & AUC~$\downarrow$ & MMD$^2$~$\downarrow$ & AUC~$\downarrow$ \\
\midrule
\methodname{} & 0.259 & 0.804 & 0.192 & \underline{0.781} & 0.209 & 0.804 \\
KernelSynth & 0.446 & 0.916 & 0.330 & 0.896 & 0.343 & 0.904 \\
CauKer & 0.268 & 0.831 & 0.175 & 0.783 & 0.191 & 0.806 \\
SarSim0 & 0.300 & 0.858 & 0.187 & 0.802 & \underline{0.188} & \textbf{0.783} \\
ETS & \textbf{0.055} & \textbf{0.714} & \underline{0.172} & 0.791 & 0.217 & \underline{0.793} \\
ForecastPFN & \underline{0.094} & \underline{0.794} & \textbf{0.108} & \textbf{0.717} & \textbf{0.135} & 0.796 \\
\midrule
\textit{Real (held-out)} & \textit{0.000} & \textit{0.506} & \textit{0.003} & \textit{0.512} & \textit{0.003} & \textit{0.514} \\
\bottomrule
\end{tabular}
\par\smallskip
\end{table}

\end{document}